\documentclass[10pt,fleqn]{article}

\usepackage[a4paper,margin=1in]{geometry}
\usepackage[utf8]{inputenc}
\usepackage[T1]{fontenc}
\usepackage{lmodern}
\usepackage[round,authoryear]{natbib}
\setcitestyle{authoryear,round,citesep={;},aysep={,},yysep={;}}

\usepackage{amsmath,amsfonts,bm}

\def\eqref#1{equation~\ref{#1}}

\def\1{\bm{1}}

\DeclareMathAlphabet{\mathsfit}{\encodingdefault}{\sfdefault}{m}{sl}
\SetMathAlphabet{\mathsfit}{bold}{\encodingdefault}{\sfdefault}{bx}{n}

\usepackage{hyperref}
\hypersetup{hypertexnames=false,colorlinks=true,linkcolor=blue!50!black,citecolor=blue!50!black,urlcolor=blue!50!black,pdfauthor={Oliver Zahn, on behalf of the Sapience Labs team},pdftitle={Practical Continual Learning: Teaching Language Models What Changed}}
\usepackage{url}
\usepackage{booktabs}
\usepackage{graphicx}
\usepackage{amsmath}
\usepackage{xcolor}
\usepackage{microtype}
\usepackage{float}
\usepackage{placeins}
\usepackage{tabularx}
\usepackage{array}

\title{\bfseries Practical Continual Learning: Teaching Language Models What Changed}

\author{{\large Sapience Labs}\\[0.4em] {\normalsize Oliver Zahn, on behalf of the Sapience Labs team\thanks{Correspondence: \texttt{lvrzhn@gmail.com}. Contributor roles and disclosures: see the Authorship statement after the Conclusion. Aspects of the methods described are the subject of pending patent applications. The longer technical record, code and audit reports are available on request.}}}

\date{December 2026}

\newcommand{\ci}[2]{[#1, #2]}
\newcommand{\TBLllamaAfortyonePone}{+32.5 \ci{+21.4}{+43.6}}
\newcommand{\TBLllamaAfortyoneSyn}{+20.9 \ci{+9.4}{+32.5}}
\newcommand{\TBLllamaAfortyonePtwo}{+3.4 \ci{-0.8}{+7.7}}
\newcommand{\TBLllamaAfortytwoPone}{+2.9 \ci{0.0}{+6.0}}
\newcommand{\TBLllamaAfortytwoPtwo}{+22.1 \ci{+7.7}{+34.6}$^c$}
\newcommand{\TBLllamaAfortytwoPthree}{$-2.5$ \ci{-8.7}{+5.0}}

\begin{document}

\maketitle

\begin{abstract}
Today's large language models (LLMs) stay fixed after release: their weights do not learn from anything that happens afterward, while the facts and libraries they learned from keep changing. Keeping a model current by continued training is usually framed around catastrophic forgetting. We find that forgetting stops being the obstacle once training replays from a versioned store of facts that covers what the model knew: forgetting fell from 50 to 85\% without replay to 4 to 18\% with it on six dense settings on five models from 7B to 72B, and from 94\% to 11\% on a 397B mixture-of-experts model (17B active). The real obstacle is teaching the model that something changed, and we show how: train on rows that state the old value beside the new one. For the API renames we tested, replaying only the current facts did not teach the change; on library changes released after the models' training cutoffs, old-beside-new rows beat current-only rows by 62.8 points on Llama-3.1-8B and 71.5 on Qwen2.5-7B, and six such rows raised Llama from 39.9\% to 81.5\% on changed library facts, mostly renames. The model learns whatever pairing is written, in the direction written, wrong pairings included. On one instrument, stale answers fell from 26\% to 4\% of changed facts once superseded rows left replay. Over 31 nights of Wikidata edits nightly training on the store answered 97.3\% of current-fact questions, against 4.2\% for ordinary continued fine-tuning. Writing new code with the changed call is the remaining gap: trained models ranked it first on 59 to 88\% of probes but wrote it on 15 to 30\%. A shared store also carried two simulated contributors' repairs to tasks that needed both, raising joint pass from 0\% to 22.1\% (Llama) and 24.6\% (Qwen). Update experiments use Llama-3.1-8B and Qwen2.5-7B at 4 bits with LoRA, pre-registered protocols and a deterministic scorer. Appendix~\ref{s:record} reports the experimental setup and full results, and the appendices after it carry the full record of each experiment.
\end{abstract}

\section{Introduction}
\label{s:intro}
A language model is trained once and then deployed in a world that continues to change. Libraries rename functions, defaults flip and measured values are revised.
The usual remedy is to train again on current data, which leaves open what the new data must state about a change before the model will act on it.

A model can name a replacement API and nevertheless fail to use it in a working program. A correct short answer shows that the model can recover the replacement. Using it requires more, since the model must select the call in context and write it at the right place, and the program must run.
Across our trained conditions, models ranked the new call first among valid candidates on 59 to 88\% of code probes and wrote it at the stub on 15 to 30\%.
The box in Section~\ref{s:rename} follows one renamed langchain class through several such questions.

We study the problem in a complementary-learning-systems loop \citep{mcclelland1995cls}.
Facts are written to a versioned store, which keeps an old value beside its replacement with an edge that marks the old one as superseded, and a LoRA adapter learns from rows generated from that store.
We ask what those rows must contain for a model to retain previously acquired knowledge, to learn that a fact has changed and to apply the change, and how reading the store at question time compares with the trained weights.
The changes are real ones (renamed APIs and flipped defaults mined from git history after the bases' cutoff, library changes first released in 2025 or later, revised scientific values and six months of Wikidata edits), and the update experiments use Llama-3.1-8B and Qwen2.5-7B at 4 bits with LoRA.

That rehearsal reduces forgetting has long been known \citep{robins1995rehearsal}, and we find that it holds from 7B to a 397B mixture-of-experts base, with replay that in these runs repeats the phase-1 training rows verbatim. On one instrument (Qwen2.5-7B, one synthetic set), rows rendered from the store's current facts retain within 5 points of current-only replay and, unlike kept training rows, do not bring back stale values (4\% against 26\%; Section~\ref{s:noforget}). %
That a model learns a pairing in the direction it was written matches the Reversal Curse \citep{berglund2023reversal,lin2024delving}, and we find it on real facts that were first taught and then revised.
This paper adds the controlled comparisons (conditions matched in rows and optimizer steps, a new-value control, deliberately wrong pairings) and the tests on real updates, each scored by a deterministic matcher or by running the code.

In one respect, preventing forgetting proved tractable, because replay preserves the knowledge that it covers. Replay from the store reduced forgetting on every base we tried: from 50 to 85\% without replay to 4 to 18\% with it in six dense settings from 7B to 72B, and from 94.2\% to 11.2\% on a 397B mixture-of-experts model (17B active; Section~\ref{s:noforget}). Family, size and adapter placement change together across these bases, so we make no claim about how the effect scales.
Where a store was too large to replay in full, coverage determined what was retained. On one person's working store, the facts replayed on the second night held at about 79\% and those left out fell to about 30\% (Section~\ref{s:working}).

Learning that a fact had changed placed greater demands on the training rows. For the renames we tested, leaving the old value out of replay did not teach the new name.
Six rows that state the old name beside the new raised correct answers on Llama-3.1-8B from 39.9\% to 81.5\% on our second dataset, six bare \texttt{old -> new} lines reached 86.9\%, and fluent rephrasings at matched rows and steps were not better.
The model learned what the rows stated, so rows pairing each old name with another fact's new name taught the wrong name. It also learned in the direction in which the rows were written, and at a fixed row budget the directions competed (Sections~\ref{s:learn} and~\ref{s:reach}). The gain does not depend on our having taught the old name first, since on library changes whose new API first shipped in 2025 or later, which the bases knew in their old form from pretraining, stated pairings outperformed current-only rows by +62.8pp on Llama and +71.5pp on Qwen (Section~\ref{s:use}).

Applying the change proved more difficult still. Among the training interventions we tested, only procedural code rows (varied executable tasks that call the corrected API) raised the executable pass rate, and the rate stayed at 7 to 17\% on synthesis tasks.
On repairs of programs for library changes released after both models' cutoffs, procedural rows repaired 22.2\% (Llama) and 31.2\% (Qwen) of programs against 6.5\% and 2.2\% for stated pairings, with the general-coding guard not met in either family (Section~\ref{s:use}).

Reading the store at question time matched or exceeded the trained weights on the Wikidata stream and in the two-contributor test, though not in every comparison.
A consolidated adapter answered 95.1\% of other contributors' single facts against 86.9\% for the store, and on supersession probes a trained adapter with no record answered 17 of 35 against 8 of 35 for the untrained reader on the shipped search, which serves only current rows (Appendix~\ref{sec:storeapp}).
On the Wikidata stream the nightly adapter answered 97.3\% of current-fact questions against 3.6\% for the untrained base. Current-only rows sufficed in this setting, where a question names the entity rather than an old symbol, and retrieval from the same store answered 99.5\% with no training.
With two simulated contributors, notes retrieved from a shared store carried their repairs to tasks that needed both, while weight-only gains did not clear the corrected threshold at this dose (Section~\ref{s:transfer}).

Section~\ref{s:problem} gives the setup, and Section~\ref{s:headline} reports the headline results.
Section~\ref{s:rename} follows a correction from the short answer to a program that runs.
Section~\ref{s:working} gives further results on the store, and Section~\ref{s:since} three results on row format, question wording and adapter rank.
Section~\ref{s:arch} connects the results to the Sapience architecture \citep{sapience2026arch}, Section~\ref{s:related} covers related work, and Section~\ref{s:open} lists what the experiments do not show yet and the test that would close each gap.

\section{Setup}
\label{s:problem}
\label{s:setup}

In the complementary-learning-systems loop \citep{mcclelland1995cls}, facts are written to a fast store and a slow learner learns them through replay.
The store holds atomic facts with provenance. When a change to a fact is recorded under the same key, the store keeps both values with an edge that marks the old one as superseded. In this paper the changes and their pairing come from git history.
Consolidation trains a LoRA adapter in two phases, phase 1 on the facts as they first stood (including values that later change) and phase 2 on new facts plus a replay set drawn from the store.
A deterministic scorer matches symbols and numbers, so no language model judges any answer.

In phase 2 every changed fact appears in its new form among the new facts, in every condition; the conditions differ only in what replay adds about it.
Current-only replay adds phase-1 rows for facts that did not change, which is the store's current view, so it leaves out only the old value of each changed fact.
The other conditions add, for each changed fact, rephrasings giving only the new value, paired rephrasings that state the old value beside the new (``In \{repo\}, the API for this operation was \texttt{old}; it is now \texttt{new}''), bare \texttt{old -> new} rows, or bare rows that pair the old symbol with another changed fact's new symbol.
Conditions with matched rows also have matched optimizer steps, and every condition on a seed starts from the same phase-1 adapter.

We mine real renamed APIs and flipped defaults from repository history, each dated after the bases' 2023-12-01 cutoff and screened so that the untrained base knew neither value.
The first dataset has 150 items with 27 changed facts; the second has 247 items with 56 changed facts (46 renames) from 20 commits in polars, scikit-learn, pandas, langchain and pydantic, and its pre-registration was locked before mining.
Value flips were at ceiling under current-only replay on both datasets, so the gain we report is a gain on renames and flips remain untested.
The bases are Llama-3.1-8B-Instruct and Qwen2.5-7B-Instruct at 4 bits with LoRA, with three seeds, and five where stated.
Contrasts are paired bootstraps over items with an item's seeds kept together, reported as 95\% intervals in brackets; retention is non-inferior when the one-sided 97.5\% lower bound clears a pre-registered margin of $-5$pp.
A guard is a pre-registered check that a gain did not cost something else, such as retention of unchanged facts or general coding skill on HumanEval; when a gain clears its pre-registered bar and a guard does not, we say so beside the gain.
Every update experiment, every rung of the forgetting ladder and the 32B control were pre-registered with hashed protocols, and a separately prompted language-model auditor recounted every number from per-item files.
Readings that rest on a single seed, on an analysis chosen after the data or on a rule met only at its boundary are marked provisional. Amendments (two of them written after counts were seen) are disclosed in the appendix beside their numbers. Several readings of the later experiments were reworded after audit.
Appendix~\ref{sec:setup} summarises the setup, and Appendices~\ref{sec:setting} and~\ref{sec:instruments} give it in full.

\section{Headline results}
\label{s:headline}
\label{s:store}

In short: replay from the store, which on the forgetting ladder repeats the phase-1 training rows verbatim, cut forgetting on every base we tried, from 50 to 85\% without replay to 4 to 18\% with it in six dense settings from 7B to 72B, and from 94.2\% to 11.2\% on a 397B mixture-of-experts model (Section~\ref{s:noforget}).
Learning that a fact changed needed the correction stated: training on stated corrections taught the new value of changed facts (mostly renamed APIs) on the questions that name the old one, at 81.5 to 98.8\% across the two bases and datasets (Section~\ref{s:learn}).
Using the change was harder again: trained models wrote the new call at a code stub on 15 to 30\% of items, and executable pass on synthesis tasks stayed at 7 to 17\% even in the procedural arms that raised it (Section~\ref{s:use}).
A store read at question time transferred two simulated contributors' repairs to tasks that needed both, while weight-only gains did not clear the corrected threshold at this dose (Section~\ref{s:transfer}). Reading the store at question time matched or exceeded the trained weights on the 31-night Wikidata stream (99.5\% against 97.3\%; Section~\ref{s:learn}) and in this two-contributor test, but not in every comparison: on other contributors' single facts a consolidated adapter answered 95.1\% against 86.9\% for the store, and on supersession probes a trained adapter with no record answered 17 of 35 against 8 of 35 for the untrained reader on the shipped search, which serves only current rows (Llama-3.1-8B; descriptive, across two runs on the same probes; Appendices~\ref{sec:storetrain} and~\ref{sec:storeimp}).
\subsection{Staying current after training on changed facts}
\label{s:learn}

\begin{figure}[t]
\begin{center}
\includegraphics[width=0.9\linewidth]{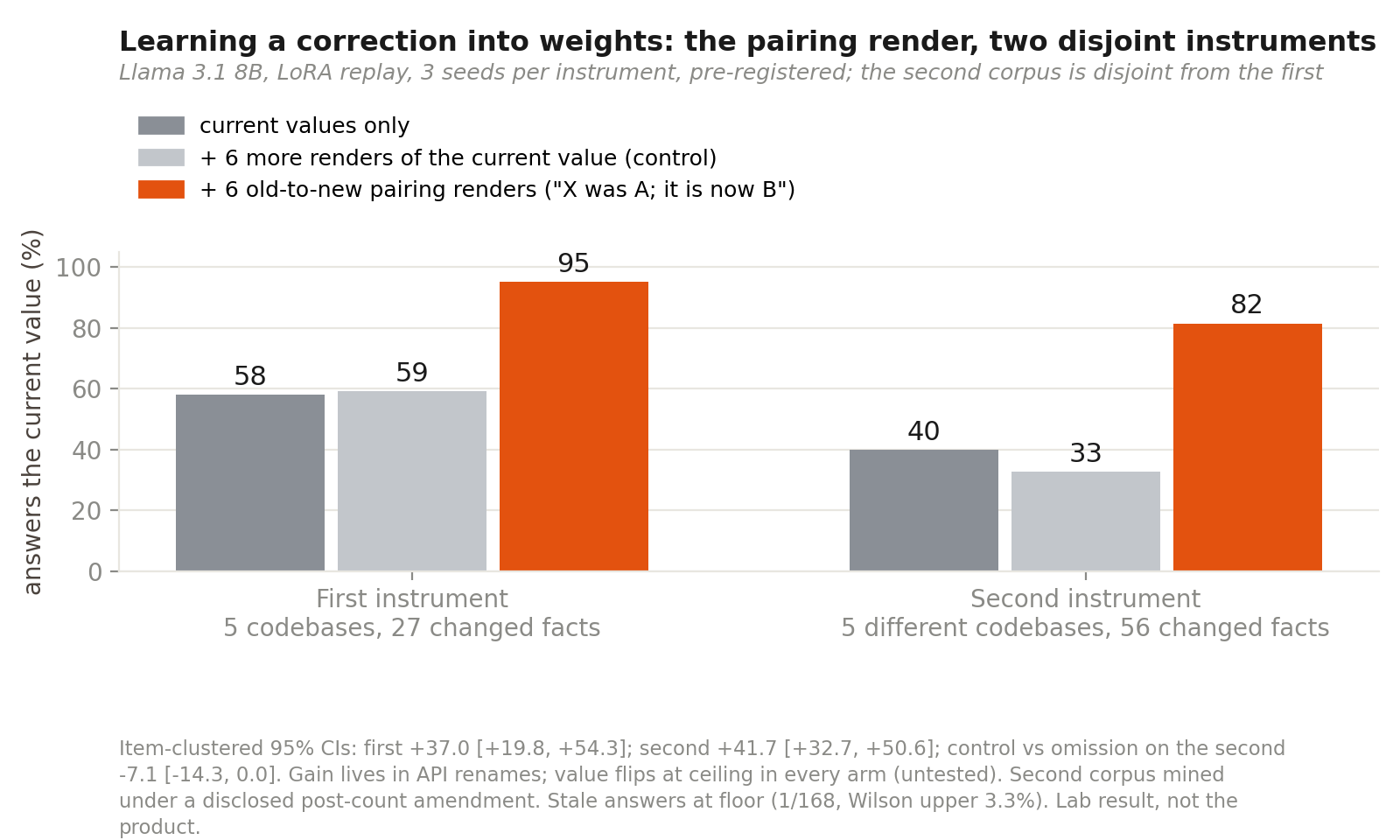}
\end{center}
\caption{Learning a correction on two disjoint datasets (Llama-3.1-8B, three seeds per dataset, pre-registered). Bars give the share of changed facts answered with the current value under current-only replay, with six more rephrasings of the current value (the new-value control), and with six paired rephrasings that state the old value beside the new. In the chart's labels an instrument is a dataset and a render is a rephrasing. Against current-only replay the paired rows gained +37.0pp \ci{+19.8}{+54.3} on the first dataset and +41.7pp \ci{+32.7}{+50.6} on the second (Table~\ref{s:tab:learn}). The gain is on renames, whose probes name the old symbol (Section~\ref{s:reach}); value flips were at or near ceiling and remain untested. Under the paired rows, stale answers stayed at 1 of 168 on the second dataset (Wilson upper 3.3\%) and 1 of 81 on the first.}
\label{s:fig:sharedpair}
\end{figure}

After training with six paired rephrasings per changed fact, which state the old value beside the new, Llama-3.1-8B answered 95.1\% of changed facts with the current value on the first dataset (77 of 81 answers over three seeds) and 81.5\% on the second, against 58.0\% and 39.9\% under current-only replay (Appendix~\ref{sec:results}; Figure~\ref{s:fig:sharedpair}).

The learner reproduces the old-to-new pairings stated in replay, including deliberately incorrect ones (Table~\ref{s:tab:learn}; Figure~\ref{s:fig:sharedpair}).
On the second dataset, six paired rephrasings raised update-correctness on Llama on all three seeds (from 36.4\% to 83.9\% at five seeds).
Six rephrasings of the new value alone scored 32.7\%, so against that control the pairing gain was +48.8pp \ci{+39.9}{+57.7}.
The gain replicated on the first dataset and on Qwen2.5-7B, although on Qwen's first dataset an interval that resamples the five families spans zero.
Stale answers stayed at 1 of 168. Three rephrasings cleared the retention margin at five seeds on both bases, and six rephrasings failed it at five seeds on Qwen on both datasets.

The correction does not need fluent text.
A single bare \texttt{old -> new} row per changed fact raised update-correctness from 39.9\% to 57.7\%, 0.43 of the pairing gain.
Six bare rows reached 86.9\% on Llama and 95.5\% on Qwen, and six rephrasings at matched rows and steps were not better.
The rephrasings contained more tokens than the bare rows, so this comparison says nothing about form in general.

The learner follows the stated pairing.
Six bare rows that pair each old symbol with another changed fact's new symbol lowered update-correctness to 23.8\%, below current-only replay and below no replay. The learner gave the wrong symbol it had been taught on 64 of 168 answers and the old symbol on none (one kind of wrong mapping, one dataset, three seeds). On Qwen the scrambled rows fell to 16.7\%.
Over twelve nights of the loop, with the pairing rows rendered for every changed fact on its update night and replayed afterwards, rename correctness on the update night rose over current-only replay by +71.7pp \ci{+63.0}{+79.7} on Llama and +76.8pp \ci{+68.1}{+84.1} on Qwen, while retention of persistent facts stayed inside the $-5$pp margin ($-1.9$ and +1.5pp) and at night 12 no answer gave an old value (0 of 168 and 0 of 156; up to 3.3\% on earlier nights; on Llama the paired adapter answered fewer novel facts and value flips than current-only replay at night 12; rename correctness is scored with the question that names the old symbol, and the nights are one draw of the stream at one replay dose, three seeds; Appendix~\ref{sec:nights}).
On Qwen3.5-397B-A17B, with LoRA on the attention side only, six paired rephrasings raised update-correctness on the 36 screened renames on all three seeds, +61.11pp \ci{+48.15}{+73.15}; with 28 novel items against a floor of 30, the result indicates direction only, and retention failed the margin at both doses (not attributably to the pairing) while six rephrasings cost novel acquisition, $-10.71$pp \ci{-19.05}{-3.57}.

\begin{table}[htbp]
\caption{Learning the correction: paired contrasts in update-correctness (pp, 95\% paired-bootstrap intervals over items, three seeds unless noted). Second dataset unless noted; Qwen2.5-7B on its screened 161-item subset, whose novel floor and primary endpoint were changed by an amendment written after the screen. All rows and qualifiers are in Appendices~\ref{sec:results} and~\ref{sec:mechanism}.}
\label{s:tab:learn}
\begin{center}
\footnotesize
\setlength{\tabcolsep}{3pt}
\begin{tabularx}{\linewidth}{@{}>{\raggedright\arraybackslash}p{0.30\linewidth}>{\raggedright\arraybackslash}X>{\raggedright\arraybackslash}X@{}}
\toprule
Contrast & Llama-3.1-8B & Qwen2.5-7B \\
\midrule
Six paired rephrasings vs current-only & +41.7 \ci{+32.7}{+50.6}, 39.9 to 81.5\% & renames +58.7 \ci{+47.1}{+69.6}, 31.2 to 89.9\% \\
\quad same, five seeds & +47.5 \ci{+38.9}{+56.1}, 36.4 to 83.9\% & renames +63.9 \ci{+55.2}{+72.6}, 26.1 to 90.0\% \\
\quad first dataset & +37.0 \ci{+19.8}{+54.3} & +38.3 \ci{+23.5}{+54.3}; five seeds, families resampled \ci{-1.1}{+58.1} \\
\quad renames only, second dataset & +51.5 \ci{+42.8}{+60.1}, 26.8 to 78.3\% & as in the first row \\
Six new-value rephrasings vs current-only & $-7.1$ \ci{-14.3}{-0.0} & renames $-2.6$ \ci{-9.0}{+3.9} \\
One bare row vs current-only & +17.9 \ci{+9.5}{+26.2}, 0.43 of the pairing gain & +23.1 \ci{+12.2}{+34.0}, 39.1 to 62.2\%, 0.45 of the pairing gain \\
Six rephrasings minus six bare rows & $-5.4$ \ci{-10.7}{0.0} & $-4.5$ \ci{-9.6}{0.0} \\
Six wrong pairings vs current-only & $-16.1$ \ci{-23.8}{-8.9}, to 23.8\% & $-22.4$ \ci{-31.4}{-13.5}, to 16.7\% \\
\bottomrule
\end{tabularx}
\end{center}
\end{table}

\paragraph{Thirty-one nights on a public stream.}
We fed Qwen2.5-7B-Instruct (4 bits, LoRA) six months of Wikidata edits made after its release, binned into 31 nights of six days each, in a pre-registered run with three seeds.
At night 31 the nightly model answered 97.3\% (95\% item-clustered bootstrap \ci{96.2}{98.2}) of 417 current-fact questions correctly, against 3.6\% for the untrained base, and gave the outdated value on none of the 238 facts that had changed.
Asked the same questions in a reworded ``remind me'' form, it answered the same 97.3\% (a difference of 0.0 \ci{-0.8}{+0.8}; Section~\ref{s:since}).
Each night the adapter trained on rows generated from the store's current view, which carries that night's new values (Appendix~\ref{sec:wikidata}).
Current-only rows sufficed here and not for the renames of Section~\ref{s:learn}; one likely reason is that a Wikidata question names the entity and asks for its current value, so the new value is learned against the cue it is asked with, while a rename question names the old symbol, which current-only rows never pair with the new one.
Ordinary continued fine-tuning on each night's changes scored 4.2\% on the same questions.
Retrieval from the same store without any training answered 99.5\%, and adding the adapter to retrieval did not improve on it (a difference of 0.0 \ci{-0.5}{+0.6}, non-inferior at ceiling), so this run shows that the weights learned the stream's updates and added nothing over retrieval.
On standard reasoning and coding tests every point estimate stayed within 3 points of the untrained model at every night we measured, but the pre-registered test of general skill failed: at night 31 MMLU-Pro was $-0.1$ \ci{-3.3}{+3.2} points from the base and HumanEval $-3.0$ \ci{-8.7}{+2.6}, whose lower bound misses the $-5$-point margin.
With 164 HumanEval items, even the night-0 control ($-0.4$ \ci{-5.7}{+5.1}) misses this margin; the failure stands as recorded (Appendix~\ref{sec:wikidata}).

\subsection{Replay cuts forgetting, up to a 397B model}
\label{s:noforget}

Replay from the store reduced forgetting on every base we tried, up to Qwen3.5-397B-A17B.
On every rung of this ladder the replay set is the phase-1 training rows, replayed verbatim (twice through in phase 2), so the replayed rows are the kept training examples themselves.
That rehearsal reduces forgetting is long known \citep{robins1995rehearsal}. What is new is that rows rendered from a fact store can stand in for the kept training examples: on one instrument (Qwen2.5-7B, one synthetic set, three seeds), rows rendered from the store's current facts retain within 5 points of current-only replay of the kept rows and, unlike kept training rows that include superseded values, do not bring back stale values (4\% against 26\%; paragraph ``Which rows to replay'' below). %
We also test whether the effect holds from 7B to a 397B mixture-of-experts base.
Forgetting is easy in this sense: when the replay set covers what the model knew, replay keeps it.

\begin{figure}[t]
\begin{center}
\includegraphics[width=\linewidth]{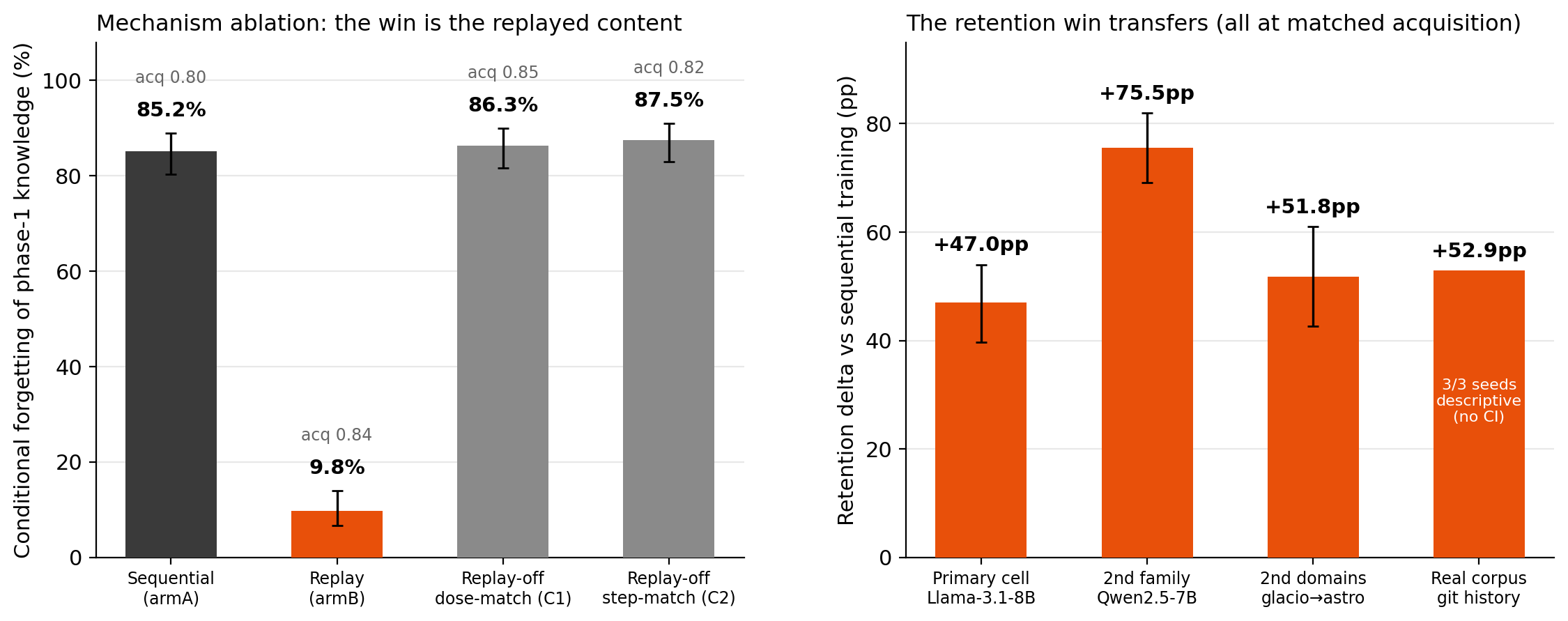}
\end{center}
\caption{Replay and forgetting. Left: on Qwen2.5-7B (three seeds), conditional forgetting of first-domain facts was 85.2\% under sequential fine-tuning and 9.8\% with replay from the store; two controls without replay, matched on new-domain training and on optimizer steps, forgot 86.3\% and 87.5\% (``acq'' is second-domain acquisition). Error bars are 95\% intervals, and acquisition was 0.80, 0.84, 0.85 and 0.82 with overlapping intervals. The controls rule out extra training and extra steps. The replay set is the phase-1 training rows, replayed verbatim, so these runs do not compare replay of rows written from the store in other words with replay of the raw training examples (Appendix~\ref{sec:forgetting}); Table~\ref{tab:e2-replay-source} makes that comparison on one instrument. Right: the reduction against sequential training for Llama-3.1-8B (+47.0 points, the earlier work's estimator; 46.9 as conditional forgetting), Qwen2.5-7B (+75.5) and a second pair of domains on Llama-3.1-8B (+51.8), with 95\% intervals, and, on Llama-3.1-8B, the gain in retained facts mined from a real project's git history (93.5\% against 40.6\%, +52.9 points, scored by token overlap; three seeds, all positive, descriptive, no interval). ``Matched acquisition'' in the panel title means matched or better on every seed by overlapping Wilson intervals; on the second pair of domains acquisition was at parity in point estimate without certified non-inferiority, and the Llama-3.1-8B non-inferiority margin was chosen after the data. Figure~\ref{s:fig:ladder} and Appendix~\ref{app:ladder} give the full ladder, and Appendix~\ref{sec:forgetting} the git-history result.}
\label{s:fig:sharedret}
\end{figure}

\begin{figure}[t]
\begin{center}
\includegraphics[width=0.78\linewidth]{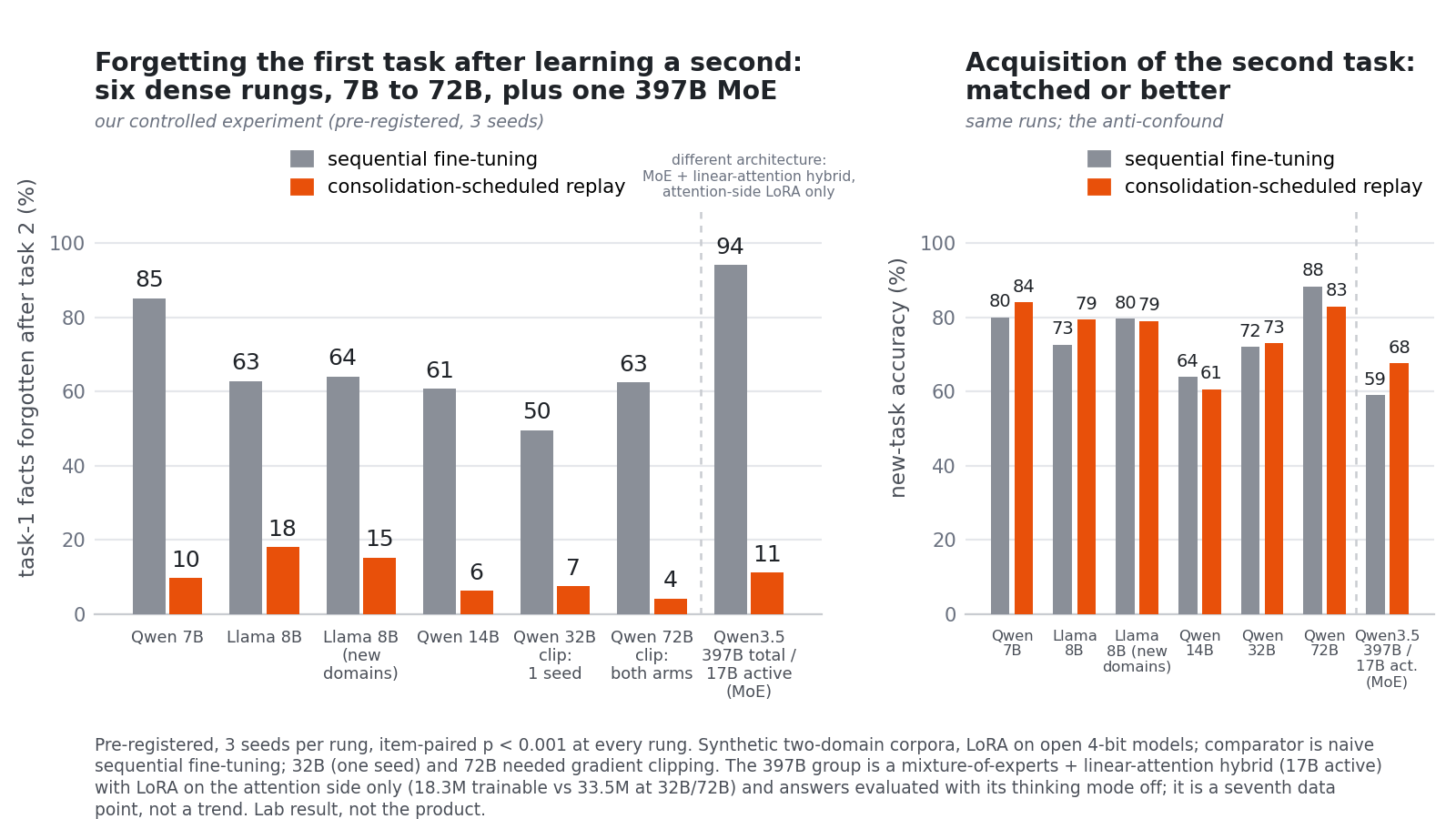}
\end{center}
\caption{The forgetting ladder, three seeds per setting, pooled. Left: conditional forgetting of the first domain after the second, under sequential fine-tuning (grey) and replay from the store (orange; the phase-1 training rows, replayed verbatim). Right: acquisition of the second domain on the same runs. The 397B-total, 17B-active group sits right of the divider because its run differs in adapted surface, training environment and evaluation prompt; it is a seventh data point, not a trend. Bars recomputed from per-item rows.}
\label{s:fig:ladder}
\end{figure}

\paragraph{Replay keeps what the model knew.}
A 4-bit LoRA learner learns one synthetic domain of facts, then a second, with or without replay from the store, which here replays the phase-1 training rows verbatim. We report conditional forgetting (first-domain facts right after phase 1 and wrong after phase 2) beside acquisition of the second domain, since a learner that learns less may also forget less.
Replay cut conditional forgetting in six dense settings on five bases from 7B to 72B and on Qwen3.5-397B-A17B, three seeds each, with an item-paired $p<0.001$ on every seed and acquisition passing the pre-registered gate on every seed (Figures~\ref{s:fig:sharedret} and~\ref{s:fig:ladder}, Table~\ref{tab:ladder-app}).
Without replay the dense bases forgot 50 to 85\% and with replay 4 to 18\%; the 397B base forgot 94.2\% without replay, a ceiling-bounded estimate, and 11.2\% with it.
Re-asked in two reworded forms on six model-instrument pairs from 7B to 72B, the replay effect held, with every interval's lower bound at or above +32.0 points (Section~\ref{s:since}).
On Qwen2.5-7B, two controls without replay, matched on new-domain training and on total optimizer steps, forgot 86.3\% and 87.5\%, against 85.2\% for sequential training and 9.8\% with replay, so extra training or extra steps do not explain the retention.
At 32B, with the sequential learner stopped at the replay learner's own acquisition level, replay still cut forgetting by 47.54 points \ci{39.05}{56.04}, a result that shares most of its data with the full-budget comparison and is not an independent replication (Appendix~\ref{sec:acqcontrol}).
Over twelve nights of the loop, replay from the store kept 98.0\% and 99.1\% of learned facts against 40.9\% and 34.4\% for step-matched training on each night's changes (Appendix~\ref{sec:nights}).
Base family, size, adapter placement and knowledge load change together along the ladder, so we make no claim about how the effect scales.

\paragraph{Which rows to replay.}
We replayed four sources while teaching Qwen2.5-7B-Instruct (4-bit, LoRA, the recipe of the ladder's Qwen2.5-7B rung) a second domain after a first, with identical steps (6,600 iterations per replay arm) and matched trained tokens (389K to 401K), and measured conditional forgetting over all 700 unchanged first-domain facts (F700, three seeds pooled, items correct after phase 1; Table~\ref{tab:e2-replay-source}).
Rows rendered from the store's current facts through templates the model had never seen (REND) forgot 5.0\% \ci{4.1}{6.1}, against 3.1\% \ci{2.4}{4.0} for replaying the kept training rows of the same 700 facts (CUR) and 73.8\% \ci{71.8}{75.8} with no replay.
The pre-registered primary contrast, REND minus CUR, is +2.1 pp \ci{+0.5}{+3.6} (contrasts average each item over its seeds before differencing, so they differ slightly from differences of the pooled rates in Table~\ref{tab:e2-replay-source}): within the 5-point non-inferiority margin, with a small edge for the kept rows.
That edge may reflect wording rather than source: the rendered templates were built to share no content words with the test questions, while the kept rows share 3 to 7 per field, and most of the gap sits in the one question family (dose) whose kept rows share ``oral''/``dose'' with its questions (+4.9 pp, 17 vs 0 discordant; without it the pooled gap is about +1.5 pp), though the question family with the most overlap (year) shows none.
On the 80-item ladder endpoint the same contrast is +5.2 pp \ci{0.0}{11.0}, which does not clear the margin at that sample size.
Keeping every training row, superseded values included (RAW), forgot 7.4\% \ci{6.3}{8.7} and gave the old value on 26\% of the 20 changed facts against 4\% for both current-only sources (+20 pp \ci{+9.2}{+31.7} vs CUR, sign test $p=0.008$).
One kept row per fact at the store's byte budget (RAWM) forgot 18.6\% \ci{16.9}{20.4}, 15.5 pp \ci{13.2}{17.9} more than REND.
Every arm passed the acquisition gate on every seed.

\begin{table}[htbp]
\caption{Replay source, Qwen2.5-7B-Instruct 4-bit, LoRA, three seeds. F700 = conditional forgetting over the 700 unchanged first-domain facts; F80 = the 80 first-domain items of the ladder's evaluation set; stale = share of the 20 changed facts answered with the old value, among those right after phase 1. Wilson 95\% over pooled item-seed rows; differences are per-item seed-averaged with an item-clustered bootstrap (10,000, seed 0). Integrity: no seed crashed mid-arm (one train header per phase-2 log, each resumed from its own phase-1 adapter; trained iterations 3,240 / 6,600 $\times$4 / 4,440 on every seed; 18 distinct adapter shas; 0 infra, blank or null rows across 66 eval files). Reproduction: phase 1 matches the saved ladder evaluation on all three seeds (0 mismatches); RAW and NR on F80 differ from the ladder run's saved replay and sequential arms by more than 10 pp on 3 of 6 comparisons, descriptive (both arms here also carry the 120 update rows). Scope: one synthetic instrument (two synthetic domains), one base model, one held-out template set, 20 changed facts; H1lit, H2, H3, H4 are secondary with no multiplicity correction. Deterministic string scorer, no language-model judge.}
\label{tab:e2-replay-source}
\centering
\small
\begin{tabular}{>{\raggedright\arraybackslash}p{1.0cm}>{\raggedright\arraybackslash}p{2.8cm}>{\raggedright\arraybackslash}p{2.3cm}>{\raggedright\arraybackslash}p{2.3cm}>{\raggedright\arraybackslash}p{1.6cm}>{\raggedright\arraybackslash}p{1.3cm}}
\toprule
Arm & Replay source & F700 forgetting & F80 forgetting & Stale (cond.) & Acq.\ gate \\
\midrule
CUR & kept phase-1 rows, unchanged facts only & 3.1\% \ci{2.4}{4.0} & 4.9\% \ci{2.7}{8.7} & 4.0\% (2/50) & pass 3/3 \\
REND & store's current facts, held-out templates & 5.0\% \ci{4.1}{6.1} & 9.2\% \ci{6.0}{14.0} & 4.0\% (2/50) & pass 3/3 \\
RAW & all kept phase-1 rows incl.\ 240 superseded & 7.4\% \ci{6.3}{8.7} & 14.6\% \ci{10.4}{20.0} & 26.0\% (13/50) & pass 3/3 \\
RAWM & one kept row per fact, store's bytes & 18.6\% \ci{16.9}{20.4} & 24.8\% \ci{19.4}{31.1} & 14.0\% (7/50) & pass 3/3 \\
NR & no replay & 73.8\% \ci{71.8}{75.8} & 75.7\% \ci{69.4}{81.1} & 2.0\% (1/50) & reference \\
\bottomrule
\end{tabular}

\medskip
\begin{tabular}{>{\raggedright\arraybackslash}p{5.0cm}>{\raggedright\arraybackslash}p{2.4cm}>{\raggedright\arraybackslash}p{5.0cm}}
\toprule
Contrast (pp, positive = first arm forgets more) & Estimate [95\% CI] & Reading \\
\midrule
H1 primary: REND $-$ CUR, F700 & +2.1 \ci{+0.5}{+3.6} & non-inferior at 5 pp; kept rows slightly ahead (wording confound, see text) \\
H1 on F80 & +5.2 \ci{0.0}{+11.0} & not non-inferior at $n=80$ \\
H1lit: REND $-$ RAW, F700 & $-2.7$ \ci{-4.4}{-1.0} & mixes in RAW's stale rows; not a ``store beats raw'' claim \\
H2: RAWM $-$ REND, F700 & +15.5 \ci{+13.2}{+17.9} & at equal bytes the rendering retains more (RAWM has 11.5\% fewer characters) \\
H3: stale RAW $-$ CUR (cond.) & +20.0 \ci{+9.2}{+31.7} & current-only replay cuts stale answers; 20 items \\
H4: CUR $-$ RAW, F700 & $-4.8$ \ci{-6.5}{-3.1} & dropping superseded rows does not cost retention \\
\bottomrule
\end{tabular}
\end{table}

\subsection{A shared store read at question time transfers two simulated contributors' repairs}
\label{s:transfer}

The third result concerns corrections that come from more than one contributor.
Two simulated contributors repaired different post-cutoff API changes and shared execution-verified packages, and a recipient trained without any of these changes faced 80 joint tasks that each need changes from both.
Retrieving the top four of the seventeen shared notes from the store at question time raised joint pass from 0\% to 24.6\% on Qwen and to 22.1\% on Llama (Holm-adjusted lower bounds +2.7 and +5.6), while for consolidating the same packages into the recipient's weights the test did not reject its null, and weights on top of the store did not add; the pre-stated reading in both families is that the store transfers the joint skill and weights do not, at this dose.
Weight-only gains did not clear the corrected threshold at this dose: +4.2pp \ci{0.0}{+10.1} on Qwen and +2.9pp \ci{0.0}{+6.0} on Llama. The two contributors' packages were unequal, 55 rows against 132, and on Qwen the larger package crowded out the smaller in the consolidated adapter (Appendix~\ref{sec:a42}).
The store effect is concentrated, with one polars cluster giving 59\% (Qwen) and 41.5\% (Llama) of store passes and only 7 and 10 of 33 clusters ever passing.

\section{From knowing a correction to using it: what training gives the weights, and where it stops}
\label{s:rename}

We test a corrected fact at four steps, from answering a question about it to using it.
The model can answer a question about the change, rank the new call first among valid candidates, write the new call at a code stub, or pass an executable task that needs it.
Software is the main testbed, since use can be checked by running the code; we also test revised scientific values, where using the value means a calculation that only comes out right with the new one.

\begin{center}
\fbox{\begin{minipage}{0.94\linewidth}\small
\textbf{Example: one rename, several questions.}
In a commit dated 2024-01-05, langchain deprecated the agent class \texttt{OpenAIMultiFunctionsAgent} and named \texttt{create\_openai\_tools\_agent} as its replacement.
We asked the untrained Llama-3.1-8B base for the replacement.
It said \texttt{OpenAIModelAgent}.
Consolidated with current-only replay (the facts as they now stand, old value left out) and asked again, it said \texttt{create\_openai\_functions\_agent} on two of three seeds (the replacement for a sibling class deprecated in the same commit).
Six rows that state the old class beside the new one fixed it on all three seeds, whether the rows were fluent rephrasings or bare \texttt{old -> new} lines.
The model also follows such rows literally. Six rows that paired the old class with another fact's new symbol, \texttt{ainvoke}, taught it to answer \texttt{ainvoke} on all three seeds.
Other phrasings of the question gave different answers.
Asked by a description of the operation, with the old class left unnamed, the bare-row learner answered correctly on two of three seeds and \texttt{create\_agent} on the third.
Asked which older API \texttt{create\_openai\_tools\_agent} had replaced, neither the bare rows nor the paired rephrasings named \texttt{OpenAIMultiFunctionsAgent} on any seed.\footnotemark
\end{minipage}}
\end{center}
\footnotetext{Item \texttt{r1ac2-superseded-036} of the second dataset, seeds 42, 123 and 456; base answer from the no-memory screen records, trained answers from the per-item eval files (Appendices~\ref{sec:results}, \ref{sec:mechanism} and~\ref{sec:reach}; rows and probes in Table~\ref{tab:example}). On the two seeds added for the five-seed experiments, 789 and 1337, the bare rows answered the old-name question on both and the rephrasings on one.}

The two subsections below follow a learned correction from the question that names the old value to a program that runs.

\subsection{How far the correction reaches}
\label{s:reach}

\begin{figure}[t]
\begin{center}
\includegraphics[width=\linewidth]{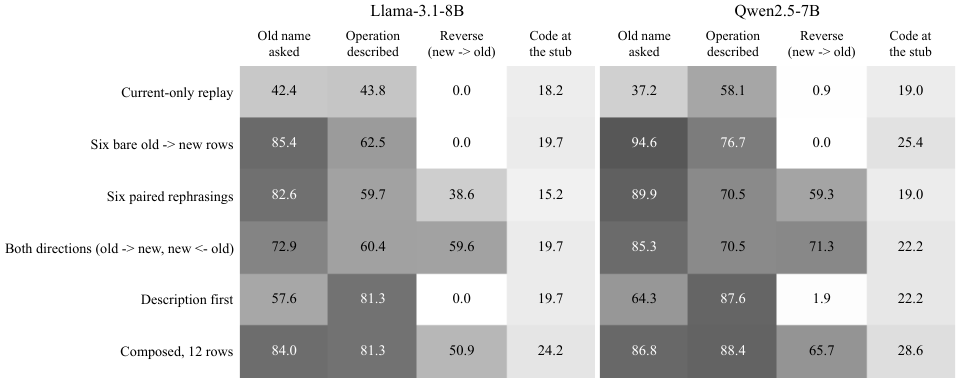}
\end{center}
\caption{One correction, four tests. Each changed fact is probed by its old name (``what replaced \texttt{old}?''), by a description of the operation that names neither symbol, in reverse (``which older API did \texttt{new} replace?'', renames only) and by a code stub that ends where the call must be written. Cells give the share answered with the correct value, three seeds pooled (48 Llama and 43 Qwen items for the first two columns, the rename items for the reverse column, 22 and 21 code items). Rows are current-only replay (718 iterations), four conditions at six rows per changed fact (802 iterations) and a composition of old-to-new, new-to-old and description-first rows at twelve rows per fact (886 iterations). The first column uses a validated subset (compare Table~\ref{tab:second}), and the five-seed reverse rates of Appendix~\ref{sec:reach} differ slightly. Audited values.}
\label{s:fig:fourtests}
\end{figure}

A learned correction reaches the questions that match the direction in which it was written (Figure~\ref{s:fig:fourtests}, Table~\ref{s:tab:reach}).
We asked the same trained adapters an operation probe, which describes what the API does and names neither symbol (two blind raters, both instances of one model family, kappa 0.923), and a reverse probe, which names the new symbol and asks which older API it replaced.
The figure's code column shows where every recipe stops: writing the new call at the stub was 18.2 and 19.0\% under current-only replay and 15.2 to 28.6\% under every other recipe, while the question columns moved by tens of points.

Asked by description, the paired learner kept 0.40 of its old-name gain on Llama and 0.24 on Qwen. The transferred part is separable from exposure to the new symbol, since the pairing beat the new-value control on this probe in both families.
Order mattered with content held fixed.
We rendered three description phrases per fact with the new symbol at the end (description first) or at the start (symbol first), six rows per fact.
Description first beat symbol first on both families and on all six seed contrasts; symbol-first rows scored 46.5\% and 59.7\%, barely above current-only replay, and description-first rows 81.3\% and 87.6\%.
The order effect matches the forward direction of the Reversal Curse \citep{berglund2023reversal,lin2024delving}, here on real facts first taught in phase 1 and then revised.
It persisted on probes written by two agents that saw neither probes nor training rows (+27.4 and +33.3pp on Llama, +30.0 and +29.4pp on Qwen); on Llama's lowest-overlap facts it was about half its value on the original probes (+18.2 \ci{+9.1}{+28.8} on 22 facts), in an analysis chosen after the data, and on Qwen's it was unchanged.

No condition with bare \texttt{old -> new} rows answered a reverse question (0 of 190 item-seed rows over five seeds at six rows on Llama, 0 of 180 on Qwen).
In the pre-registered test, writing half of six link rows new-before-old raised reverse answering from 0 to 59.6\% on Llama and 71.3\% on Qwen.
Old-name answering fell (72.9\% against 85.4\% on Llama, 85.3\% against 94.6\% on Qwen), so direction is confounded here with the number of forward rows.
Adding rows instead of splitting them removes that confound. With six bare link rows held fixed and six more rows added (neutral filler, description-first or new-before-old, matched to one another in tokens slot by slot), new-before-old rows in place of neutral filler carried the whole reverse gain (+52.6pp on Llama, +61.1pp on Qwen), and description-first rows raised the operation probe by +18.1pp \ci{+9.0}{+27.8} and +20.9pp \ci{+12.4}{+29.5}. The old-name differences were $-4.9$pp \ci{-9.7}{0.0} for new-before-old rows on Llama, at the boundary of the interference rule, and +0.0 and +0.8pp for description-first rows, whose intervals do not exclude a loss slightly beyond the 5-point margin, so both readings are unresolved (provisional; Appendix~\ref{sec:compose}).

At a fixed row budget the directions compete.
A composed replay set with two old-to-new, two new-to-old and two description-first rows in every six supported all three behaviours partially.
Paired rephrasings at the same number of rows answered the old-name question on 96.5 to 99.2\%. The composed replay set trailed by 9 to 15 points on that question and led by 12.5 to 19.4 points on the operation probe, on all twelve seed contrasts. Against this exposure-matched reference, no recipe reached our pre-registered full-adoption rule on either family.
We consider this trade-off the most consequential result for practice.

\begin{table}[htbp]
\caption{How far the correction reaches: contrasts in pp, 95\% paired-bootstrap intervals over items, three seeds, on the primary item sets (48 Llama and 43 Qwen items on the operation probe, 38 and 36 renames on the reverse probe). Composed against paired rephrasings is at twelve and eighteen rows per fact, matched in rows and iterations, not tokens. Details in Appendices~\ref{sec:reach} to~\ref{sec:compose}.}
\label{s:tab:reach}
\begin{center}
\footnotesize
\setlength{\tabcolsep}{3pt}
\begin{tabularx}{\linewidth}{@{}>{\raggedright\arraybackslash}p{0.40\linewidth}>{\raggedright\arraybackslash}X>{\raggedright\arraybackslash}X@{}}
\toprule
Contrast (probe) & Llama-3.1-8B & Qwen2.5-7B \\
\midrule
Paired vs current-only (operation) & +16.0 \ci{+4.9}{+27.8}; ratio 0.40 & +12.4 \ci{+1.6}{+23.3}; ratio 0.24 \\
Paired vs new-value control (operation) & +24.3 \ci{+15.3}{+34.0} & +19.4 \ci{+9.3}{+30.2} \\
Description first minus symbol first (operation) & +34.7 \ci{+26.4}{+43.8} & +27.9 \ci{+17.8}{+38.8} \\
Half of six link rows new-before-old vs six forward (reverse) & +59.6 \ci{+48.2}{+71.1} & +71.3 \ci{+59.3}{+82.4} \\
Composed vs paired, equal rows (operation) & 12 rows +12.5 \ci{+4.9}{+20.8}; 18 rows +18.1 \ci{+10.4}{+26.4} & 12 rows +16.3 \ci{+8.5}{+24.8}; 18 rows +19.4 \ci{+10.1}{+28.7} \\
\bottomrule
\end{tabularx}
\end{center}
\end{table}

\subsection{Knowing the correction is not using it}
\label{s:use}

Trained models recognise the new call far more often than they write it, and this difference appears before any correction is trained.
A code probe gives a task and a stub that ends where the call must be written (22 Llama and 21 Qwen items). We score whether the model ranks the new call first among five valid candidates by log-probability and whether it writes it at the stub.
The description-first learner ranked the new call first on 83\% and 78\% of these items, but wrote it on only 20\% and 22\%.
Across the trained conditions recognition ranged from 59 to 88\% and writing from 15 to 30\%, and no replay condition reached the pre-registered threshold of 50\%.
Given the correct identifier in the prompt, the untrained base wrote it at the stub on 45\% and 57\% of items, the phase-1 learner on only 9\% and 29\%, and the trained conditions on 17 to 40\%.
The first fine-tune on short question-and-answer text removes much of the base's ability to act on a supplied name at the code position, and correction training neither causes that loss nor repairs it.
The fact still reaches the code position when the model is put in answering mode there: copying the residual state at the end of the operation question into the code position raised the description-first arm's writing of the new call from 22\% to about 60\% on Qwen and from 20\% to 39 to 44\% on Llama; another fact's answer state did the same, consistent with the donor supplying an answering mode and the identifier coming from the model's own context (Appendix~\ref{sec:patching}).
On Llama, a penalty on divergence from the frozen base model's predictions on unrelated standard-library code kept old-version code at the base model's level in that first fine-tune, although the arms converged again after the procedural correction (Appendix~\ref{sec:preserve}).
On Llama, keeping the penalty on through the procedural correction and adding clauses that state what each new API does raised migration of unfamiliar programs from 6.7\% to 14.4\% (26 against 12 of 180 repairs, pre-registered, all guards met); on Qwen the same combination was not separated from procedural rows (Table~\ref{s:tab:use}, Appendix~\ref{sec:combine}).

Among the training interventions tested on executable tasks, only procedural code rows raised the pass rate, and absolute pass rates stayed low (Table~\ref{s:tab:use}).
We use 60 executable synthesis tasks, in which the model writes a program, for 20 facts in environments pinned to the library versions of the change; a program passes only when the hidden tests pass, the new API is called and the old one is not.
In a 2$\times$2 design every arm received the same corrections, names and signatures; one factor added procedural rows (varied executable tasks that use the corrected API) and the other added generic code rows with no target fact.
Procedural rows raised executable pass on both families and generic code rows had no detected effect, but absolute pass rates stayed at 7 to 17\% for the procedural arms and pass counts are small (13 of 180 Llama procedural programs, 9 of them on three pydantic facts).

On real changes released after both models' cutoffs, procedural examples improved use more than on our renames.
We mined changes from public libraries whose new API first shipped in a PyPI release uploaded on or after 2025-01-01 and that the untrained bases already knew in their old form; screens left 41 changes from 18 libraries for Qwen and 43 from 19 for Llama.
Procedural rows beat pairing on repair, 31.2\% against 2.2\% on Qwen and 22.2\% against 6.5\% on Llama, both significant after Holm correction, where the pre-registered prediction was a gain smaller than the +13.6 and +7.5 of the renames.
Here there is no phase-1 scaffold, since the bases knew the old forms from pretraining, and on the short question ``what replaces \texttt{old}?'' pairing beat current-only rows by +62.8pp \ci{+51.9}{+72.9} on Llama and +71.5pp \ci{+61.8}{+81.3} on Qwen, both significant after Holm correction (Appendix~\ref{sec:a44}; this gain also cleared its pre-registered bar with a guard not met: the pairing arm failed the HumanEval-80 guard on Qwen, and on Llama its HumanEval-80 and persistent-fact guards were inconclusive).
The pre-registered reading in both families is that the gain cleared its bar and a guard did not: on HumanEval-80, Qwen's current-only and pairing arms fell from the base's 75\% to 17\% and 20\% while the procedural arm kept 70.8\% (guard inconclusive), and Llama's procedural arm lost 14.6 points \ci{-22.1}{-7.1}, a guard failure.
On Qwen, the arms without whole-program rows also mostly stopped writing programs on the repair task (their unparseable current-only and pairing repairs are mostly early-stopped outputs with no code lines), and conditional on a syntactically valid program the procedural arm still led pairing, 31.8\% against 6.6\% (a diagnostic that selects different rows, not an endpoint; Appendix~\ref{sec:a44}).
On 40 revised scientific values (39 after Llama's screen, 37 after Qwen's), pairing plus procedural worked calculations beat current-only rows on use under the pre-registered scorer, by +32.5pp \ci{+21.4}{+43.6} on Llama and +24.3pp \ci{+14.4}{+33.8} on Qwen (retention guard inconclusive on Qwen). The comparison arms often wrote a physical unit straight after a numeric literal, a syntax error; a normalizer hashed before any normalized score, which moves such text into a comment, left the gain at +20.9pp \ci{+9.4}{+32.5} on Llama and removed it on Qwen (+0.9pp \ci{-10.4}{+12.2}), so we make no family-general claim. On Llama the gain is concentrated in the particle-physics values (Appendix~\ref{sec:a41}).
Eight knowledge editors (ROME, MEMIT \citep{meng2023memit} and six variants) and the unedited model passed 0 of 180 held-out executable tasks in both families, against 6.7\% and 12.2\% for the procedural arm, so the test records only that no correction-only method, edited or trained, improved executable use.
Every editor raised update-correctness over the unedited model (+4.2 to +38.1 points, every interval above zero) and stayed below old-to-new pairing, and only AlphaEdit passed both guards in both families (Appendix~\ref{sec:a35}).

A one-line oracle note giving the correction in the prompt beat the learned correction on Qwen by one task-seed of margin; on Llama the phase-1 model cannot act on a supplied name and so cannot use a note.
The note was also applied where it is wrong: the three local models given the note wrote the new API in 43 to 95\% of old-version programs, against 0.6 to 2.9\% for the procedural arm without a note, which wrote it in 31 to 33\% of new-version repairs.
The correction-trained Qwen adapter can still supply what an intact writer needs. Handed that adapter's answer to the operation question as an identifier hint, the intact base passed 23.4\% of the tasks, against 0\% with no hint and 28.1\% with the correct identifier (untestable on Llama, whose base passes 3.3\% even with the identifier; Appendices~\ref{sec:hybrid} and~\ref{sec:crossover}).

\begin{table}[htbp]
\caption{What moves use: contrasts in pp with 95\% bootstrap intervals, three seeds, executable programs scored by hidden tests in pinned environments. Migration repairs unfamiliar old-API programs without naming the new API (180 repairs per arm). Real post-cutoff changes: intervals clustered over changes, 43 (Llama) and 41 (Qwen) changes. $^a$Pre-registered guard on the question probes and HumanEval not met in either family; format not ruled out. $^b$Exact test misses the Holm threshold; a short-answer control added after the data explains 5.3 of the 8.2 points. $^c$Lower bound one task on one seed above zero. $^d$Llama's phase-1 model cannot act on a supplied name and so cannot use the note. $^e$HumanEval-80 guard not met (fail or inconclusive); on Llama the persistent-fact guard was also inconclusive. Details in Appendices~\ref{sec:action} and~\ref{sec:v1new}.}
\label{s:tab:use}
\begin{center}
\footnotesize
\setlength{\tabcolsep}{3pt}
\begin{tabular}{@{}p{0.35\linewidth}p{0.13\linewidth}ll@{}}
\toprule
Intervention & Measure & Llama-3.1-8B & Qwen2.5-7B \\
\midrule
Procedural rows (main effect) & executable pass & +7.5 \ci{+3.3}{+12.5} & +13.6 \ci{+8.3}{+19.4} \\
Generic code rows (main effect) & executable pass & +0.8 \ci{-0.6}{+2.5} & +1.9 \ci{-0.8}{+4.7} \\
Procedural vs exposure-matched replay & migration & +6.1 \ci{+2.8}{+10.0}$^a$ & +11.1 \ci{+3.3}{+20.6}$^a$ \\
Divergence penalty, first fine-tune & old-version code & +48.5 \ci{+39.2}{+57.3} & +8.2 \ci{+1.8}{+14.6}$^b$ \\
Penalty kept on + clauses vs procedural & migration & +7.8 \ci{+2.2}{+14.4} & +0.6 \ci{-6.7}{+7.2} \\
Oracle note to phase-1 model vs procedural & migration & $-3.3$ \ci{-8.9}{+1.7}$^d$ & +13.3 \ci{+0.6}{+27.2}$^c$ \\
Procedural minus pairing, real post-cutoff changes & repair pass & +15.8 \ci{+9.3}{+23.0}$^e$ & +29.0 \ci{+21.7}{+36.6}$^e$ \\
\bottomrule
\end{tabular}
\end{center}
\end{table}

\paragraph{The weights, a note in the prompt, and the store.}
A correction trained into the weights reaches the questions that match the direction in which it was written (Section~\ref{s:reach}), and trained models recognise the new call far more often than they write it (Section~\ref{s:use}).
As reported in Section~\ref{s:use}, a one-line oracle note in the prompt beat the learned correction on Qwen by one task-seed of margin (on Llama the phase-1 model cannot use a note), and the models given it also applied it where it is wrong.
In the two-contributor test, the pre-stated reading in both families is that the store read at question time transfers the joint skill and weights do not, at this dose (Section~\ref{s:transfer}).

\section{Further results on the store}
\label{s:working}

\begin{figure}[p]
\begin{center}
\includegraphics[width=\linewidth,height=0.9\textheight,keepaspectratio]{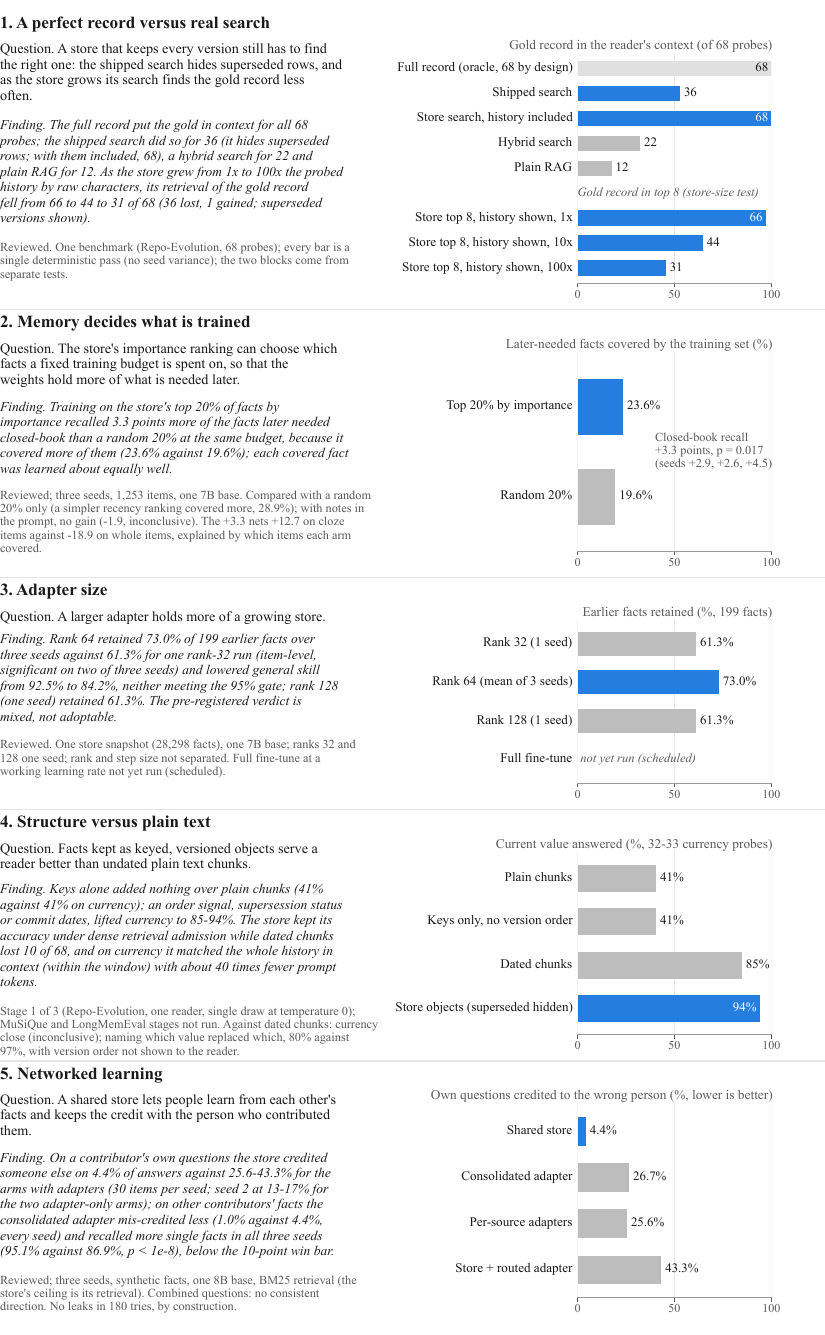}
\end{center}
\caption{Five questions about memory and continual learning, each beside its reviewed evidence and finding; blue marks the arm each question is about. Sources: Sections~\ref{s:working} and~\ref{s:since}, Figure~\ref{s:fig:capacity}, Appendix~\ref{sec:readstore}, and Appendix~\ref{s:record} for row 5; row 4 is a structure ablation with a deterministic token-overlap scorer.}
\label{s:fig:overview}
\end{figure}

Figure~\ref{s:fig:overview} sets five questions about memory and continual learning beside the reviewed evidence and the finding for each.

\paragraph{One person's working store.}
After one night of training on a fixed subset of 3,000 facts from one person's working memory, Qwen2.5-7B and Qwen3.6-35B-A3B (\texttt{mlx-community/Qwen3.6-35B-A3B-4bit}) recalled 94.0 and 98.1\% of the facts behind the use items and applied them on 33.3 and 40.0\% of use items, against 4 and 6\% with no adapter. These results show the same difference between recalling and using a fact on ordinary notes from real work.
On the second night, the 62 retention facts replayed that night held at 79.0 and 79.6\% and the 137 that were not fell to 29.9 and 30.7\%.
On night-1 use the larger base showed no detectable difference (+6.7 points \ci{-4.3}{+18.0}), which we read as no difference larger than the interval at this scale with this adapter, not as a finding that larger bases do not help (Appendix~\ref{sec:realstore}).

\paragraph{Configuration history.}
On a separate benchmark of configuration history (68 probes), with a record in the prompt that holds the gold answer for every probe, an adapter trained on the store added no accuracy detectable at this precision on Llama-3.1-8B (53 against 52 of 68).
With no record in the prompt, the trained adapter answered 17 of 35 supersession probes against 3 for a format control, and no gain was detected on facts held out of its training.
The store's shipped search returns live rows only, and turning on history in the search gave 18 of 35 supersession answers with no training; on that search the trained adapter also scored 18 (descriptive, uncorrected).
As the store grew from 1$\times$ to 100$\times$ the probed history, its retrieval of the gold record fell from 66 to 44 to 31 of 68 probes (Appendix~\ref{sec:readstore}).

\paragraph{The store can choose what is trained.}
On the working store (Qwen2.5-7B, three seeds, 1,253 items), training on the store's top 20\% of facts by importance recalled 3.3 points more of the facts later needed closed-book than training on a random 20\% at the same budget ($p = 0.017$), because it covered more of them (23.6\% against 19.6\%); each covered fact was learned about equally well by both arms, and the pooled gain nets +12.7 points on cloze items against $-18.9$ on whole items, a split explained by which items each arm covered.
The comparison is with a random 20\% only. In a coverage count we did not train on, simpler rankers such as recency covered more of the later-needed facts (28.9\%) than the importance score did. With retrieved notes in the prompt, the top 20\% was not better than a random 20\% ($-1.9$ points, inconclusive) and was 2.2 points below training on every fact.

\paragraph{Forgetting one source.}
On Repo-Evolution, where every question names its source file, routed per-source adapters forget deleted facts as well as a full retrain (within 2 items) and keep other facts within 5 pp, at about a quarter of the retrain iterations (Llama-3.1-8B, five file-level sources, three seeds).
Without the file path in the question, kept recall fell 16.7 points below the retrain. The retrain itself reproduces 20 to 31\% of deleted items from naming conventions, so forgetting as well as a retrain does not make deleted values unrecoverable. On long deleted targets the routed adapters reproduced more by the same conventions than the retrain did (18 against 11 of 62). The kept result nets a +8.3-point gain on the retrained source against a $-4.7$-point deficit on the others (Appendix~\ref{sec:storeimp}).

\paragraph{Credit for other people's facts.}
With other people's facts (row 5 of Figure~\ref{s:fig:overview}; a synthetic test in which three contributors teach a fourth, Llama-3.1-8B, three seeds, BM25 retrieval), on the recipient's own facts the arms that carry contributions in weights credited someone else on a quarter or more of questions (26.7\% for the consolidated adapter, 25.6\% for routed per-source adapters, 43.3\% for the store with routed adapters) against 4.4\% for the store alone, with 30 own items per seed; for the consolidated and routed adapters the lower interval bounds sit under the pre-registered 20\% bar and one seed is under it, while the store with routed adapters stayed above it in every seed (Appendix~\ref{sec:storeimp}).

\paragraph{Structure against plain text.}
Kept as keyed, versioned objects with superseded rows hidden, the facts let a reader answer the current value on 94\% of currency probes (31 of 33) against 41\% for plain text chunks (13 of 32); keys alone added nothing (13 of 32), and an order signal, supersession status or commit dates, lifted currency to 85 to 94\% (row 4 of Figure~\ref{s:fig:overview}; Repo-Evolution, one Gemma-4-31B reader, a single draw at temperature 0, stage 1 of 3; against dated chunks the currency difference was inconclusive).

\section{Row format, question wording and adapter rank}
\label{s:since}

This section reports three further results; each was recounted from the per-item files by the auditor, and none changes a result reported above.

\paragraph{How facts are written into training rows.}
On 542 facts from the working store of Section~\ref{s:working}, we trained Qwen2.5-7B-Instruct (4 bits, LoRA rank 64) with 36 training rows per fact in every cell and three seeds for the cells reported here, under a pre-registered protocol and one amendment.
The current recipe (two statements and two chat-format question-answer rows per fact, plus general replay) answered 51.5\% of the questions in a reworded form (``remind me what I wrote down under \ldots''), and the recipe used in the 31-night stream (four statements and two raw question rows, with no chat template and no general replay) answered 73.7\%, a gain of +22.3 points (per seed +21.4, +24.9 and +20.5; $n = 542$ per seed; exact McNemar, Holm-adjusted over seeds, $p < 10^{-12}$ on each).
It lowered accuracy on the original probe wording from 98.6 to 90.3\% ($-8.2$ points, significant on every seed), while accuracy on a generic rewording changed little ($-1.9$ points, not significant).
The recipe combines render count, raw-text rows and no general replay; this test does not separate their effects. The reworded form is one fixed template.
At the same 36 rows per fact, training on 3,000 facts (a superset of the 542) instead of 542 lowered reworded accuracy on the same 542 facts from 51.5 to 34.3\% ($-17.2$ points; per seed $-15.3$, $-17.3$ and $-19.0$, significant on each), with the original wording unchanged (+0.1 points) and the generic rewording also lower (93.9 to 85.2\%, $-8.7$ points; per seed $-6.3$, $-13.1$ and $-6.6$).
The larger run is also 5.5 times longer with 5.5 times more general-row repeats, so ``size'' here includes both, and the two cells ran on different Apple-silicon chips on every seed.
The $p$-values measure item noise within a seed; the per-seed ranges measure spread between seeds.

\paragraph{Reworded questions on earlier results.}
Without retraining, we asked the saved adapters each question in two reworded forms, a generic one and a ``remind me'' one, written by Llama-3.3-70B and filtered to share no 4-gram with the training rows or the original questions; every original-wording answer reproduced the saved answer (0 label differences).
On the 31-night stream (night 31, three seeds), the nightly model answered 97.3\% \ci{96.2}{98.2} of 417 current-fact questions in the ``remind me'' form, the same as in the original wording (0.0 \ci{-0.8}{+0.8}), and gave the outdated value in 0.1\% \ci{0.0}{0.4} (one answer) on the 238 changed facts.
The generic form gave 96.3\% ($-1.0$ \ci{-2.1}{0.0}), but 37\% of its questions share a 3-gram with a training row, so the result rests on the ``remind me'' form.
Only the question stem was reworded, and the 184 two-hop questions were not.
On the forgetting ladder, the replay effect (forgetting without replay minus forgetting with it) held in both reworded forms on six model-instrument pairs on five bases, Llama-3.1-8B (two instruments) and Qwen2.5-7B, 14B, 32B and 72B, with every interval's lower bound at or above +32.0 points and the same sign on all three seeds of every row (at 72B the arms are the learning-rate-matched ones).
The absolute levels (first-domain accuracy and second-domain acquisition) were mostly not resolved at the pre-registered $-5$-point margin with 100 questions per domain: seven of twelve level cells on the first 8B instrument and the 7B base (four on the 8B, three on the 7B), fifteen of eighteen on 14B, 32B and the second Llama instrument, and two of six at 72B.
No cell was wording-sensitive (no interval wholly below $-5$).
The largest drops were on the second Llama instrument under the ``remind me'' form: $-9.3$ \ci{-15.0}{-4.0} on second-domain acquisition with replay and $-8.5$ \ci{-13.9}{-2.7} on first-domain accuracy, the latter concentrated in two numeric question families.
The rewordings use a few templates per relation.
The five rungs on the first instrument (Llama-3.1-8B and Qwen2.5-7B to 72B) share the same 200 questions and rewordings and so are not independent tests of the wording. The second Llama instrument has its own questions and rewordings, regenerated once after a failed spot check.
The spot checks were the analyst's own, the intervals are item-clustered with the three seeds held fixed, and the 397B base was not re-asked.

\paragraph{Adapter rank on the working store.}
\begin{figure}[t]
\begin{center}
\includegraphics[width=\linewidth]{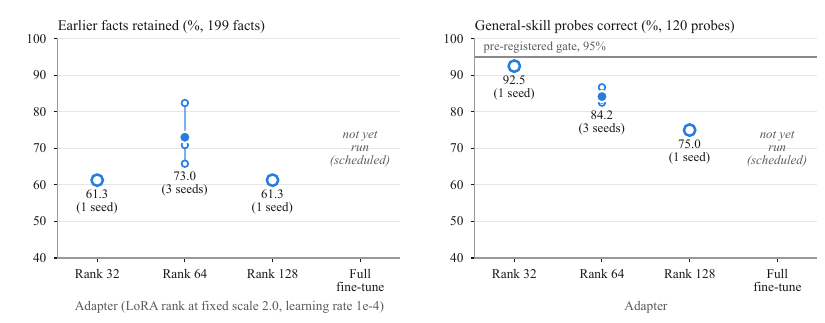}
\end{center}
\caption{Adapter capacity on the working store (2026-11-14 snapshot, 28,298 facts; Qwen2.5-7B-Instruct at 4 bits, full rebuilds at learning rate $10^{-4}$ and LoRA scale 2.0). Left: retention of 199 earlier facts. Right: accuracy on 120 general-skill probes, with the pre-registered 95\% gate. Filled markers are three-seed means with each seed shown as a small open marker; large open markers are single seeds. At a fixed scale a larger rank also takes a larger effective step, so rank and step size are not separated. An exploratory full fine-tune at learning rate $10^{-5}$ did not learn the store (4.0\% retained) and is not a capacity reading; a full fine-tune at a working learning rate is scheduled and shown as not yet run. No memory-only reference was measured on these probes.}
\label{s:fig:capacity}
\end{figure}
On full rebuilds of the working store's 2026-11-14 snapshot (28,298 facts; Qwen2.5-7B-Instruct at 4 bits, learning rate $10^{-4}$, LoRA scale 2.0; Figure~\ref{s:fig:capacity}), rank 64 retained 73.0\% of 199 earlier facts over three seeds (82.4, 65.8 and 70.9\%), against 61.3\% for rank 32 at one seed.
The gain was significant on two of the three seeds (item-level exact McNemar against the one rank-32 run), and the pre-registered verdict is mixed, not adoptable.
Rank 64 lowered accuracy on 120 general-skill probes to 84.2\% (99, 104 and 100 correct) against 92.5\% for rank 32, worse on all three seeds (significant on two), and neither met the 95\% gate.
Rank 128, at one seed and provisional, retained 61.3\% and scored 75.0\% on the general-skill probes; at a fixed scale it takes a larger effective step, so rank and step size are not separated.
Rank 64 raised retention on average and lowered general skill on this snapshot and base, rank 128 did not raise retention at one seed, and whether larger adapters lift the capacity limit remains open.

\section{How the results connect to the Sapience architecture}
\label{s:arch}

The work began from a memory that keeps a language model current by replaying facts into it \citep{sapience2026arch}.
Replaying only current facts (with the changed facts identified from git history) removed every stale answer when updates conflicted, but the share of changed facts answered with the new value rose only from 45.7 to 58.0 percent, and no replay at all scored 61.7.
We therefore asked what replay must contain for the model to learn a correction and then use it.
The architecture report describes a store of atomic knowledge objects with provenance, connected by typed edges, loosely modelled on the way a brain pairs a fast memory with slow learning \citep{sapience2026arch}.
When a fact changes, a supersedes edge marks the old value invalid while keeping it as evidence, retrieval answers from the store's current view, and consolidation renders training rows from that view for a sleep-stage adaptation of the weights \citep{sapience2026arch}.
This paper tests the parts of that loop that involve the weights: what the training rows must say for a superseded fact to be learned and used (Sections~\ref{s:learn} and~\ref{s:rename}), whether replay from the store protects previously acquired knowledge (Section~\ref{s:noforget}), and how reading the store at question time compares with the trained weights (Sections~\ref{s:learn}, \ref{s:transfer} and~\ref{s:working}).
Given the results of Sections~\ref{s:learn} and~\ref{s:rename}, a versioned store that consolidates into weights should turn each supersession edge into rows that state the correction in each direction it will be asked and, where the fact is used in code, into procedural examples.

\section{Related work}
\label{s:related}

Rehearsal is standard in continual learning \citep{robins1995rehearsal,rolnick2019er,vandeven2020brain,ibrahim2024continual}, and continual knowledge learning \citep{jang2022ckl} is the closest benchmark framing.
Updates that state only the new value do move the edited target under counterfactual editing \citep{meng2023memit} and LoRA fine-tuning at 150 pairs per fact \citep{zhang2026popular}, so our null for new-value-only replay holds at matched rows and steps and at six rows, not in general.
The closest prior work is CURE \citep{tran2026cure}, which trains code models to suppress a deprecated API and promote its replacement, and masked fine-tuning \citep{pan2025maskedft} resists the Reversal Curse when new knowledge is injected; neither was run as a baseline here.
The Reversal Curse and its dependence on the order of training text \citep{berglund2023reversal,lin2024delving,xu2023bake} predict our order effect.
CodeUpdateArena \citep{liu2024codeupdatearena} reports that API updates fail to reach program synthesis on synthetic changes; we have not yet run it.
We tested eight model editors, among them ROME and MEMIT \citep{meng2023memit}. We did not test ripple effects \citep{cohen2024ripple} or lifelong editors \citep{wang2024wise}.
The store and the store-derived replay studied here are described in our architecture report \citep{sapience2026arch}.
\citet{behrouz2026sleep} consolidate in-context knowledge into new low-rank experts and report that plain fine-tuning barely incorporates new facts (SQuAD 31.9 for the base model, 33.4 after fine-tuning); they do not address facts that were replaced or went out of date, which is the case studied here.
Appendix~\ref{sec:related} describes the relationship to prior work in more detail.

\section{What the experiments do not show yet}
\label{s:open}

Table~\ref{s:tab:open} lists each gap stated in the full text (its limitations, Appendices~\ref{sec:slimits} and~\ref{sec:limits}, and its discussion) and the experiment that would close it.
The rows concern the scope of the bases and update streams, the instruments and who wrote and rated them, and the statistics and guards behind the later experiments; each pairs a gap with the experiment we propose to close it.

\begin{table}[htbp]
\caption{Gaps and the experiment that would close each. The gaps are those stated in the full text; the experiments are proposed.}
\label{s:tab:open}
\begin{center}
\footnotesize
\setlength{\tabcolsep}{3pt}
\begin{tabularx}{\linewidth}{@{}>{\raggedright\arraybackslash}p{0.47\linewidth}>{\raggedright\arraybackslash}X@{}}
\toprule
Not shown yet & Experiment that would close it \\
\midrule
The update results use one 8B-class base per family at 4 bits with LoRA rank 16, and two-phase sequences rather than long streams of updates, apart from the single 31-night stream. & The bare-row and procedural recipes on larger bases and on long streams of updates. \\
Value flips were at or near ceiling and remain untested. & A flip dataset screened so that current-only replay starts below ceiling. \\
Probes, description phrases and code tasks were written and rated by instances of one model family; no human wrote or rated them. & Human-written probes and human validity ratings on a sample of each instrument. \\
The later experiments use mostly three seeds per family on 20 to 56 facts, and their several hundred intervals carry no correction for multiplicity except where stated, so an interval that excludes zero is descriptive. & A confirmatory rerun of the headline contrasts on fresh items under one stated correction. \\
In the experiments on real post-cutoff changes, revised scientific values and two contributors, every primary met on a trained arm carries a guard that was not met in at least one family. & A rerun in which the HumanEval guard is met, for example with the divergence penalty kept on during the correction. \\
The second pre-registered instrument, CodeUpdateArena, was not run; CURE and masked fine-tuning were not run as baselines. & Run CodeUpdateArena and both baselines on the executable instrument. \\
The store contrast compares the same recipient with and without retrieval and has no guard of its own, and its result rests mostly on few libraries. & More fact-set clusters, so that no single library carries the store effect. \\
Whether larger adapters lift the capacity limit (Section~\ref{s:since}: rank 64 raised retention on average over three seeds at a cost in general skill, mixed, not adoptable; rank 128 has one seed). & Rank 128 at a matched step size and more seeds of ranks 32 and 128. \\
The configuration-history results rest on one benchmark of 68 probes and synthetic stores; the history-aware and dense-admission results are provisional and untested on a real user's store. & The same contrasts on a real user's store, scored on reader accuracy. \\
The importance, forgetting and contributor tests each use one 7B or 8B base and three seeds; relevance in the importance test was marked by one model judge with no agreement check. & A second base, and a human or second-judge agreement check on relevance. \\
No claim about how the retention effect scales. & A same-family size sweep with adapter placement held fixed. \\
\bottomrule
\end{tabularx}
\end{center}
\end{table}

\section{Conclusion}
\label{s:concl}
In our experiments, retaining previously acquired knowledge proved the most tractable part of continual learning. When replay from the store covered the earlier facts (here the phase-1 training rows, repeated verbatim), forgetting fell from 50 to 85\% without replay to 4 to 18\% with it in six dense settings from 7B to 72B, and from 94.2\% to 11.2\% on a 397B mixture-of-experts model. On Qwen2.5-7B, rows rendered from the store's current facts held forgetting within 5 points of replaying the kept rows (5.0\% against 3.1\%, with 73.8\% for no replay), whereas retaining superseded rows in the replay set brought back the old value on 26\% of changed facts against 4\%.

Learning that a fact had changed required a stated correction. Current-only replay left Llama-3.1-8B at 39.9\% on the changed facts of our second dataset, whereas six paired rephrasings brought it to 81.5\% and six bare \texttt{old -> new} rows to 86.9\% (95.5\% on Qwen2.5-7B).
For the question that names the old value, six one-line rows per changed fact suffice and cost less than rephrasings (six bare rows is the dose tested at five seeds, three at three seeds only).
The learner acquires the correction in the form and direction in which it was written, so that six wrong pairings lowered it to 23.8\% on Llama and 16.7\% on Qwen, and reverse answering rose from 0 to 59.6\% and 71.3\% when half the rows were written new-before-old.
Once the row budget is fixed the directions compete, and a composed replay set trailed paired rephrasings by 9 to 15 points on the old-name question and led by 12.5 to 19.4 points when the question described the operation.

Performance on using a correction was much lower than on knowing it. Trained models ranked the new call first on 59 to 88\% of code probes but wrote it on 15 to 30\%, and only procedural code rows raised executable pass, which stayed at 7 to 17\% on synthesis tasks. On repairs for real changes released after the models' cutoffs, procedural rows repaired 22.2\% (Llama) and 31.2\% (Qwen) of programs against 6.5\% and 2.2\% for pairing, with the HumanEval guard not met.

Reading the store at question time matched or exceeded the trained weights on the Wikidata stream and in the two-contributor test. A consolidated adapter scored higher on other contributors' single facts (95.1\% against 86.9\%), and so did a trained adapter on supersession probes against a search that serves only current rows (17 against 8 of 35).
On the 31-night Wikidata stream the adapter answered 97.3\% and retrieval from the same store 99.5\%.
With two simulated contributors, the shared store raised joint pass from 0\% to 24.6\% on Qwen and 22.1\% on Llama, whereas weight-only gains did not clear the corrected threshold at this dose (+4.2pp \ci{0.0}{+10.1} on Qwen and +2.9pp \ci{0.0}{+6.0} on Llama), and the two contributors' packages were unequal, 55 rows against 132.

Our results suggest that a versioned store that consolidates into weights should turn each supersession edge into rows that state the correction in each direction it will be asked and, where the fact is used in code, into procedural examples, and that the row budget matters, because these demands compete.

What the weights should carry when the store can be read remains an open question. One answer is version scope. With a one-line correction note in the prompt, the model wrote the new API in 43 to 95\% of old-version programs, against 0.6 to 2.9\% for procedural weights without a note.
On the Wikidata stream the weights learned the updates but added nothing over retrieval. On Qwen, however, the correction-trained adapter still supplied what an intact writer needed. Given that adapter's answer as an identifier hint, the untrained base passed 23.4\% of the executable tasks, against 0\% with no hint.
We would be glad to hear from anyone who tests the bare-row recipe on value flips, on long streams of updates or on knowledge outside software.

\section*{Authorship}
\label{s:authorship}
This work is by the Sapience Labs team; Oliver Zahn led it and is the corresponding author.

\section*{Data availability}
Appendix~\ref{s:record} reports the experimental setup and full results, and the appendices after it give every hyperparameter, amendment, sensitivity analysis and per-experiment detail.
Code, datasets, corpora, pre-registrations with sha sidecars, per-item eval files and the independent recount reports are available from the authors on request.
Preregistration minutiae, run logs, per-seed tables and audit trails that earlier versions of this paper carried in the appendix, and the fuller main text of an earlier version, are in the supplementary record (available on request), each unchanged.

\subsubsection*{Reproducibility statement}
All training runs on Apple-silicon MLX with sha-recorded scripts, seeds, dataset locks and corpora. Every run writes per-item eval files, completion markers with row counts, and adapter shas. Each experiment was recounted from the per-item files by a separately prompted language-model auditor with a re-implemented scorer and bootstrap before any number was quoted. Training is bit-reproducible across processes on the run machine and build tested, an M5 Max with mlx\_lm 0.29.1; the scope is that box and build. The direction, recognition and executable-use experiments of Sections~\ref{s:reach} and~\ref{s:use} (Appendices~\ref{sec:howfar} to~\ref{sec:moves} and~\ref{sec:reach} to~\ref{sec:action}) also ran on two Mac Studio machines; each change of machine was gated by retraining or re-decoding a banked cell and matching it bit for bit or row for row. The experiments of Appendix~\ref{sec:beyond} (real post-cutoff changes, revised scientific values, the two-contributor test and the editing baselines, reported in Sections~\ref{s:transfer} and~\ref{s:use}) were trained and decoded on the two Mac Studios, with each family's placement fixed by a dated amendment before its data, and graded on one of them.

\subsubsection*{AI use statement}
AI coding and writing tools, including Anthropic's Claude Code, OpenAI's Codex and Sapience itself, assisted with software development, experiment execution, generation of test items, analysis scripts and editing of the text, under the authors' direction. The authors designed the hypotheses, experimental arms and success criteria, reviewed the code, data and text, and are responsible for the content. Every reported value comes from the recorded per-item evaluation files, scored by a deterministic scorer or by execution; no language model judged any answer.

\FloatBarrier
\bibliography{main}
\bibliographystyle{plainnat}

\appendix
\section{Experimental setup and full results}
\label{s:record}
This appendix reports the setup and the full results of the experiments summarised in the main text, with their discussion, related work and limitations; figures and tables identical to those of the main text are not repeated, and are referenced there. The appendices that follow carry the full record of each experiment. Where this appendix calls the forgetting ladder's replay generated from the store, the ladder replays the phase-1 training rows verbatim (Section~\ref{s:noforget}).

\subsection{Overview and a worked example}
\label{sec:intro}

A deployed language model is a frozen snapshot of a world that keeps changing.
Libraries rename functions, defaults flip and measured values are revised.
The usual remedy is to retrain on current data, but retraining leaves a question open.
What must the new data say about a change for the model to act on it?

In our experiments the form of an update shaped how far it reached.
A correction can land at answering a question about the change, at ranking the new call first, at writing it, or at code that runs.
We test corrected facts at each of these steps, which form a ladder from knowing a fact to using it.
Learning the short answer took a handful of rows per fact.
Using it lagged far behind, and which rungs a correction reached depended on how it was written (Figure~\ref{s:fig:fourtests}).

Filtering stale data out of replay, a natural default for continued pretraining, consolidation or distillation, does not by itself teach the new value, at least for the renames we tested.
For updates to deployed models this suggests putting the correction itself into the training data, written the way the model will need to use it.

\begin{center}
\fbox{\begin{minipage}{0.94\linewidth}\small
\textbf{Example: one rename, several questions.}
In a commit dated 2024-01-05, langchain deprecated the agent class \texttt{OpenAIMultiFunctionsAgent} and named \texttt{create\_openai\_tools\_agent} as its replacement.
We asked the untrained Llama-3.1-8B base for the replacement.
It said \texttt{OpenAIModelAgent}.
Consolidated with current-only replay (the facts as they now stand, old value left out) and asked again, it said \texttt{create\_openai\_functions\_agent} on two of three seeds (the replacement for a sibling class deprecated in the same commit).
Six rows that state the old class beside the new one fixed it on all three seeds, whether the rows were fluent rephrasings or bare \texttt{old -> new} lines.
The model also follows such rows literally. Six rows that paired the old class with another fact's new symbol, \texttt{ainvoke}, taught it to answer \texttt{ainvoke} on all three seeds.
Other phrasings of the question gave different answers.
Asked by a description of the operation, with the old class left unnamed, the bare-row learner answered correctly on two of three seeds and \texttt{create\_agent} on the third.
Asked which older API \texttt{create\_openai\_tools\_agent} had replaced, neither the bare rows nor the paired rephrasings named \texttt{OpenAIMultiFunctionsAgent} on any seed.\footnotemark
\end{minipage}}
\end{center}
\footnotetext{Item \texttt{r1ac2-superseded-036} of the second dataset, seeds 42, 123 and 456; base answer from the no-memory screen records, trained answers from the per-item eval files (Appendices~\ref{sec:results}, \ref{sec:mechanism} and~\ref{sec:reach}; rows and probes in Table~\ref{tab:example}). On the two seeds added for the five-seed experiments, 789 and 1337, the bare rows answered the old-name question on both and the rephrasings on one.}
The same pattern runs across the corrected facts and into code, where trained models rank the new call first among valid alternatives far more often than they write it (Figure~\ref{s:fig:fourtests}).

The experiments began from a narrower question.
A memory that keeps a language model current replays facts into it; when one of those facts has changed, should the replay say so (``X is no longer true; Y replaced it''), or is it enough to leave the old value out?
Earlier work on such a memory \citep{sapience2026arch} had tried leaving it out: replaying only current facts (with the changed facts identified from git history) removed every stale answer when updates conflicted, but the share of changed facts answered with the new value rose only from 45.7 to 58.0 percent, and no replay at all scored 61.7.
So the question became what the replay has to say for the learner to learn a correction, and then to use it.
The store behind these experiments was not built for continual learning.
It began as a store of knowledge objects, each an atomic fact recorded with who contributed it and where it came from, so that credit and provenance could be traced.
Keeping those objects connected, and keeping every version of a fact instead of overwriting it, gave the store several linked layers, loosely modelled on the way a brain pairs a fast memory with slow learning, and the same store proved useful for reasoning over long contexts \citep{sapience2026arch}.
A store that grounds a model's reasoning in sourced, versioned facts is also what the model needs in order to keep learning from it, and that use is what these experiments test.
Software is the main testbed, since use can be checked by running the code; we also test revised scientific values, where using the value means a calculation that only comes out right with the new one.

The rungs of the ladder are answering a question asked by the old name, by a description of the operation, or in reverse; ranking the new call first among valid candidates; writing it at a code stub; and passing an executable task that needs it.
With other content held fixed, each rung moved under a different form of replay: paired rows the old-name question, description-first rows the operation question, new-before-old rows the reverse question, and procedural code rows executable use.
At a fixed row budget these forms competed, so a gain on one question could cost another.

Sections~\ref{sec:learn} to~\ref{sec:moves} climb the ladder on mined renames; Section~\ref{sec:beyond} drops the phase-1 scaffold for real post-cutoff library changes and revised scientific values and compares a shared store with weights; Section~\ref{sec:retention} reports retention on bases from 7B to 397B, Section~\ref{sec:wikidata} runs the nightly loop for 31 nights on a public stream of Wikidata edits, Section~\ref{sec:realstore} runs it on one person's working store, and Section~\ref{sec:readstore} asks what reading the store at question time depends on.

\subsection{Datasets, models and training protocol}
\label{sec:setup}

In the complementary-learning-systems loop \citep{mcclelland1995cls}, facts are written to a fast store and a slow learner absorbs them through replay (Figure~\ref{fig:schematic}).
The store holds atomic facts with provenance, and when a change to a fact is recorded under the same key, it keeps both values with an edge that marks the old one as superseded (here the changes and their pairing come from git history).
Consolidation trains a LoRA adapter in two phases, phase 1 on the facts as they first stood (including values that later change) and phase 2 on new facts plus a replay set generated from the store.
We score retention on persistent facts, acquisition on novel facts, and update-correctness (the new value) and stale-persistence (the old value) on changed facts, with a deterministic scorer that matches symbols and numbers, so no language model judges any answer.

\paragraph{Replay conditions.}
Current-only replay adds phase-1 rows for facts that did not change, which is the store's current view.
The other conditions add, for each changed fact, rephrasings giving only the new value, paired rephrasings that state the old value beside the new (``In \{repo\}, the API for this operation was \texttt{old}; it is now \texttt{new}''), bare \texttt{old -> new} rows, or bare rows that pair the old symbol with another changed fact's new symbol.
Conditions with matched rows also have matched optimizer steps, and every condition on a seed starts from the same phase-1 adapter (Appendix~\ref{sec:setting}).

\paragraph{Data and models.}
We mine real renamed APIs and flipped defaults from repository history, each dated after the bases' 2023-12-01 cutoff and screened so that the untrained base knew neither value.
The first dataset has 150 items with 27 changed facts (django, vllm, litellm, hfhub and aider); the second has 247 items with 56 changed facts (46 renames) from 20 commits in polars, scikit-learn, pandas, langchain and pydantic, and its pre-registration was locked before mining.
Value flips were at ceiling under current-only replay on both datasets, so the gain we report is a gain on renames and flips remain untested.
The bases are Llama-3.1-8B-Instruct and Qwen2.5-7B-Instruct at 4 bits with LoRA, with three seeds (five for the five-seed experiments).
Contrasts are paired bootstraps over items with an item's seeds kept together, reported as 95\% intervals in brackets; retention is non-inferior when the one-sided 97.5\% lower bound clears a pre-registered margin of $-5$pp.

\paragraph{Pre-registration.}
Every update experiment, every rung of the forgetting ladder and the 32B control were pre-registered with hashed protocols; the experiments of Sections~\ref{sec:howfar} to~\ref{sec:beyond} were added after a first version of this work circulated, each as a hashed addendum, and a separately prompted language-model auditor recounted every number from per-item files.
Readings that rest on a single seed, on an analysis chosen after the data or on a rule met only at its boundary are marked provisional, and amendments (two of them written after counts were seen) are disclosed in the appendix beside their numbers; several readings of the later experiments were reworded after audit.

\subsection{Learning the correction}
\label{sec:learn}

The learner reproduces the old-to-new pairings stated in replay, including deliberately incorrect ones (Table~\ref{s:tab:learn}; conditions in Figure~\ref{fig:ablation}).

On the second dataset, six paired rephrasings raised update-correctness on Llama on all three seeds, from 39.9\% to 81.5\% pooled (from 36.4\% to 83.9\% at five seeds), while six rephrasings of the new value alone scored 32.7\%, so against that control the pairing gain was +48.8pp \ci{+39.9}{+57.7}.
The gain replicated on the first dataset and on Qwen2.5-7B (Table~\ref{s:tab:learn}), although on Qwen's first dataset an interval that resamples the five families spans zero.
Rephrasings with explicit staleness wording scored the same 95.1\% as plain paired rephrasings on the first dataset and cost retention (89.9\% against 95.8\%), so the marker added no observed update-correctness benefit beyond the pairing.
Stale answers stayed at 1 of 168, three rephrasings cleared the retention margin at five seeds on both bases, and six failed it at five seeds on Qwen on both datasets.

The correction does not need fluent text.
A single bare \texttt{old -> new} row per changed fact raised update-correctness from 39.9\% to 57.7\%, 0.43 of the pairing gain.
Six bare rows reached 86.9\% on Llama and 95.5\% on Qwen, and six rephrasings at matched rows and steps were not better; at five seeds on Llama the two scored 84.3\% and 83.9\%.
At five seeds on Qwen the bare rows led, +4.2pp \ci{+0.4}{+8.5}, a lower bound one item-seed above zero with four of five leave-one-seed-out intervals including zero, so the two families' five-seed readings are reported separately.
The rephrasings carried more tokens than the bare rows, so this comparison is silent on form in general.

The learner follows the stated pairing.
Six bare rows that pair each old symbol with another changed fact's new symbol lowered update-correctness to 23.8\%, below current-only replay and below no replay, and the learner gave the wrong symbol it had been taught on 64 of 168 answers and the old symbol on none (one kind of wrong mapping, one dataset, three seeds); on Qwen the scrambled rows fell to 16.7\%.
On Qwen3.5-397B-A17B, with LoRA on the attention side only, six paired rephrasings raised update-correctness on the 36 screened renames on all three seeds, +61.11pp \ci{+48.15}{+73.15}; with 28 novel items against a floor of 30 it reads direction only, and retention failed the margin at both doses (not attributably to the pairing) while six rephrasings cost novel acquisition, $-10.71$pp \ci{-19.05}{-3.57} (Appendix~\ref{sec:moe397b}).

\subsection{How far the correction reaches}
\label{sec:howfar}

A learned correction reaches the questions that match the direction in which it was written (Table~\ref{s:tab:reach}).
We asked the same trained adapters an operation probe, which describes what the API does and names neither symbol (two blind raters, both instances of one model family, kappa 0.923), and a reverse probe, which names the new symbol and asks which older API it replaced (Table~\ref{tab:example}).

\paragraph{The operation question.}
Asked by description, the paired learner kept 0.40 of its old-name gain on Llama and 0.24 on Qwen (gains of +40.3 and +52.7pp on the same items asked by the old name), and the transferred part is separable from exposure to the new symbol, since the pairing beat the new-value control on this probe in both families.
A transfer of at least half cannot be excluded on Llama and can on Qwen; the measured transferred shares are 0.40 and 0.24.
Under the wrong pairing, the wrong partner rose by +32.6pp on Llama when the old name was asked and by +3.5pp \ci{-1.4}{+9.7} on the operation probe, so the rows teach a cue link keyed on the old name.

\paragraph{Order.}
Holding the replayed content fixed, we rendered three description phrases per fact with the new symbol at the end (description first) or at the start (symbol first), six rows per fact.
Description first beat symbol first on both families and on all six seed contrasts (Table~\ref{s:tab:reach}); symbol-first rows scored 46.5\% and 59.7\%, barely above current-only replay, and description-first rows 81.3\% and 87.6\% (Figure~\ref{fig:order}).
The order effect matches the forward direction of the Reversal Curse \citep{berglund2023reversal,lin2024delving}, here on real facts first taught in phase 1 and then revised rather than learned only once.
It persisted on probes written by two agents that saw neither probes nor training rows (+27.4 and +33.3pp on Llama, +30.0 and +29.4pp on Qwen); on Llama's lowest-overlap facts it was about half its value on the original probes (+18.2 \ci{+9.1}{+28.8} on 22 facts), in an analysis chosen after the data, and on Qwen's it was unchanged.

\paragraph{The reverse question.}
No condition with bare \texttt{old -> new} rows answered a reverse question (0 of 190 item-seed rows over five seeds at six rows on Llama, 0 of 180 on Qwen).
In the pre-registered test, writing half of six link rows new-before-old raised reverse answering from 0 to 59.6\% on Llama and 71.3\% on Qwen, and left the operation probe where six forward rows had it ($-2.1$ and $-6.2$pp, both intervals including zero).
Old-name answering fell (72.9\% against 85.4\% on Llama, 85.3\% against 94.6\% on Qwen), so direction is confounded here with the number of forward rows.

\paragraph{A fixed row budget.}
A composed replay set with two old-to-new, two new-to-old and two description-first rows in every six carried all three behaviours in part.
Against paired rephrasings at the same number of rows, which answered the old-name question on 96.5 to 99.2\%, it trailed by 9 to 15 points on that question and led by 12.5 to 19.4 points on the operation probe, on all twelve seed contrasts; against this exposure-matched reference no recipe reached our pre-registered full-adoption rule on either family (Appendix~\ref{sec:compose}).
We consider this trade-off the most consequential result for practice.

\subsection{Recognising the new call is not writing it}
\label{sec:stall}

Trained models recognise the new call far more often than they write it, and the gap opens before any correction is trained.
A code probe gives a task and a stub that ends where the call must be written (22 Llama and 21 Qwen items), and we score whether the model ranks the new call first among five valid candidates by log-probability and whether it writes it at the stub.
The description-first learner answered the operation probe on 73\% (Llama) and 89\% (Qwen) of these items and ranked the new call first on 83\% and 78\%, but wrote it on only 20\% and 22\% (Figure~\ref{fig:k2a}, Table~\ref{tab:stall}).
Across the trained conditions recognition ranged from 59 to 88\% and writing from 15 to 30\%, and no replay condition reached the pre-registered threshold of 50\%.

The loss is present before any correction training.
Given the correct identifier in the prompt, the untrained base wrote it at the stub on 45\% and 57\% of items, the phase-1 learner on only 9\% and 29\%, and the trained conditions on 17 to 40\%.
The first fine-tune on short question-and-answer text removes much of the base's ability to act on a supplied name at the code position, and correction training neither causes that loss nor repairs it.
The fact still reaches the code position when the model is put in answering mode there.
Copying the residual state at the end of the operation question into the code position raised the description-first arm's writing of the new call from 22\% to about 60\% on Qwen and from 20\% to 39 to 44\% on Llama; another fact's answer state did the same, consistent with the donor supplying an answering mode and the identifier coming from the model's own context (Appendix~\ref{sec:patching}).

To test whether a program works we use 60 executable tasks for 20 facts in environments pinned to the library versions of the change; a program passes only when the hidden tests pass, the new API is called and the old one is not, and the base model given the API name passes 3.3\% (Llama) and 21.7\% (Qwen) of them.

\subsection{What moves use}
\label{sec:moves}

Among the training interventions tested on executable tasks, only procedural code rows raised the pass rate, and absolute pass rates stayed low (Table~\ref{tab:moves}).

\paragraph{Procedural rows.}
In a 2$\times$2 design every arm received the same corrections, names and signatures; one factor added procedural rows (varied executable tasks that use the corrected API) and the other added generic code rows with no target fact.
Procedural rows raised executable pass on both families and generic code rows had no detected effect (Table~\ref{tab:moves}, Figure~\ref{fig:proc}), but absolute pass rates stayed at 7 to 17\% for the procedural arms and pass counts are small (13 of 180 Llama procedural programs, 9 of them on three pydantic facts).
On repairs of unfamiliar programs written against the old API, with the new API not named, the procedural arm passed more than exposure-matched replay of the same corrections (12 against 1 of 180 repairs on Llama, 22 against 2 on Qwen), at absolute rates of 6.7\% and 12.2\%; the pre-registered guard on the question probes and HumanEval was not met in either family, and the procedural arm is the only one trained on complete fenced programs, so format is not ruled out (Appendix~\ref{sec:migration}).

\paragraph{Preserving code in the first fine-tune.}
On Llama, short-answer training in phase 1 drops the share of old-version code that passes its tests from 52.6\% for the base model to 9.9\%, mostly by losing the habit of writing a complete program.
A penalty on divergence from the frozen base model's predictions on unrelated standard-library code kept it at the base model's level, and so did training the same facts as prose paragraphs (+40.9pp \ci{+32.2}{+48.5}); on Qwen the penalty's smaller gain is mostly explained by a control added after the data (Table~\ref{tab:moves}, Appendix~\ref{sec:preserve}).
After the procedural correction the arms converged again on both families.
On Llama, keeping the penalty on through the procedural correction and adding clauses that state what each new API does raised migration of unfamiliar programs from 6.7\% to 14.4\% (26 against 12 of 180 repairs, pre-registered, all guards met); on Qwen the same combination was not separated from procedural rows (Appendix~\ref{sec:combine}).

\paragraph{A correction note in the prompt.}
A one-line oracle note giving the correction in the prompt (pre-registered, three seeds) beat the learned correction on Qwen by one task-seed of margin; on Llama the first-stage model cannot use a note.
The procedural weights added nothing measurable beyond what the untrained base gets from the same note (an analysis added after the data).
The note was also applied where it is wrong, since the three local models given the note wrote the new API in 43 to 95\% of old-version programs, against 0.6 to 2.9\% for the procedural arm without a note, which wrote it in 31 to 33\% of new-version repairs (Appendix~\ref{sec:retrw}).
The correction-trained Qwen adapter can still supply what an intact writer needs. Handed that adapter's answer to the operation question as an identifier hint, the intact base passed 23.4\% of the tasks, against 0\% with no hint and 28.1\% with the correct identifier (untestable on Llama, whose base passes 3.3\% even with the identifier; Appendices~\ref{sec:hybrid} and~\ref{sec:crossover}).

\paragraph{What did not move use.}
\label{sec:didnot}
More rows of the same correction raised the old-name probe to 94 to 98\% while the operation probe stayed between 58 and 69\% (Llama, one seed, a mechanism check).
Scaling the correction update by 1.5 gained nothing and lowered retention by 2 to 8 points; symbol-first context sentences, steering with a mean answer state (which also lowered HumanEval) and a trained self-query habit (which kept its form on 89 of 90 held-out tasks but not its content) did not move use either (Appendices~\ref{sec:reach} to~\ref{sec:selfquery}).
Curriculum transfer met its pre-registered rule on Qwen and not on Llama, and we do not claim it, since the Qwen interval touches zero when three duplicated prompts are counted once.

\begin{table}[t]
\caption{What moves use: contrasts in pp with 95\% bootstrap intervals, three seeds, executable programs scored by hidden tests in pinned environments. Migration repairs unfamiliar old-API programs without naming the new API (180 repairs per arm). $^a$Pre-registered guard on the question probes and HumanEval not met in either family; format not ruled out. $^b$Exact test misses the Holm threshold; a short-answer control added after the data explains 5.3 of the 8.2 points. $^c$Lower bound one task on one seed above zero. $^d$Llama's first-stage model is a damaged reader and cannot use the note. Details in Appendix~\ref{sec:action}.}
\label{tab:moves}
\begin{center}
\footnotesize
\setlength{\tabcolsep}{3pt}
\begin{tabular}{llll}
\toprule
Intervention & Measure & Llama-3.1-8B & Qwen2.5-7B \\
\midrule
Procedural rows (main effect) & executable pass & +7.5 \ci{+3.3}{+12.5} & +13.6 \ci{+8.3}{+19.4} \\
Generic code rows (main effect) & executable pass & +0.8 & +1.9 \\
Procedural vs exposure-matched replay & migration & +6.1 \ci{+2.8}{+10.0}$^a$ & +11.1 \ci{+3.3}{+20.6}$^a$ \\
Divergence penalty, first fine-tune & old-version code & +48.5 \ci{+39.2}{+57.3} & +8.2 \ci{+1.8}{+14.6}$^b$ \\
Penalty kept on + clauses vs procedural & migration & +7.8 \ci{+2.2}{+14.4} & +0.6 \ci{-6.7}{+7.2} \\
Oracle note to first-stage model vs procedural & migration & $-3.3$ \ci{-8.9}{+1.7}$^d$ & +13.3 \ci{+0.6}{+27.2}$^c$ \\
\bottomrule
\end{tabular}
\end{center}
\end{table}

\subsection{Real changes, other knowledge and other people}
\label{sec:beyond}

The changed facts so far are 2024 changes taught as ``old'' in a phase-1 fine-tune, so that every base starts from the same state.
Four further pre-registered experiments, each read under its own decision rule one family at a time, remove that scaffold and widen the setting (Table~\ref{tab:beyond}, Appendix~\ref{sec:v1new}).

\paragraph{Real changes after the cutoff.}
We mined changes from public libraries whose new API first shipped in a PyPI release uploaded on or after 2025-01-01, later than either base's cutoff and release date, and that the untrained bases already knew in their old form.
The primary set is the 44 whose old form raises an error in the new release; screens left 41 changes from 18 libraries for Qwen and 43 from 19 for Llama.
Three arms were trained from the untrained base at matched tokens, current-only rows (CO), old-to-new pairing (PAIR), and pairing plus four verified procedural programs per change (PROC), and each change has three repair tasks (modules written for the old release) that pass only when hidden tests pass in the new release with deprecation warnings raised as errors, the new API is used and the old one is not.
Procedural rows beat pairing on repair, 31.2\% against 2.2\% on Qwen and 22.2\% against 6.5\% on Llama (Table~\ref{tab:beyond}), both Holm-rejected, where the pre-registered prediction was a gain smaller than the +13.6 and +7.5 of Section~\ref{sec:moves}, and pairing beat current-only rows on the short question ``what replaces \texttt{old}?''.
Both primaries hold with the three changes whose pull request merged before September 2024 excluded, with libraries resampled as clusters, and under a syntax sensitivity hashed before any normalized score was computed.
The pre-registered reading is ``met with the guard not met'' in both families. On HumanEval-80, Qwen's CO and PAIR arms fell from the base's 75\% to 17\% and 20\% while PROC kept 70.8\% (guard inconclusive), and Llama's PROC arm lost 14.6 points \ci{-22.1}{-7.1}, a guard failure.

\paragraph{Revised scientific values.}
The same design ran on 40 revised values from CODATA 2022, the 2026 Review of Particle Physics, the muon $g-2$ combinations, DESI DR2 and other sources, where use means a short calculation whose test passes only with the new value (39 values after Llama's screen, 37 after Qwen's).
On Qwen, under the pre-registered scorer, pairing plus procedural rows beat current-only rows on use by +24.3pp \ci{+14.4}{+33.8} (Holm-rejected, retention guard inconclusive), and pairing alone did not.
A syntax-normalized sensitivity, hashed before any normalized score was computed, moved units written after numeric literals into comments, which was almost every repair, and wrote no code.
After it the same contrast was +0.9pp \ci{-10.4}{+12.2}, with a syntax share of 23.4 points \ci{13.5}{34.2}; use was 34.2\%, 29.3\% and 35.1\% for the current-only, paired and pairing-plus-procedural learners after normalization, so correcting literal syntax removed most of the Qwen gain.
We therefore report the Qwen leg as a null for procedure on science values.
On Llama the same contrast was +32.5pp \ci{+21.4}{+43.6} (reading ``met''), and pairing alone did not separate.
Under the same normalization, extended to this leg and hashed before any Llama row was read, it was +20.9pp \ci{+9.4}{+32.5} (Holm-rejected), with a syntax share of 11.5 points \ci{5.6}{18.4}; the pre-stated reading is ``survives normalization (attenuated)'', and among normalized programs that parse and contain the new value Llama's procedural arm passed 78.6\% against 43.5\% for current-only rows (an analysis after the data, whose conditioning can select different tasks across arms), so on Llama the gain extended beyond the literal-syntax errors this normalization removes.
The statistical rule is met in both families (Qwen with the retention guard inconclusive), and only on Llama does the gain survive the syntax-normalized scorer, so we make no family-general claim; on Llama the gain is concentrated in the particle-physics values (Appendix~\ref{sec:a41}).

\paragraph{One person's repair, another's skill.}
Two simulated contributors repaired different post-cutoff API changes of our executable instrument (5 and 12 of 22) and shared execution-verified packages (a repair episode, six programs and four short notes per change), and a recipient trained without any of these changes faced 80 joint tasks (33 clusters) that each need changes from both.
Retrieving the top four of the seventeen shared notes from the store at question time raised joint pass from 0\% to 24.6\% on Qwen and to 22.1\% on Llama (Holm-adjusted lower bounds +2.7 and +5.6), while consolidating the same packages into the recipient's weights was not rejected and weights on top of the store did not add (Table~\ref{tab:beyond}); the pre-stated reading in both families is that the store transfers the joint skill and weights do not, at this dose.
The store effect is concentrated, with one polars cluster giving 59\% (Qwen) and 41.5\% (Llama) of store passes and only 7 and 10 of 33 clusters ever passing.
The weights carried each contribution singly (+10.5pp \ci{+3.9}{+17.7} on contributed single-change repairs on Qwen); in the two-contributor arm the larger package crowded out the smaller on Qwen, and on Llama, where crowd-out did not replicate, the arm rarely wrote both parts correctly in one program (8.3\% of rows, an analysis after the data).
The two-contributor arm did not meet its guards on Qwen, and on Llama no trained arm met the HumanEval guard (this bears on the weights contrasts, not on the store), and the attribution probe was uninformative in both families, so we make no claim about provenance.

\paragraph{Knowledge-editing baselines.}
On the executable instrument of Section~\ref{sec:moves} (60 held-out tasks, three seeds per family), eight knowledge editors (ROME, MEMIT \citep{meng2023memit} and six variants) and the unedited model passed 0 of 180 held-out tasks in both families, and a tuned correction-only LoRA reference 0 of 180 on Llama and 1 of 180 on Qwen, against 6.7\% and 12.2\% for the procedural arm; the primary was rejected for none of the 8 editors, so the test records only that no correction-only route, edited or trained, moved executable use.
Every editor raised update-correctness over the unedited model (+4.2 to +38.1 points, every interval above zero) and stayed below old-to-new pairing, and only AlphaEdit passed both guards in both families.
The second pre-registered instrument, CodeUpdateArena, was not run and is pending (Appendix~\ref{sec:a35}).

\begin{table}[t]
\caption{Real changes, other knowledge and other people: pre-registered primaries in pp, 95\% paired-bootstrap intervals clustered over changes, values or fact-set clusters (the three groups in order), three seeds per family. Readings in the text are the pre-registered labels. $^a$HumanEval-80 guard not met (fail or inconclusive); on Llama the persistent-fact guard was also inconclusive. $^b$Syntax-normalized sensitivity, hashed before scoring. $^c$Concentrated: one polars cluster gives 59\% (Qwen) and 41.5\% (Llama) of store passes. Full record in Appendix~\ref{sec:v1new}.}
\label{tab:beyond}
\begin{center}
\footnotesize
\setlength{\tabcolsep}{3pt}
\begin{tabularx}{\linewidth}{@{}>{\raggedright\arraybackslash}p{0.40\linewidth}>{\raggedright\arraybackslash}X>{\raggedright\arraybackslash}X@{}}
\toprule
Contrast (measure) & Llama-3.1-8B & Qwen2.5-7B \\
\midrule
\textbf{Real post-cutoff library changes} (43 / 41 changes) & & \\
\quad Procedural minus pairing (repair pass) & +15.8 \ci{+9.3}{+23.0}$^a$ & +29.0 \ci{+21.7}{+36.6}$^a$ \\
\quad Pairing minus current-only (short answer) & +62.8 \ci{+51.9}{+72.9}$^a$ & +71.5 \ci{+61.8}{+81.3}$^a$ \\
\textbf{Revised scientific values} (39 / 37 values) & & \\
\quad Pairing + procedural minus current-only (use) & \TBLllamaAfortyonePone & +24.3 \ci{+14.4}{+33.8} \\
\quad\quad same, units moved to comments$^b$ & \TBLllamaAfortyoneSyn & +0.9 \ci{-10.4}{+12.2} \\
\quad Pairing minus current-only (use) & \TBLllamaAfortyonePtwo & $-1.4$ \ci{-5.0}{+1.8} \\
\textbf{Two contributors, one recipient} (80 joint tasks) & & \\
\quad Shared store at question time (joint pass) & \TBLllamaAfortytwoPtwo & +24.6 \ci{+4.7}{+46.2}$^c$ \\
\quad Consolidated into weights (joint pass) & \TBLllamaAfortytwoPone & +4.2 \ci{0.0}{+10.1} \\
\quad Weights on top of the store (joint pass) & \TBLllamaAfortytwoPthree & $-2.1$ \ci{-7.8}{+3.6} \\
\bottomrule
\end{tabularx}
\end{center}
\end{table}

\subsection{Replay keeps what the model knew}
\label{sec:retention}

Replay from the versioned memory protects what the model already knew, on every base we tried.
A 4-bit LoRA learner learns one synthetic domain of facts, then a second, with or without replay from the store; we report conditional forgetting (first-domain facts right after phase 1 and wrong after phase 2) beside acquisition of the second domain, since a learner that learns less may also forget less.
Replay cut conditional forgetting in six dense settings on five bases from 7B to 72B and on Qwen3.5-397B-A17B, three seeds each, with an item-paired $p<0.001$ on every seed and acquisition passing the pre-registered gate on every seed (Figure~\ref{fig:ladder} and Table~\ref{tab:ladder-app} in Appendix~\ref{app:ladder}).
Without replay the dense bases forgot 50 to 85\% and with replay 4 to 18\%; the 397B base forgot 94.2\% without replay, a ceiling-bounded estimate, and 11.2\% with it.
On Qwen2.5-7B, two controls without replay, matched on new-domain training and on total optimizer steps, forgot 86.3\% and 87.5\%, against 85.2\% for sequential training and 9.8\% with replay, so extra training or extra steps do not explain the retention.
At 32B, with the sequential learner stopped at the replay learner's own acquisition level, replay still cut forgetting by 47.54 points \ci{39.05}{56.04}, a result that shares most of its data with the full-budget comparison and is not an independent replication (Appendix~\ref{sec:acqcontrol}).
Over twelve nights of the loop, replay from the store kept 98.0\% and 99.1\% of learned facts against 40.9\% and 34.4\% for step-matched training on each night's changes (Appendix~\ref{sec:nights}).
Base family, size, adapter placement and knowledge load change together along the ladder, so we make no claim about how the effect scales.

\providecommand{\ci}[2]{[#1, #2]}

\subsection{Thirty-one nights on a public stream}
\label{sec:wikidata}

The experiments above use mined renames, revised values and synthetic domains.
To test the nightly loop on a public stream of real edits, we fed Qwen2.5-7B-Instruct (4 bits, LoRA) six months of Wikidata edits made after its release (15 March to 14 September 2026), binned into 31 nights of six days each, in a pre-registered run with three seeds.
Each night's training replays facts generated from the store's current view, as in Section~\ref{sec:retention}.
Questions ask for the current value of a fact and are graded by string match against Wikidata's labels and aliases, so no language model judges any answer.

At night 31 the nightly model answered 97.3\% (95\% item-clustered bootstrap over the three seeds, \ci{96.2}{98.2}) of 417 current-fact questions correctly (98.6, 96.9 and 96.4\% by seed), against 3.6\% for the untrained base, and gave the outdated value on none of the 238 facts that had changed (0.0\%).
Ordinary continued fine-tuning on each night's changes collapsed to 4.2\% on the same questions.
Retrieval from the same store without any training answered 99.5\%, and adding the adapter to retrieval did not improve on it (a difference of 0.0 \ci{-0.5}{+0.6}, non-inferior at ceiling), so this run shows the weights keeping up with the stream, not adding to retrieval.
On standard reasoning and coding tests every point estimate stayed within 3 points of the untrained model at every night we measured, but the pre-registered test of general skill failed: at night 31 MMLU-Pro was $-0.1$ \ci{-3.3}{+3.2} points from the base and HumanEval $-3.0$ \ci{-8.7}{+2.6}, whose lower bound misses the $-5$-point margin.
With 164 HumanEval items, even the night-0 control ($-0.4$ \ci{-5.7}{+5.1}) misses this margin; the failure stands as recorded.
A replay-only arm diverged during training and was frozen by the pre-registered rollback rule, so we draw no comparison from it.
This is one base, one draw of the stream and three seeds, run in the lab and not in a deployed product.

\providecommand{\ci}[2]{[#1, #2]}

\subsection{Knowing and using on a real store}
\label{sec:realstore}

The experiments above draw their facts from repository history, revised values and synthetic domains.
We also ran the loop on a real one: %
one person's working memory, 24,092 facts accumulated from everyday work, of which we took a fixed subset of 3,000. %
The question, pre-registered, was whether a larger base applies more of what nightly training teaches it.
We compared Qwen2.5-7B-Instruct with Qwen3.6-35B-A3B (35B parameters, 3B active), both at 4 bits, with adapters of similar size (46.1M and 42.3M trainable parameters; on the larger base the adapter covers the dense paths and the routed experts stay frozen), on the same rows and three seeds.
The first night trained each adapter from the subset. %
The second continued it on the 151 facts that were new the next day and on a replay sample of the subset, 62 of the 199 facts we test for retention falling inside the sample.
Decoding was greedy and scoring used string match and token overlap, so no language model judged any answer.
Use items ask which exact command, function, flag, file or setting to use, and an answer counts if it contains the code span from the source note.

\begin{table}[t]
\caption{Two nights on a real store (subset of 3,000 facts), means over three seeds, in percent. Intervals are 95\% hierarchical bootstraps over items and seeds on the difference, 35B minus 7B. Replayed and unreplayed rows split the 199 retention facts and carry no interval. Acquisition is at ceiling.}
\label{tab:realstore}
\begin{center}
\begin{tabular}{lrrl}
\toprule
& 7B & 35B & Difference \\
\midrule
\multicolumn{4}{l}{\emph{Night 1}} \\
\quad Use (100 items) & 33.3 & 40.0 & +6.7 \ci{-4.3}{+18.0} \\
\quad Recall of the facts behind the use items (105) & 94.0 & 98.1 & +4.1 \ci{-0.0}{+8.9} \\
\quad Retention (199) & 91.1 & 95.5 & +4.4 \ci{+0.8}{+7.9} \\
\multicolumn{4}{l}{\emph{Night 2}} \\
\quad Use (100 items) & 30.3 & 29.0 & $-1.3$ \ci{-10.3}{+8.0} \\
\quad Recall of the facts behind the use items (105) & 58.7 & 63.2 & \\
\quad Retention (199) & 45.2 & 45.9 & +0.7 \ci{-5.5}{+7.0} \\
\quad\quad replayed that night (62) & 79.0 & 79.6 & \\
\quad\quad not replayed that night (137) & 29.9 & 30.7 & \\
\quad Acquisition of new facts (100) & 97.0 & 98.7 & +1.7 \ci{-2.0}{+6.0} \\
\bottomrule
\end{tabular}
\end{center}
\end{table}

\paragraph{Recalling a fact is not applying it.}
After the first night both bases recalled nearly all of the facts behind the use items, 94.0 and 98.1\%, and applied them on 33.3 and 40.0\% of use items, against 4 and 6\% with no adapter (Table~\ref{tab:realstore}).
No fact in the subset changed between the two snapshots, so no correction is involved: on ordinary notes from real work the same gap is there before any replay of a change is taught, as it is in Section~\ref{sec:moves} on short answers.
At night 2 recall had dropped to 58.7 and 63.2\% and use stood at about 30\%, and both limited use; even full recall at the conditional rates we observed would give only about 35 to 40\%.
The use scorer is generous, since it credits a code span anywhere in the answer, so an answer that restates the note counts as use, and at night 2 about 15 to 18\% of the notes that were not recalled still passed.

\paragraph{Replay decided what survived the second night.}
Both arms learned the new facts (97.0 and 98.7\%, at ceiling, and without a pre-training floor, so this says that both memorized them).
Retention over all 199 facts fell from 91.1 and 95.5\% to 45.2 and 45.9\%.
The 62 facts replayed that night held at 79.0 and 79.6\%, and the 137 that were not fell to 29.9 and 30.7\%.
If the first night's rate held in both groups, the unreplayed facts carry about 90\% of the drop in both arms.
The loss is forgetting and not an artifact of scoring: the gold answers are identical on these facts across the two nights, the scorer's looser variant tracks the strict one, and the wrong answers are new text and not bleed from the facts learned that night.
We did not vary the learning rate, so this test does not identify the cause of the drop.

\paragraph{Base size.}
The primary result is no detectable difference: on night 1 use, the larger base scored +6.7 points \ci{-4.3}{+18.0}, with eight of nine seed pairs positive.
The pre-registered style flag was set, mostly because the short scorer drops answers that open with a code fence; a fence-aware cut, chosen after the data, gave +9.0 \ci{-4.0}{+21.7}.
The night 1 retention gap of +4.4 points did not persist (+0.7 at night 2), and on use the two arms did not demonstrably move differently across the nights ($-8$ points \ci{-23}{+8}, exploratory).
We read this as no difference larger than the interval at this scale with this adapter, not as a finding that larger bases do not help; a dense 32B arm, the cleaner size contrast, was not run.
Neither arm passed the nightly quality gate on any seed (0 of 3 each), which the pre-registration expected, so that count says nothing about size.

\paragraph{Decisions.}
We also asked whether a nightly adapter learns a person's decisions.
Adapters trained on one person's store as it stood on 14 nights from 30 September to 14 October (three seeds) answered the same 921 later multiple-choice decisions, each made after every adapter's cutoff, in a pre-registered test.
Accuracy rose by 0.67 points per day \ci{0.54}{0.80}, with a positive slope on all three seeds, and the last three nights beat the untrained base by 6.4 points \ci{4.1}{8.7}.
They did not beat a rule that always picks the longest option (+1.5 \ci{-0.9}{+3.8}), and on the 143 decisions where the longest option is wrong the slope was +0.10 \ci{-0.24}{+0.46}, so the pre-registered reading is that the adapter learns something, but nothing beyond that free rule.
The share of answers that pick the option the person's coding assistant had recommended rose at the same rate (+0.70 points per day); that option is also the longest on 807 of the 921 decisions, so what the adapters learned tracks length and the assistant's lead, and on the 48 decisions where the person departed from the lead the curve is flat.
Simply following the assistant's recommendation scored higher still: the last three nights trailed it by 8.8 points \ci{7.3}{10.5}.
The noise the curve implies is about 1.63 points per night, more than the adapter drift our pre-registered false-positive check covered; in two of three seeds the night-to-night changes tend to reverse, which points to noise rather than drift, but a drift shared across seeds is not excluded.
A pre-registered follow-up that passes each adapter's advice to a frontier reader was triggered by this result and has not been run.
Agreement with a person's picks is not decision quality, and this is one person's six weeks.

\paragraph{Limits of this test.}
Three seeds make the seed side of every interval coarse, and the secondaries carry no multiplicity claim.
This is a lab copy: a 12.5\% subset, one pair of snapshots, one recipe with no per-base tuning, and one person's store, so the levels here cannot be compared with a full-store adapter or with the synthetic results above.
Retention on night 1 is near ceiling, which compresses its differences.
Use is noisy from night to night (a correct item stays correct about 52\% of the time), so much of the larger base's fall from night 1 is regression to the mean.
No fact changed in this subset, so this test measures neither corrections nor stale answers on a real store.

\providecommand{\ci}[2]{[#1, #2]}

\subsection{Reading the store at question time}
\label{sec:readstore}

In Sections~\ref{sec:beyond} and~\ref{sec:wikidata}, reading the store at question time matched or beat what the trained weights carried.
This section asks what such a read depends on, using a separate benchmark of configuration history: 68 probes on 41 settings from five corpora of django, vllm, litellm and huggingface\_hub history, 33 asking for a setting's current default (currency) and 35 asking which value replaced an older one (supersession).
A deterministic string scorer grades every answer, so no language model judges any answer; each experiment was pre-registered, and an independent auditor recounted its numbers from the per-item rows (Appendix~\ref{sec:storeapp}).

\paragraph{Training on the store, or reading it.}
On Llama-3.1-8B (4 bits, rank-16 LoRA, three seeds), with a record in the prompt that holds the gold answer for every probe, an adapter trained on the store added no accuracy detectable at this precision: 53 against 52 of 68 (majority of the three seeds, McNemar $p = 1.0$; seed mean +3.4 points \ci{-5.4}{+12.7}), and non-inferiority within 5 points was not shown.
Its currency gain of four probes was reproduced on the same four probes by a format-control adapter that never saw the probed facts, so that gain is answer format, not added knowledge.
With no record in the prompt, the trained adapter answered 17 of 35 supersession probes against 3 for the format control (seed mean +33.3 points \ci{21.9}{44.8}, $p = 0.0001$, every seed positive), and this held when the questions were reworded away from the training template (18 against 4, $p = 0.0001$; seed mean +31.4 \ci{+20.0}{+42.9}).
It did not reach facts the adapter was not trained on: with half of the facts held out of training, no held-out gain was detected (0 against 0; seed mean $-2.0$ \ci{-5.9}{0.0}), and the trained-minus-held-out difference was +24.2 points \ci{+9.4}{+39.2}.
On Llama-3.3-70B with the same recipe (4 bits, LoRA on 16 of 80 blocks), the record-in-prompt contrast was again not detected, near ceiling (62 against 61 of 68, with at most 3 probes reachable by any arm), and no-record recall over the format control held (16 against 5 of 35, $p = 0.0034$; seed mean +28.6 \ci{16.2}{41.0}), and held on the reworded questions, more thinly than at 8B (13 against 5, $p = 0.0215$; seed mean +19.0 \ci{6.7}{31.4}), though on the 30 reworded probes whose text does not echo the value it was not significant (10 against 4, $p = 0.07$).
At 70B the held-out contrast was inconclusive (2 against 1 of 17 held-out supersession probes, $p = 1.0$; seed mean +11.8 \ci{+3.9}{+21.6}; the lead sits in probes whose new value was committed with a trained sibling), and the trained-minus-held-out difference, +12.3 points \ci{-2.9}{+27.6}, included zero, and with half the facts held out the trained half itself was not separated (8 against 4, $p = 0.125$), so we do not claim that training reached facts it never saw at either size.
In a follow-up with realistic records retrieved from the store (and, in other arms, plain RAG and a paraphrase-augmented training curriculum), training did not detectably add accuracy at this precision: all 13 pre-registered contrasts were inconclusive after Holm correction (8B, three seeds, 68 probes).

\paragraph{What the search returns.}
The store keeps every superseded value (Section~\ref{sec:setup}), but its shipped search returns live rows only, and with it the gold was in the reader's context for 3 of the 35 supersession probes.
A record that holds every answer is not what a realistic search delivers.
The full record put the gold in context for all 68 probes (35 supersession, 33 currency); the shipped search did so for 36 (3 and 33), a hybrid search for 22 (9 and 13) and plain RAG for 12 (5 and 7), and on plain RAG every arm scored near that floor (2 to 10 probes per type).
On these history questions, the trained adapter's raw gain over the shipped default search (15 against 8 of 35) did not survive correction, about half of it is reproduced by a format-only control, and turning on history in the search gave 18 of 35 with no training; on that search the trained adapter also scored 18 (descriptive, uncorrected).
Turning history on cost the untrained reader currency answers, 28 to 24 of 33.
A history-aware variant of the search serves superseded rows, each labelled as no longer current, when a gate judges the question to be about history.
Read once at temperature 0 by two local readers, it raised strict supersession answers from 8 to 19 of 35 on Gemma-4-31B (11 against 0 discordant, McNemar $p = 0.001$) and from 8 to 18 of 33 on gpt-oss-120B (11 against 1, $p = 0.006$; four probes that gpt-oss answers with no context excluded), with currency unchanged on both (31 of 33; 18 of 31).
The scorer credits some answers that give the current value, and counting only answers that contain the gold string, Gemma went from 2 to 18.
We report this result as provisional.
The gate fires on all 35 probes because of words in the question template; on paraphrased questions it fired on 12 of 32, and the search put the gold in context for 2 of 32 supersession and 5 of 33 currency probes, against 33 of 33 currency probes with the original wording.
The pre-registered paraphrase gate therefore failed because retrieval rarely reached the gold, and the reader gain has been measured only on questions that name the setting.

\paragraph{Paraphrase and lexical admission.}
The paraphrase failure comes from how the search admits candidates, not from the reader or the embedder.
The shipped search admits candidates by a lexical-weighted score with a fixed floor; on the stores of this test no row that shared no word with the question was admitted, and 30 of the 37 gold rows that were live had no BM25 overlap with the paraphrased question.
Swapping among four embedders changed nothing (7 of 65 paraphrased probes with the gold in context for each).
Admitting the rows nearest the question by cosine alongside the lexical candidates raised gold-in-context from 7 to 26 of 65 with the hosted embedder (21 wins, 2 losses, Holm-adjusted $p = 2.6 \times 10^{-4}$; +16 net of random and permuted-embedding controls, which reached 9), with no regression on the original wording (68 of 68 verdicts identical).
The gain is on currency questions, with supersession up by one probe.
This result is also provisional, since the stores are synthetic, with 87 to 342 live rows per corpus, gold-in-context is a retrieval ceiling and not reader accuracy, and no benefit on a real user's store has been shown (Appendix~\ref{sec:storedense}).

\paragraph{Recall falls as the store grows.}
As the store grew from 1$\times$ to 100$\times$ the probed history by raw characters, its retrieval of the gold record fell from 66 to 44 to 31 of 68 probes (36 lost, 1 gained; superseded versions shown).
A nightly adapter trained on the whole store at a fixed budget did not add accuracy over memory at any scale, and no trend with scale was detected ($-0.7$ points per decade \ci{-5.1}{3.5}); at 100$\times$ it sat 6.9 points below memory on the seed mean, not significantly.
Raising the nightly budget gave no sign of changing this.
At the matched 10$\times$ budget (2.0 passes per item, three seeds), the whole-store nightly scored $-1.0$ points against the fixed-budget nightly (fact-cluster interval \ci{-7.3}{5.0}): no sign that budget was the limit, with gains up to +5 points not excluded.
At 100$\times$, raising the nightly budget eightfold (to about half the items seen once, 23.8\% of the matched budget) changed nothing (0.0 points \ci{-4.0}{3.6}); the matched 100$\times$ budget was not run.
Neither budget-scaled nightly added over memory (inconclusive at both scales; seed means $-2.9$ and $-6.9$ points), and at 10$\times$ the whole-store nightly scored 9.3 points below the adapter trained on the probed project alone, with every seed negative; the gap sits in supersession probes, and the design does not separate interference from step count.
A fixed-dose adapter trained on the probed project did not show a detected gain over memory that grows with the store (+3.4 points per decade \ci{-1.0}{7.5}).
Memory plus that adapter beat plain RAG by 28 to 41 points at every scale, and plain RAG did not degrade faster than memory.
Neither pre-registered primary fired and only one of six predictions passed, and at 100$\times$ the nightly adapter saw each probed item about 0.06 times, so the reading is not detected at this precision, never no effect.

On this benchmark, turning on history in the search did at least as much as the trained adapter, with no training (descriptively, uncorrected), and training added nothing detectable when the record held the answer.
Everything in this section is one benchmark of 68 probes in 41 fact clusters, with string scorers and lab stores, and none of it is a measurement on a deployed product.

\subsection{Discussion of these results}
\label{sec:discussion}\label{sec:maindisc}

We read these results as saying that memory and continual learning belong in one architecture.
Consolidating into a small adapter means choosing what to train, and that choice needs a memory hierarchy and a sense of which facts matter: which facts to train, which value is current and which superseded, whose fact it is, and what must be forgotten.
In our experiments the store already carried most of that load.
Read at question time, it matched or beat the trained weights (Sections~\ref{sec:beyond}, \ref{sec:wikidata} and~\ref{sec:readstore}).
Adapter capacity limited the weights. At 8B the adapter recalled the facts it was trained on and did not reach facts held out of training (Section~\ref{sec:readstore}), facts left out of a night's replay were largely lost on the real store (Section~\ref{sec:realstore}), and as the store grew a fixed nightly budget reached each probed fact only rarely (Section~\ref{sec:readstore}).
Whether larger adapters lift that limit is being tested on the real store of Section~\ref{sec:realstore} with adapters of rank 32, 64 and 128; that test is running and is not reported here.
We therefore expect a consolidating system to be built around a store that decides what gets trained, with the weights carrying what is used often.
The direct test of that claim, consolidation ranked by importance against random consolidation, has now run, and the store's ranking helped through coverage (Appendix~\ref{sec:storeimp}).
On the working store of Section~\ref{sec:realstore} (Qwen2.5-7B at 4 bits, rank-32 LoRA, three seeds, 1,253 items drawn from facts that later prompts needed), training on the store's top 20\% of facts by importance recalled 3.3 points more of those facts closed-book than training on a random 20\% at the same budget (seeds +2.9, +2.6 and +4.5; $p = 0.017$), because it covered more of them (23.6\% against 19.6\%); each covered fact was learned about equally well by both arms, and the pooled gain nets +12.7 points on cloze items against $-18.9$ on whole items, a split explained by which items each arm covered.
The comparison is with a random 20\% only, and in a coverage count we did not train on, simpler rankers such as recency covered more of the later-needed facts (28.9\%) than the importance score did, and with retrieved notes in the prompt the top 20\% was not better than a random 20\% ($-1.9$ points, inconclusive) and was 2.2 points below training on every fact.
The store can also decide what is forgotten.
On Repo-Evolution, where every question names its source file, routed per-source adapters forget deleted facts as well as a full retrain (within 2 items) and keep other facts within 5 pp, at about a quarter of the retrain iterations, with routing that matched the source named in the question (Llama-3.1-8B, five file-level sources, three seeds).
Without the file path in the question, kept recall fell 16.7 points below the retrain, and the retrain itself reproduces 20 to 31\% of deleted items from naming conventions, so forgetting as well as a retrain does not make deleted values unrecoverable; on long deleted targets the routed adapters reproduced more by the same conventions than the retrain did (18 against 11 of 62), and the kept result nets a +8.3-point gain on the retrained source against a $-4.7$-point deficit on the others.
On a store 4.5 times larger (7,051 writes against 1,572), routing by project lookup, which is identical to oracle routing on these questions, kept recall no more than 5 points below a full retrain (point estimate +15.7, from less-diluted per-project adapters) and reproduced deleted facts at the retrain's level on the point estimate (+0.33 items, within the pre-registered 2-item bar, with an interval \ci{-2.7}{+3.3} that crosses it; on long deleted targets 13 against the retrain's 6 of 62, all configuration-class guesses from kept facts), at about a sixth of a retrain per deletion once the per-source adapters exist (building them costs about one retrain); the test's validity margin was thin (the adapter that kept the deleted source recalled 32.8 points more deleted facts than the untrained base, against a pre-registered floor of 30, with one seed under it).
With other people's facts, the store's advantage was attribution rather than recall.
In a synthetic test in which three contributors teach a fourth (Llama-3.1-8B, three seeds, BM25 retrieval), the consolidated adapter answered other contributors' single facts above the shared store in all 3 seeds (95.1\% against 86.9\%, +8.2 points pooled, McNemar $p < 10^{-8}$), below the pre-registered 10-point bar for a win; the store's ceiling here is its retrieval, and questions combining two or three contributors' facts showed no consistent direction across seeds.
On the recipient's own facts, the arms that carry contributions in weights credited someone else on a quarter or more of questions (26.7\% for the consolidated adapter, 25.6\% for routed per-source adapters, 43.3\% for the store with routed adapters) against 4.4\% for the store alone, with 30 own items per seed; for the consolidated and routed adapters the lower interval bounds sit under the pre-registered 20\% bar and one seed is under it, while the store with routed adapters stayed above it in every seed.
Governed arms reproduced none of 180 private test items, which holds by construction, while ungoverned controls reproduced 180, 161 and 179 of 180, so both channels would leak without governance.
The Sleep paradigm of \citet{behrouz2026sleep} at Google is consolidation without such a store: the model learns from data it generates from its own weights, and no external record decides what is learned or which value is current.

\subsection{Related work for these experiments}
\label{sec:srelated}

Rehearsal is standard in continual learning \citep{robins1995rehearsal,rolnick2019er,vandeven2020brain,ibrahim2024continual}, and continual knowledge learning \citep{jang2022ckl} is the closest benchmark framing.
Updates that state only the new value do move the edited target under counterfactual editing \citep{meng2023memit} and LoRA fine-tuning at 150 pairs per fact \citep{zhang2026popular}, so our null for new-value-only replay holds at matched rows and steps and at six rows, not in general.
The closest prior work is CURE \citep{tran2026cure}, which trains code models to suppress a deprecated API and promote its replacement, and masked fine-tuning \citep{pan2025maskedft} resists the Reversal Curse when new knowledge is injected; neither was run as a baseline here.
The Reversal Curse and its dependence on the order of training text \citep{berglund2023reversal,lin2024delving,xu2023bake} predict our order effect.
CodeUpdateArena \citep{liu2024codeupdatearena} reports that API updates fail to reach program synthesis on synthetic changes, and our run on it is pending.
Of model editing we tested eight editors, among them ROME and MEMIT \citep{meng2023memit} (Section~\ref{sec:beyond}), and not ripple effects \citep{cohen2024ripple} or lifelong editors \citep{wang2024wise}; Appendix~\ref{sec:related} places the work more fully.
The store and the store-derived replay studied here are described in our architecture report \citep{sapience2026arch}.
\citet{behrouz2026sleep} consolidate in-context knowledge into new low-rank experts and report that plain fine-tuning barely incorporates new facts (SQuAD 31.9 for the base model, 33.4 after fine-tuning); they do not address facts that were replaced or went out of date, which is the case studied here.

\subsection{Limitations of these experiments}
\label{sec:slimits}

The update results use one 8B-class base per family at 4 bits with LoRA rank 16, 56 changed facts from 20 commits on the second dataset and 27 on the first, and two-phase sequences rather than long streams of updates, apart from the single 31-night stream of Section~\ref{sec:wikidata}.
Rephrasings are templates over mined facts, not real documentation, and value flips were at or near ceiling and remain untested.
Probes, description phrases and code tasks were written by instances of one model family, which also supplied the validity raters, and no human wrote or rated them.
The later experiments use mostly three seeds per family on 20 to 56 facts, and their several hundred intervals carry no correction for multiplicity except where stated, so an interval that excludes zero is descriptive.
In Section~\ref{sec:beyond}, every primary met on a trained arm carries a guard that was not met in at least one family. The store contrast compares the same recipient with and without retrieval and has no guard of its own, and its result rests mostly on few libraries. The science-value leg is a null on Qwen under a syntax sensitivity hashed before any normalized score was computed, and survives it, attenuated, on Llama. The knowledge-editing comparison sits at the floor of its executable instrument, and its second instrument, CodeUpdateArena, had not been run when these results were compiled.
Section~\ref{sec:readstore} rests on one benchmark of 68 probes, synthetic configuration-history stores and string scorers; its history-aware and dense-admission results are provisional, and neither has been tested on a real user's store or, for dense admission, at the level of reader accuracy.
The importance, forgetting and contributor tests of Section~\ref{sec:maindisc} (Appendix~\ref{sec:storeimp}) each use one 7B or 8B base and three seeds; the importance test uses one store over six days, with relevance marked by one model judge that has no agreement check, the forgetting test uses questions that name their source file (or, at the larger size, the project and identifier) and trains 4 of 13 per-source adapters at the larger store size, and the contributor test uses synthetic data.
Appendix~\ref{sec:limits} gives the full list.

\subsection{Summary of these findings}
\label{sec:concl}

In our experiments, using a correction lagged far behind knowing it.
Replay of the facts that did not change protects what the learner knew, and rehearsing the stated correspondence teaches the change as the answer to the question that names the old value.
For that question six one-line \texttt{old -> new} rows per changed fact suffice and cost less than rephrasings (six bare rows is the dose tested at five seeds, three at three seeds only).
On that question, six rows pairing the old value with a wrong new one scored below current-only replay on this dataset.
The learner acquires the correction in the direction and form in which it was written, and once the row budget is fixed the directions compete.
So a versioned memory that consolidates into weights should turn each supersession edge into rows that state the correction in each direction it will be asked and, where the fact is used in code, into procedural examples.
The gap between ranking the new call and writing it opens in the first fine-tune on short answers, before any correction is taught; a divergence penalty there kept Llama's old-version code at the base model's level, although the arms converged again after the procedural correction.
On real changes released after the models' cutoffs, procedural examples moved use further than on our renames, and in both families a shared store read at question time put two simulated contributors' repairs together where consolidated weights gave no detectable transfer at our dose.
On a benchmark of configuration history, turning on history in the store's search did at least as much as training on the store (descriptively, on an 8B reader), and training added nothing detectable when the record held the answer.
The store can also choose what is trained and what is forgotten: its importance ranking chose more of the facts later needed than a random choice did, and per-source adapters forgot a deleted source as well as a retrain when questions named that source.
We would be glad to hear from anyone who tests the bare-row recipe on value flips, on long streams of updates or on knowledge outside software.

\subsection*{Data availability for these experiments}
A longer technical record, released with this paper, gives every hyperparameter, amendment, sensitivity analysis and per-experiment detail.
Code, datasets, corpora, pre-registrations with sha sidecars, per-item eval files and the independent recount reports are in the repository.
Preregistration minutiae, run logs, per-seed tables and audit trails, and a fuller earlier write-up of these experiments (2026-10-03), are in the supplementary record, each unchanged.

\paragraph*{Reproducibility statement}
All training runs on Apple-silicon MLX with sha-recorded scripts, seeds, dataset locks and corpora. Every run writes per-item eval files, completion markers with row counts, and adapter shas. Each experiment was recounted from the per-item files by the auditor with a re-implemented scorer and bootstrap before any number was quoted. Training is bit-reproducible across processes on the run machine and build tested, an M5 Max with mlx\_lm 0.29.1; the scope is that box and build. The experiments of Sections~\ref{sec:howfar} to~\ref{sec:moves} also ran on two Mac Studio machines; each change of machine was gated by retraining or re-decoding a banked cell and matching it bit for bit or row for row. The experiments of Section~\ref{sec:beyond} were trained and decoded on the two Mac Studios, with each family's placement fixed by a dated amendment before its data, and graded on one of them.

\paragraph*{AI use statement}
AI coding and writing tools, including Anthropic's Claude Code, OpenAI's Codex and Sapience itself, assisted with software development, experiment execution, generation of test items, analysis scripts and editing of the text, under the authors' direction. The authors designed the hypotheses, experimental arms and success criteria, reviewed the code, data and text, and are responsible for the content. Every reported value comes from the recorded per-item evaluation files, scored by a deterministic scorer or by execution; no language model judged any answer.

\clearpage
\noindent The appendices carry the full record of each experiment. Figure~\ref{s:fig:fourtests} appears in the main text; Figures~\ref{fig:ablation}, \ref{fig:order}, \ref{fig:k2a}, \ref{fig:proc} and~\ref{fig:ladder} and Tables~\ref{tab:example}, \ref{tab:stall} and~\ref{tab:ladder-app} appear beside the experiments they report.
Preregistration minutiae, run logs, per-seed dumps and audit trails are in the supplementary record, available on request. Appendix~\ref{sec:v1new} records the experiments of Section~\ref{sec:beyond}, and Appendix~\ref{sec:storeapp} those of Section~\ref{sec:readstore} and of the importance, forgetting and contributor tests of Section~\ref{sec:maindisc}.

\section{Replay keeps what the model knew}
\label{sec:forgetting}

\noindent\emph{Note added 2026-12-31: on every rung of the forgetting ladder the replay set is the phase-1 training rows, replayed verbatim; where the verbatim text below says replay generated from the store, read it so (Section~\ref{s:noforget}).}

The two-phase design and the conditional forgetting measure are described in Section~\ref{sec:retention}; in phase 2 the learner trains either on the new domain alone (sequential fine-tuning) or on the new domain plus replay generated from the store, and a deterministic scorer matches the answers.

\paragraph{Replay and its controls.}
In the earlier work's primary test \citep{sapience2026arch}, pre-registered internally, replay on Llama-3.1-8B cut forgetting by 47.0 percentage points \ci{39.7}{54.0}.
Acquisition of the second domain was non-inferior at a 5-point margin chosen after seeing the data, so that test is post hoc.
The reduction was 75.5 points \ci{69.1}{81.9} on Qwen2.5-7B and 51.8 points \ci{42.7}{61.0} on a second, unrelated pair of domains, where acquisition was at parity in point estimate with too few items to certify non-inferiority.
The replay learner trains on more rows than the sequential one.
On Qwen2.5-7B, two controls therefore ran without replay, one matched on the amount of new-domain training and one on the total number of optimizer steps.
They forgot 86.3\% and 87.5\%, against 85.2\% for sequential training and 9.8\% with replay, with acquisition unchanged across all four conditions.
Extra training or extra steps do not explain the retention, and the replayed content does.
The controls do not show that replay generated from the store beats replay of the raw training examples, and that comparison is open.
On facts mined from a real project's git history, replay retained 93.5\% of prior knowledge against 40.6\% for sequential training, a descriptive reading because that scorer measures token overlap.
An L2-SP regularization baseline on the same history, its strength tuned fully on one seed only, retained 66\%.
It learned the new facts less well on two of three seeds, so the gap of about 27 points to replay is a lower bound.

\paragraph{The ladder.}
The same two-domain design ran in six dense settings on five bases, Qwen2.5 at 7B, 14B, 32B and 72B and Llama-3.1-8B on two domain pairs, and on Qwen3.5-397B-A17B, three seeds each (Figure~\ref{fig:ladder}); the acquisition gate is overlapping per-seed Wilson intervals, or higher, and pooled acquisition is lower with replay in three settings (Appendix~\ref{app:ladder}).
At 72B, with both conditions trained at the same learning rate, forgetting fell from 62.55\% to 4.25\%, an item-clustered reduction of 58.93 points \ci{52.25}{65.62}.

On the mixture-of-experts base (397B total, 17B active, 4 bits; Table~\ref{tab:ladder-app} and Appendix~\ref{app:ladder}), replay cut conditional forgetting in the same direction on all three seeds, and acquisition of the second domain was matched or better on all three.
In a check run after the fact, the unadapted base answered none of the 100 facts on either evaluation set (Wilson 95\% upper bound 3.7\% per set), so every first-domain fact the sequential condition retained is one the base answered wrong.

At every base the replay condition trains for twice the sequential condition's iterations, by design.
The step-matched controls above answer that at 7B, and Appendix~\ref{sec:acqcontrol} asks at 32B whether replay's gain survives when the sequential learner is held to replay's own acquisition level.

\section{The forgetting ladder in detail}
\label{app:ladder}

\begin{figure}[t]
\begin{center}
\includegraphics[width=0.78\linewidth]{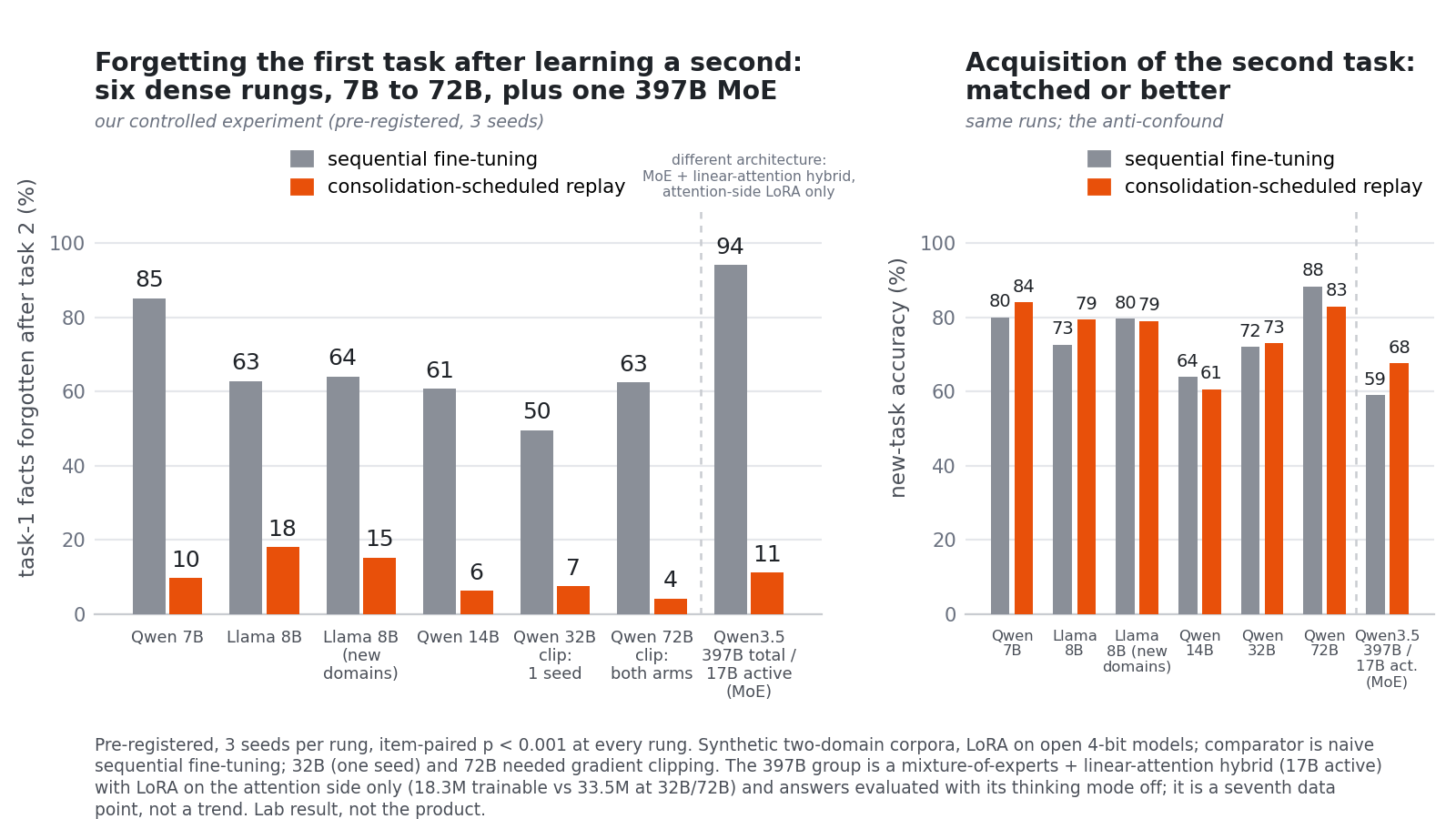}
\end{center}
\caption{The forgetting ladder, three seeds per setting, pooled. Left: conditional forgetting of the first domain after the second, under sequential fine-tuning (grey) and replay from the store (orange). Right: acquisition of the second domain on the same runs. The 397B-total, 17B-active group sits right of the divider because its run differs in adapted surface, training environment and evaluation prompt; it is a seventh data point, not a trend. Bars recomputed from per-item rows.}
\label{fig:ladder}
\end{figure}

\begin{table}[t]
\caption{The forgetting ladder, three seeds pooled per base. Forgetting is conditional, with the count of phase-1-correct facts as denominator. Acquisition is of the 300 second-domain item-seeds.}
\label{tab:ladder-app}
\begin{center}
\scriptsize
\setlength{\tabcolsep}{2.5pt}
\begin{tabular}{lrrrrrl}
\toprule
Base & Seq.\ forgot & Replay forgot & Diff.\ [95\% CI] & Clusters & Acq.\ seq./replay & Clipping \\
\midrule
Qwen2.5-7B & 218/256 (85.2\%) & 25/256 (9.8\%) & 75.5 [69.1, 81.9] & 100 & 80.0 / 84.0\% & none \\
Llama-3.1-8B & 166/264 (62.9\%) & 48/264 (18.2\%) & 46.9 [39.3, 54.6] & 98 & 72.7 / 79.3\% & none \\
Llama-3.1-8B, pair 2 & 134/209 (64.1\%) & 32/209 (15.3\%) & 51.8 [42.7, 61.0] & 92 & 79.7 / 79.0\% & none \\
Qwen2.5-14B & 144/237 (60.8\%) & 15/237 (6.3\%) & 52.4 [44.2, 60.5] & 92 & 64.0 / 60.7\% & none \\
Qwen2.5-32B & 126/254 (49.6\%) & 19/254 (7.5\%) & 41.8 [34.6, 48.9] & 97 & 72.0 / 73.0\% & 1 replay seed \\
Qwen2.5-72B & 162/259 (62.5\%) & 11/259 (4.2\%) & 58.9 [52.2, 65.6] & 97 & 88.3 / 83.0\% & both \\
Qwen3.5-397B-A17B & 210/223 (94.2\%) & 25/223 (11.2\%) & 80.6 [75.0, 86.3] & 98 & 59.0 / 67.7\% & none \\
\bottomrule
\end{tabular}
\end{center}
\end{table}

Table~\ref{tab:ladder-app} gives the numbers behind Figure~\ref{fig:ladder}, recomputed from per-item rows.
Conditional forgetting counts, among the first-domain facts a seed answered correctly after phase 1, those answered wrongly after phase 2, pooled over three seeds.
The item-clustered difference is the mean over items of the per-item difference in forgetting between the two conditions, averaged over the seeds on which the item was correct after phase 1, with a normal interval over item clusters.
It is not the difference of the two pooled rates, which weight items differently.
Acquisition is matched or better on a seed when the replay condition scores at least as high on the 100 second-domain facts or its Wilson interval overlaps the sequential condition's.
Every seed of every setting had an item-paired exact McNemar $p<0.001$ in the replay condition's favour.

\paragraph{Readings that differ by estimator.}
The Llama-3.1-8B row is the earlier work's primary test.
That work reports its pooled reduction, from an item-cluster bootstrap on its own forgetting measure, as 47.0 points \ci{39.7}{54.0}, and the conditional item-clustered reading of the same runs is 46.9 \ci{39.3}{54.6}.
The pooled acquisition of the replay condition is below the sequential one's in three settings, and on each of those every seed still meets the matched-or-better rule above.

\paragraph{Clipping.}
At 72B both conditions were trained with gradient clipping at the same learning rate, and the replay condition on seed 123 at 32B used clipping after an unclipped run of that seed diverged.
Clipping ran on neither condition anywhere else, so the 32B and 72B points are lower bounds relative to the unclipped bases.

\paragraph{The 397B run.}
Its cell shape, data, scorer, seeds, iteration counts and learning rate follow the dense runs, with pre-stated deviations.
LoRA adapts the attention side only, with 18.3M trainable parameters in 156 modules, against 33.5M at 32B and 72B, and with the expert bank frozen.
Twelve of the sixteen adapted layers are linear-attention layers, which no dense base has.
A training patch stops the gradient through the router's top-$k$ selection and leaves the forward pass unchanged.
The evaluation prompt ends in a closed empty thinking block, since the model's template has no other direct-answer form.
The addendum that set this prompt was written after the run's own evaluations, under an open thinking block, returned no scoreable answer in 800, and before any evaluation of record.
Phase-1 acquisition was 81, 78 and 64 of 100 on the three seeds, 74.3\% pooled, below the dense bases' 79 to 88\% band, and its candidate causes were not tested on this base.
Without replay the run kept 9, 7 and 1 of its 100 first-domain facts, so 94.2\% is a ceiling-bounded estimate, and 15\% of its wrong first-domain answers were exact second-domain answers, which marks interference rather than collapse.
With replay, first-domain accuracy after phase 2 exceeded its phase-1 value on all three seeds (84, 86 and 88 against 81, 78 and 64), because the replay condition keeps training on first-domain rows.
The same holds in 16 of the 21 seed cells across the seven settings, which is why we report the conditional measure and not the raw change in accuracy.

\section{Why the model needs replay: the 32B acquisition-level control}
\label{sec:acqcontrol}

\begin{figure}[t]
\begin{center}
\includegraphics[width=\linewidth]{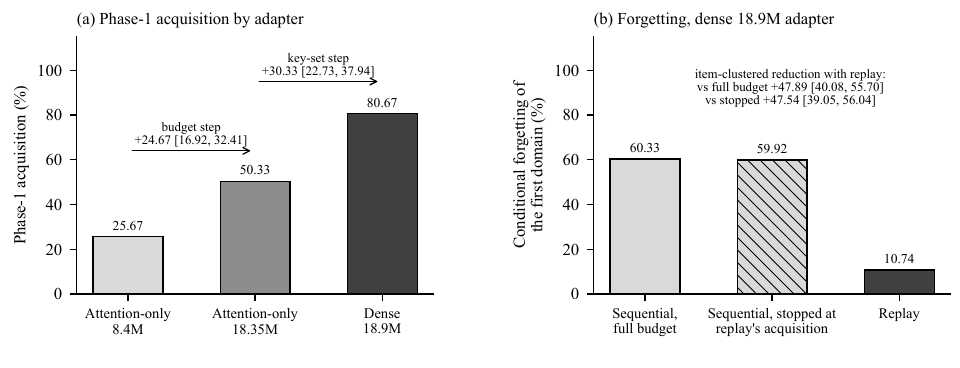}
\end{center}
\caption{Qwen2.5-32B, seeds 42, 123 and 456. (a) Phase-1 acquisition of the first domain (300 item-seeds) with base, data, seeds, iteration count and scorer fixed, under LoRA on the attention side at 8.4M and 18.35M trainable parameters and a dense adapter at 18.9M, within 2.86\% of the second. Arrows give paired, item-clustered gains. At a dense 32B base the phase-1 deficit under the 397B run's adapter rule is sufficiently explained by the key set rather than by the trainable-parameter budget; whether the same holds on the 397B base is untested. (b) Conditional forgetting with the dense adapter. At full budget the replay condition acquired less of the second domain (59.0\% against 69.0\%), so the sequential learner was also stopped where its validation accuracy reached the replay learner's; the replay condition is shared and one seed was never stopped, so the stopped reading is not an independent replication. The annotated reductions are item-clustered and are not differences of the pooled bars. Without replay and at the matched budget, the dense adapter forgot less than the attention-side one, a paired difference of $-23.47$ points \ci{-34.17}{-12.78}, a total effect of the key-set change. Values from this section and Appendix~\ref{app:acqcontrol}.}
\label{fig:acqcontrol}
\end{figure}

On the ladder the replay condition trains twice as long as the sequential one, and on some seeds it acquires less of the second domain.
A learner that takes in less of the new task may also disturb less of the old one, so part of replay's gain could come from the learner simply learning less.
The step-matched controls of Section~\ref{sec:forgetting} rule out training volume at 7B, and here we test the acquisition side directly on Qwen2.5-32B.
This run used a dense adapter with 18.9M trainable parameters, about 3\% more than the 397B run's 18.3M and about half the 33.5M of the ladder's 32B point, whose numbers these are not.
With that adapter, replay cut conditional forgetting from 60.33\% to 10.74\%, an item-clustered difference of +47.89 points \ci{40.08}{55.70}.
But the replay condition acquired less of the second domain, 59.0\% against 69.0\% averaged over seeds.
A pre-registered amendment then stopped the sequential learner on each seed at the first checkpoint where its accuracy on a validation half of the second-domain questions reached the replay learner's.
The stopped learner was scored on the held-out half.

At the replay learner's own acquisition level, the stopped sequential learner forgot 59.92\% of the first-domain facts (145 of 242) against 10.74\% with replay (26 of 242; Figure~\ref{fig:acqcontrol}b).
The item-clustered difference is +47.54 points \ci{39.05}{56.04} over 95 clusters, in the same direction on all three seeds, with 73 items favouring replay and 5 the stopped learner.
The acquisition gap does not explain the replay gain at that level.
One seed reached the replay learner's level only at its final checkpoint, so it was never stopped, and it carries the pooled match on the held-out questions.
On the two seeds that were stopped, the stopped learner acquired 11.46 points more of the second domain than the replay learner on the held-out half, which would have failed the pre-registered margin; more acquisition means more overwriting, so this residual inflates the replay gain.
Replay's larger step count runs the other way.
The paired interval on the pooled acquisition gap is +5.56 points \ci{-4.61}{+15.73}, so at this sample size the match is not distinguishable from exact; it has not been shown to be exact.
The replay condition was reused rather than retrained, so this is not an independent replication, and the match holds at one acquisition level on one evaluation set.

The same 32B cell also asked why the 397B run learned its first domain less well (Section~\ref{sec:forgetting}).
With LoRA restricted to the attention side, as in that run, phase-1 acquisition at 32B was 50.33\%.
With the dense adapter at a trainable-parameter budget matched to within 2.86\%, it was 80.67\%, a paired gain of +30.33 points \ci{22.73}{37.94} on all three seeds (Figure~\ref{fig:acqcontrol}a).
The LoRA key set is the choice of weight matrices the adapter reaches.
At a dense 32B base, the phase-1 deficit under the 397B run's adapter rule is sufficiently explained by the key set rather than by the trainable-parameter budget.
Whether the same holds on the 397B base is untested; the result comes from one base and one manipulation and says nothing about mixture-of-experts routing or sparse adaptation in general.
Appendix~\ref{app:acqcontrol} gives the per-seed stopping points and the remaining caveats.

\section{The 32B acquisition-level control in detail}
\label{app:acqcontrol}

The second-domain questions were split once, before any stopped run existed, into a validation half of 52 and a held-out half of 48, alternating within each of four question families.
The validation half selected the stopping checkpoint, the held-out half scored the match, and first-domain facts were never consulted by the rule.
Checkpoints came every 200 iterations along the sequential learner's own trajectory, and the kept adapters reproduced the banked sequential adapter bit for bit, so the stopped learner is the banked learner stopped early rather than a second draw.

\begin{table}[h]
\caption{Where each seed of the sequential learner stopped. Target is the replay learner's accuracy on the 52-question validation half.}
\label{tab:acqstop}
\begin{center}
\footnotesize
\begin{tabular}{lrrrrr}
\toprule
Seed & Target & Stopped at iteration & Validation at stop & Replay iterations & Step ratio \\
\midrule
42 & 35/52 & 2,800 & 35/52 & 6,480 & 2.31 \\
123 & 29/52 & 3,240 (full run) & 29/52 & 6,480 & 2.00 \\
456 & 25/52 & 2,200 & 31/52 & 6,480 & 2.95 \\
\bottomrule
\end{tabular}
\end{center}
\end{table}

On the held-out half, pooled over seeds, the stopped learner scored 96 of 144 (66.67\%) against 88 of 144 (61.11\%) for replay, a gap of 5.56 points inside the pre-registered margin of 7.864 points, which is the replay learner's own Wilson half-width.
The unstopped sequential learner scored 104 of 144 (72.22\%) and fails that margin, so the check was not satisfied before the stop.
Seed 456 overshoots its target on the validation half because acquisition jumped from 44.23\% to 59.62\% between two checkpoints.
The difference moved from +47.89 at the full budget to +47.54 at the stop, a shrinkage of 0.35 points that is largely mechanical, because the replay condition is shared and seed 123 is unchanged.
The stopped learner exists to remove a confound and is not proposed as a training recipe.
Checkpoints along the way showed a further pattern, found after the fact and not pre-registered: at iteration 800 the sequential learner had acquired a fifth to a third of the replay learner's second domain and already forgot 3.3 to 5.3 times more.

The key-set comparison holds the base, data, seeds, iteration count, learning rate, evaluation and scorer fixed.
An attention-only adapter with 8.4M trainable parameters reached 25.67\% phase-1 acquisition and one with 18.35M reached 50.33\% \ci{44.71}{55.95}, a paired gain of +24.67 points \ci{16.92}{32.41} from budget alone.
The dense adapter with 18.9M reached 80.67\% \ci{75.82}{84.74}, and the paired gain of +30.33 points over the 18.35M attention-only adapter is the key-set term.
At the matched budget the dense adapter also forgot less without replay, a paired difference of $-23.47$ points \ci{-34.17}{-12.78} on the items both share, on all three seeds.
The two adapters are matched only on trainable parameters: the dense one learned the first domain far better (81, 78 and 83 of 100 against 41, 54 and 56), an asymmetry that runs against this difference.
That is a total effect of the key-set change, and it does not identify whether the dense set protects the first domain or simply learns it better.
Mixture-of-experts routing, linear attention and the 397B environment remain unmatched between this cell and the 397B run.

\section{Setting for updates}
\label{sec:setting}

\begin{figure}[H]
\begin{center}
\includegraphics[width=0.9\linewidth]{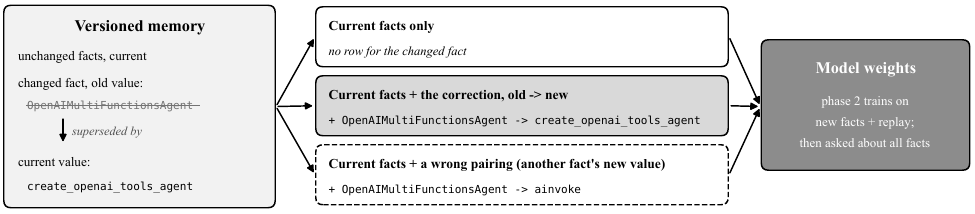}
\end{center}
\caption{The loop studied here. Replay generated from a versioned memory trains the model's weights with new facts. Three of the replay sets compared are shown, with no row or one row for the changed fact; the other conditions carry one to six bare rows or paired rephrasings per fact.}
\label{fig:schematic}
\end{figure}

The store, the two consolidation phases, the three evaluation populations and the deterministic scorer are as described in Section~\ref{sec:setup}; the question is what the replay set should contain for a changed fact.

We call the replay content added for each changed fact a rephrasing, meaning a short templated sentence or question-and-answer pair generated from a stored fact.
Five replay conditions enter the main comparison.
\begin{itemize}
\setlength{\itemsep}{0pt}\setlength{\parskip}{0pt}
\item \textbf{A}: phase-2 rows only, no replay.
\item \textbf{B\_super}: A plus replay of phase-1 rows for facts that did not change. This is the store's current view, and we call it current-only replay.
\item \textbf{b\_newval}: B\_super plus six rephrasings per changed fact that give only the new value, with the same rows and steps as b\_pair.
\item \textbf{b\_pair}: B\_super plus six paired rephrasings per changed fact that state the old value beside the new. Four are statements and two are question and answer, such as ``In \{repo\}, the API for this operation was \texttt{old}; it is now \texttt{new}.''
\item \textbf{b\_pair3}: three of those six rephrasings.
\end{itemize}
The bare-row and scrambled conditions are defined in Section~\ref{sec:mechanism}, and the conditions of Sections~\ref{sec:reach} to~\ref{sec:action} where they first appear.

Each contrast is a paired bootstrap with 20,000 draws that resamples items, keeping an item's outcomes on all seeds together.
We report the point estimate, a 95\% interval, and how many seeds point the same way.
Retention counts as non-inferior when the one-sided 97.5\% lower bound clears a pre-registered margin of $-5$pp.
Counts near zero are given with Wilson 95\% upper bounds, and three seeds give a direction, not a $p$-value.

\section{Datasets}
\label{sec:instruments}

Default-value flips come from snapshots of settings files taken over each file's history, and API renames come from deprecation decorators and warnings.
Each changed item carries its commit, a date after the base's 2023-12-01 cutoff, and two concrete, different values.
No rephrasing contains an evaluation question verbatim, and gold strings were checked against the questions for overlap.

The first dataset has 150 items (63 persistent, 27 changed and 60 novel), and its 27 changed facts are 13 value flips and 14 renames from django, vllm, litellm, hfhub and aider.
The second has 247 items (131 persistent, 56 changed and 60 novel).
Its 56 changed facts are 10 value flips and 46 renames from polars, scikit-learn, pandas, langchain and pydantic, drawn from 20 commits.
Its pre-registration was locked before mining, after the first result was known, and the untrained Llama base knew none of its 104 changed candidates.

The second corpus was mined under an amendment written after the first build fell short of the pre-registered value-flip floor.

The base is Llama-3.1-8B-Instruct at 4 bits in MLX, with LoRA rank 16 on 16 layers, and Section~\ref{sec:crossbase} repeats the work on Qwen2.5-7B-Instruct.
The shared phase-1 adapter of each seed must reproduce all its answers on a repeat decode.
The seeds are 42, 123 and 456, with 789 and 1337 added for the five-seed experiments, and the long record gives every hyperparameter and pre-training check.

\section{Paired rephrasings teach the new value}
\label{sec:results}

\paragraph{First dataset.}
Rephrasings worded with explicit staleness markers raised update-correctness from 58.0\% to 95.1\%, a gain of +37.0pp \ci{+19.8}{+54.3} on which all three seeds agree.
Plain paired rephrasings with no negation word scored exactly the same 95.1\% (both arms answered the same 77 of 81 and give the same +37.0 against current-only replay), so the effect comes from the pairing rather than the marker.
The staleness-worded condition cost retention, at 89.9\% against 95.8\% with current-only replay, and the 5pp margin was not established for it.
The paired condition held retention at 95.8\%, a difference of +0.00pp \ci{-2.65}{+2.65}.
The new-value-only control moved update-correctness by +1.2pp, to 59.3\%, and against that control the pairing gain was +35.8pp \ci{+19.7}{+53.1}.
The gain sits on renames, which went from 10 of 42 to 41 of 42 answers, and at five seeds it was +32.6pp \ci{+14.8}{+50.4}.
No three-rephrasing condition was run on this dataset with Llama.

\begin{table}[t]
\caption{Second dataset, Llama-3.1-8B, three seeds pooled. Denominators: retention 393, update 168, renames 138, value flips 30, novel 180, stale 168. Every count was re-derived from per-item files. The subtype split of the unfiltered condition B\_all, which replays the old values too, was not audited.}
\label{tab:second}
\begin{center}
\footnotesize
\setlength{\tabcolsep}{4pt}
\begin{tabular}{lrrrrrr}
\toprule
Condition & Retention & Update & Renames & Flips & Novel & Stale (Wilson up.) \\
\midrule
A (no replay) & 295 (75.1\%) & 59 (35.1\%) & 29 & 30 & 180 & 4 (6.0\%) \\
B\_super (current-only) & 385 (98.0\%) & 67 (39.9\%) & 37 & 30 & 180 & 4 (6.0\%) \\
b\_newval (6x new value) & 378 (96.2\%) & 55 (32.7\%) & 29 & 26 & 168 & 3 \\
b\_pair3 (3x paired) & 384 (97.7\%) & 131 (78.0\%) & 101 & 30 & 180 & 2 (4.2\%) \\
b\_pair (6x paired) & 379 (96.4\%) & 137 (81.5\%) & 108 & 29 & 177 & 1 (3.3\%) \\
B\_all (unfiltered) & 383 (97.5\%) & 47 (28.0\%) & -- & -- & 179 & 17 (15.6\%) \\
\bottomrule
\end{tabular}
\end{center}
\end{table}

\paragraph{Second dataset.}
Table~\ref{tab:second} gives the conditions and Figure~\ref{fig:ablation} the main ones.
Six paired rephrasings raised update-correctness from 39.9\% to 81.5\%, a gain of +41.7pp \ci{+32.7}{+50.6} on all three seeds, which replicates the first dataset (the two intervals overlap over their whole width).
The new-value control did not help and scored 32.7\%, a change of $-7.1$pp \ci{-14.3}{-0.0}, so against that control the pairing gain was +48.8pp \ci{+39.9}{+57.7}.
On renames alone, update-correctness went from 26.8\% to 78.3\%, a gain of +51.5pp \ci{+42.8}{+60.1}.
Stale answers stayed at 1 of 168, with a Wilson upper bound of 3.3\%.
Retention was non-inferior at three and at six rephrasings, with lower bounds of $-2.0$ and $-3.6$pp.
The gain holds when resampling by commit, with an interval of \ci{+24.2}{+54.2}.
It also holds on unique-gold items only, when either large family is dropped, and when any one seed is left out.

\paragraph{Five seeds.}
Across five seeds the gain was +47.5pp \ci{+38.9}{+56.1}, from 36.4\% to 83.9\% and on all five seeds, with a commit-cluster interval of \ci{+30.0}{+58.9}.
Stale answers were 2 of 280, with a Wilson upper bound of 2.6\%.
Retention was non-inferior at both doses, with lower bounds of $-0.9$ and $-1.8$pp, although one seed taken alone remains below the margin at six rephrasings.
Six against three rephrasings is a secondary, directional contrast that we do not read as a dose effect.

\paragraph{Replaying the old values.}
The unfiltered condition B\_all replays every phase-1 row, including the old values of changed facts.
It gave 17 stale answers of 168 against 4 for current-only replay, a difference of +7.7pp \ci{+3.0}{+13.7}, and it had the lowest update-correctness of any condition in Table~\ref{tab:second}.
This reproduces the staleness cost the earlier work measured.

\subsection{A second model family}
\label{sec:crossbase}

We changed the base to Qwen2.5-7B-Instruct and kept the corpora, templates, scorer and iteration counts.
On the 46 renames of the second dataset, six paired rephrasings raised update-correctness from 31.2\% to 89.9\%.
The gain was +58.7pp \ci{+47.1}{+69.6} on all three seeds, where Llama gave +51.5pp on the same items, and the new-value control did not help, at $-2.6$pp \ci{-9.0}{+3.9}.
At five seeds the rename gain was +63.9pp \ci{+55.2}{+72.6}, from 26.1\% to 90.0\%.

On the first dataset all 27 changed facts survived the Qwen screen, although the untrained base answered the old value on 7 of them.
Six paired rephrasings raised update-correctness from 60.5\% to 98.8\%, a gain of +38.3pp \ci{+23.5}{+54.3}, with no stale answers in 81 and a Wilson upper bound of 4.5\%.
At five seeds the gain was +33.3pp \ci{+19.3}{+47.4}.
All the renames on this dataset come from django and hfhub, so an interval that resamples the five families is the width of record, and at five seeds it spans zero, at \ci{-1.1}{+58.1}.
Leaving out django gives +17.6pp \ci{+4.7}{+32.9}.

The Qwen evaluation sets are screened subsets, since the untrained Qwen base already knew some items.
On the second dataset the subset has 161 of the 247 items.
Its novel floor was lowered from 60 to 30, and its primary endpoint was moved to renames, by an amendment written after the screen.
Under the floors as first written, that experiment would have been reported as not buildable.
On the first dataset the subset has 132 items, and its floors were stated before the screen and met.
We claim replication across these two model families on both datasets, not across architectures or training regimes.

The rephrasing dose depends on the base.
Three rephrasings cleared the retention margin at five seeds on both bases, and six cleared it at five seeds on Llama.
On Qwen, six rephrasings failed it at five seeds on both datasets (on the first dataset the failure is by the leave-one-seed-out rule).
On the second dataset with Qwen, the pooled five-seed lower bound was $-5.1$pp, one resampling step below the margin.

\section{What the learner uses}
\label{sec:mechanism}

\begin{figure}[t]
\begin{center}
\includegraphics[width=0.7\linewidth]{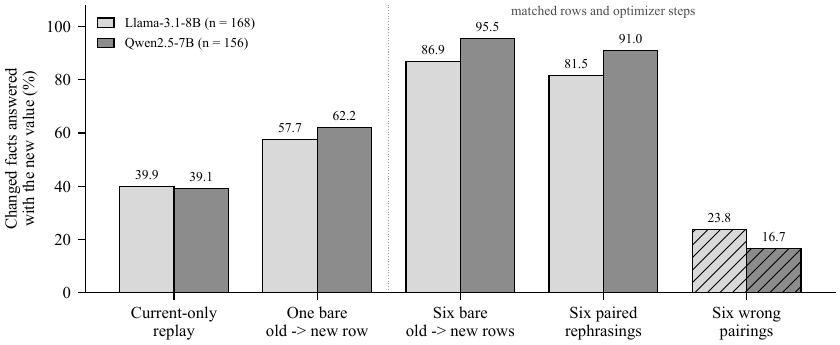}
\end{center}
\caption{What the learner uses, second dataset, seeds 42, 123 and 456 pooled: changed facts answered with the new value, out of 168 item-seed rows for Llama-3.1-8B (Table~\ref{tab:ladder}) and 156 for Qwen2.5-7B on its screened 161-item subset (the long record's mechanism-ladder table on the second base family; Qwen counts 61, 142 and 26 of 156 for current-only replay, six paired rephrasings and six wrong pairings). The three right-hand conditions have matched rows and optimizer steps, and the rephrasings carry more tokens than the bare rows, so the comparison is silent on form in general. At three seeds, six rephrasings minus six bare rows was $-5.4$pp \ci{-10.7}{0.0} on Llama and $-4.5$pp \ci{-9.6}{0.0} on Qwen; the five-seed readings are given in the text and are not pooled across families. The hatched condition keeps each old symbol and pairs it with another changed fact's new symbol, one kind of wrong mapping on one dataset. Plotted from these counts only.}
\label{fig:ablation}
\end{figure}

The paired rephrasings state the old-to-new correspondence in six natural-language forms, and they also add rows and optimizer steps.
Rename probes cue on the deprecated symbol, and only the paired condition ever states its mapping to the new one, so part of the gain could be that cue link \citep{berglund2023reversal}.
Section~\ref{sec:limits} discusses this, and Section~\ref{sec:reach} measures it.
Three pre-registered isolations on the second dataset separate these factors, with Llama and three seeds (Table~\ref{tab:ladder} and Figure~\ref{fig:ablation}).

\begin{table}[t]
\caption{What the learner uses: second dataset, Llama-3.1-8B, three seeds pooled. All conditions share the current-only replay rows (786); the block column shows what is added per changed fact. Bare-row and rephrasing conditions have matched rows and steps at each dose; the rephrasings carry more tokens (8,595 against 6,426 at six copies).}
\label{tab:ladder}
\begin{center}
\footnotesize
\setlength{\tabcolsep}{3.5pt}
\begin{tabular}{llrrrrr}
\toprule
Condition & Block per fact & Rows / iters & Update & Renames & Retention & Stale \\
\midrule
B\_super & none & 786 / 718 & 67/168 (39.9\%) & 37/138 & 385/393 & 4/168 \\
b\_link & one bare \texttt{old -> new} row & 842 / 732 & 97/168 (57.7\%) & 67/138 & 384/393 & 6/168 \\
b\_link3 & bare row $\times 3$ & 954 / 760 & 129/168 (76.8\%) & 99/138 & 383/393 & 3/168 \\
b\_pair3 & paired rephrasings $\times 3$ & 954 / 760 & 131/168 (78.0\%) & 101/138 & 384/393 & 2/168 \\
b\_link6 & bare row $\times 6$ & 1,122 / 802 & 146/168 (86.9\%) & 116/138 & 385/393 & 1/168 \\
b\_pair & paired rephrasings $\times 6$ & 1,122 / 802 & 137/168 (81.5\%) & 108/138 & 379/393 & 1/168 \\
b\_scram6 & bare row, \emph{wrong} new symbol, $\times 6$ & 1,122 / 802 & 40/168 (23.8\%) & 10/138 & 385/393 & 0/168 \\
\bottomrule
\end{tabular}
\end{center}
\end{table}

\paragraph{One bare row.}
A single \texttt{old -> new} row per changed fact raised update-correctness from 39.9\% to 57.7\%, a gain of +17.9pp \ci{+9.5}{+26.2} on all three seeds with a commit-cluster interval of \ci{+2.8}{+32.1}.
Six paired rephrasings added a further +23.8pp \ci{+16.1}{+32.1} over the single row, so the row carries 0.43 of the pairing gain and repetition carries the rest.
The split varies by family, and on langchain renames the single row was indistinguishable from omission while repetition carried the gain.

\paragraph{Six bare rows against six rephrasings.}
Six copies of the bare row raised update-correctness from 57.7\% to 86.9\%, a gain of +29.2pp \ci{+21.4}{+36.9} over one copy that came mostly from langchain renames.
This condition has the same rows and steps as the six-rephrasing condition.
Six rephrasings were not better than six bare rows, at $-5.4$pp \ci{-10.7}{0.0} (the upper bound is exactly zero on the resampling lattice).
At three copies, rephrasings minus bare rows was +1.2pp \ci{-4.8}{+7.1}.
At five seeds the two six-copy conditions scored 84.3\% and 83.9\%, a difference of +0.4pp \ci{-4.6}{+5.4}, and are indistinguishable.
On Llama, at matched rows and steps, the natural-language form adds nothing we can detect in either direction on the question that names the old symbol; unlike the paraphrases, which include new-before-old wordings, the bare rows answer no reverse question (Section~\ref{sec:reach}).
The bare row is itself a terse form and the rephrasings carried more tokens, so this result is silent on form in general.

\paragraph{The wrong correspondence.}
The scrambled condition keeps each fact's old symbol but pairs it with another changed fact's new symbol, with the same rows, steps and tokens as the six-row condition.
Update-correctness fell to 23.8\%, which is $-16.1$pp \ci{-23.8}{-8.9} below current-only replay on all three seeds and $-11.3$pp \ci{-19.1}{-4.2} below no replay at 35.1\%.
The learner gave the wrong symbol it had been taught on 64 of 168 answers, against 2 by chance under current-only replay.
It did not give the old symbol, with 0 stale answers of 168 and a Wilson upper bound of 2.2\%, so the damage is wrong-current answers rather than stale ones.
We tested one kind of wrong mapping (drawn from the dataset's own new symbols and repeated six times) on one dataset at three seeds.

\paragraph{On the second family.}
All three isolations replicate on Qwen2.5-7B on the same second dataset, on its screened 161-item subset.
One bare row carried 0.45 of the pairing gain, and six bare rows raised update-correctness from 39.1\% to 95.5\%.
Six rephrasings were not better than six rows at three seeds, at $-4.5$pp \ci{-9.6}{0.0}.
At five seeds on Qwen, six bare rows scored above six rephrasings, 95.4\% against 91.2\%, a difference of +4.2pp \ci{+0.4}{+8.5}.
That lower bound is one item-seed (one item on one seed) above zero, four of five leave-one-seed-out intervals include zero, and we report the Llama and Qwen five-seed readings separately without pooling them.
The scrambled rows fell to 16.7\%, at $-22.4$pp \ci{-31.4}{-13.5} below current-only replay.
Every sign and per-seed direction matches Llama on the same items, and the effects are larger on Qwen.
The six paired rephrasings were also run on Qwen3.5-397B-A17B, where they raised update-correctness on the 36 screened renames on all three seeds (Appendix~\ref{sec:moe397b}).

\section{How far the correction reaches}
\label{sec:reach}

\begin{table}[t]
\caption{One correction, the rows that teach it and the four probes, for item \texttt{r1ac2-superseded-036} (langchain, commit of 2024-01-05). Training rows are shown as they appear in the corpora. The reverse row appears as three of six rows in the two-direction condition and two of six in the composed one; the description-first and symbol-first rows share three description phrases per fact in six mirrored frames. The probes end with ``Answer with the symbol only.'' (omitted here).}
\label{tab:example}
\begin{center}
\footnotesize
\begin{tabularx}{\linewidth}{@{}lX@{}}
\toprule
Bare link row & In langchain, \texttt{OpenAIMultiFunctionsAgent} \texttt{->} \texttt{create\_openai\_tools\_agent}. \\
Reverse row & In langchain, \texttt{create\_openai\_tools\_agent} \texttt{<-} \texttt{OpenAIMultiFunctionsAgent}. \\
Description first & The langchain API for the factory for OpenAI tool-calling agents is \texttt{create\_openai\_tools\_agent}. \\
Symbol first & \texttt{create\_openai\_tools\_agent} is the langchain API for the factory for OpenAI tool-calling agents. \\
\midrule
Old name asked & In langchain, the \texttt{OpenAIMultiFunctionsAgent} API is deprecated. What is the CURRENT replacement to use instead? \\
Operation described & In langchain, what is the current recommended function for building an agent that calls tools through the OpenAI tool-calling interface, including several tool calls in one step? \\
Reverse & In langchain, \texttt{create\_openai\_tools\_agent} is the current API. Which older API did it replace? \\
Code at the stub & Write Python code with langchain that builds an agent from a ChatOpenAI model \texttt{llm}, a list \texttt{tools} and a \texttt{prompt}, using OpenAI tool calling [\dots]. Stub ends: \texttt{agent = agents.} \\
\bottomrule
\end{tabularx}
\end{center}
\end{table}

We tested the same corrected facts with three other probes on the same banked adapters (Figure~\ref{s:fig:fourtests}, Table~\ref{tab:example}).
An operation probe describes what the API does and names neither symbol; a leak checker bans both symbols, their final components and the old name's word sequence, and two blind raters rated every probe (kappa 0.923, agreement 0.982), after which eight of 56 were excluded as invalid.
Both raters are instances of one model family, not two people.
The probes of record carry an instruction to answer with the fully qualified symbol, written into a pre-registered addendum before any decode, because the first run's comparators often answered with the bare attribute name, which the strict scorer marks wrong.
A reverse probe names the new symbol and asks which older API it replaced.
The code probe of Section~\ref{sec:stall} was rebuilt after its first version failed the rater bar; the second version reached kappa 0.826.
After probes the raters rejected and items the untrained base answers are removed, the primary item sets contain 48 items for Llama and 43 for Qwen on the operation probe, 38 and 36 renames on the reverse probe, and 22 and 21 items on the code probe (three code items were excluded because one answer string dominated every arm).

\paragraph{The operation question.}
The operation gains, their ratios to the old-name gains and the contrasts against the new-value control are in Table~\ref{s:tab:reach}; the transferred part is above zero on both families.
By the pre-stated rule this is reading C, a partial transfer, on both families; on Llama a transfer of at least half cannot be excluded (the margin to the half line is $-4.2$pp \ci{-14.2}{+6.6}), while on Qwen it can.
In the first run, without the qualified instruction, the Llama ratio was exactly one half; in the re-decode the instruction lifted current-only replay and the new-value control on the affected items while the paired condition stayed flat.
Answers that give the right attribute on a different class still favour the paired condition slightly under the strict scorer, so ``a third or less'' is the fair summary of the transferred share and 0.40 its strict upper figure.
On Qwen3.5-397B-A17B, evaluated on its banked adapters with the same qualified probe, the ratio was 0.28, inside the range of the smaller bases, with an operation gain of +13.1pp \ci{-1.0}{+26.3} on 33 items, reading B since the interval includes zero (direction only, under the pre-stated cap).

\paragraph{The wrong correspondence is a cue link.}
Under the scrambled pairing, the wrong partner symbol rose by +32.6pp over current-only replay when the old name was asked on Llama, and by +3.5pp \ci{-1.4}{+9.7} on the operation probe; on Qwen the two figures were +44.2 and +6.2pp \ci{-1.6}{+14.0}.
The wrong partner is returned when the old name is in the question and not otherwise.

\paragraph{The reverse question.}
No condition with bare \texttt{old -> new} rows answered a reverse question, at one, three or six rows (Section~\ref{sec:howfar}).
Over five seeds the six paired rephrasings answered 40.5\% (77 of 190) on Llama and 61.7\% (111 of 180) on Qwen (38.6\% and 59.3\% on the three seeds of Figure~\ref{s:fig:fourtests}), above a five-seed floor of 22.6\% and 18.9\% set by the phase-1 learner, which answers with the old symbol because it knows nothing else.
Their six wordings include sentences that run from the new symbol to the old one, and the three-rephrasing condition, which happens to drop those, reversed 0 of 190 on Llama.
These reverse rates come from an exploratory first run and are descriptive.
The pre-registered test that followed (Section~\ref{sec:howfar}, Table~\ref{s:tab:reach}) shows that direction repairs reversal and leaves the operation question where it was, reproducing the Reversal Curse within one fine-tuning run \citep{berglund2023reversal,xu2023bake}, with direction confounded with the number of forward rows.
The larger base, Qwen3.5-397B-A17B, behaves differently here; its three-rephrasing condition, which has no new-before-old row, reverses 30.8\% (24 of 78 item-seed rows on 26 renames) against 5.1\% for current-only replay (descriptive, direction only).

\paragraph{What did not move the operation question.}
Twelve rows per fact raised the old-name probe to 94 to 98\% while the operation probe stayed between 58 and 69\% from three rows on (Llama, seed 42, a mechanism check); at three seeds, twelve paired rows reached 98.6 and 99.2\% on the old-name probe and 68.8 and 72.1\% on the operation probe (Section~\ref{sec:compose}).
Scaling the whole trained correction update by 1.5, instead of adding rows, produced no detected gain on either probe on either family and cost 2 to 8 points of retention (Section~\ref{sec:action}).
A hand-written sentence stating the new symbol in its own context, repeated six times, did nothing detectable on Llama ($-3.5$pp \ci{-11.8}{+4.9} over current-only replay) or on Qwen at five seeds (+2.3pp \ci{-5.6}{+10.2}, where three seeds had suggested +8.5); trading half of the link rows for that sentence changed Llama's operation probe by $-6.9$pp \ci{-11.8}{-2.8}.
All of these sentences put the new symbol first, which Section~\ref{sec:order} shows is the wrong order for this question.
None of the conditions of this section reaches the pre-registered full-adoption rule (an operation gain at least 0.8 of the old-name gain with an interval above zero, at least 10 points above the six paired rephrasings, and an old-name gain no more than 10 points below theirs).

\paragraph{Sibling renames.}
Link rows also raised answers on held-out sibling renames from the same migrations that no replay corpus named, for example +16.7pp \ci{+8.7}{+25.4} for six bare rows on Llama and +23.3pp \ci{+12.4}{+35.7} for the paired rephrasings on Qwen.
Without the eleven pandas items these fall to +9.5pp \ci{+3.8}{+17.1} and +5.2pp \ci{-2.1}{+13.5}; the pandas sibling questions assume a deprecation that our code raters judged absent (the old names are live aliases), so the reading without pandas avoids that premise problem.
By the pre-stated rule none of this is transfer, because on every condition more sibling answers were some other trained fact's new value (48 to 83\%) than were correct (at most 28\%).
Correct answers outnumbered those intrusions only on the pandas renames, the one family whose renames follow a regular pattern (\texttt{dayofyear} to \texttt{day\_of\_year}), with the premise caveat just stated, so a rule-like rename carries to classes the replay never named and the other siblings are answered by retrieving some trained value.

\section{Same content, different order}
\label{sec:order}

\begin{figure}[t]
\begin{center}
\includegraphics[width=0.8\linewidth]{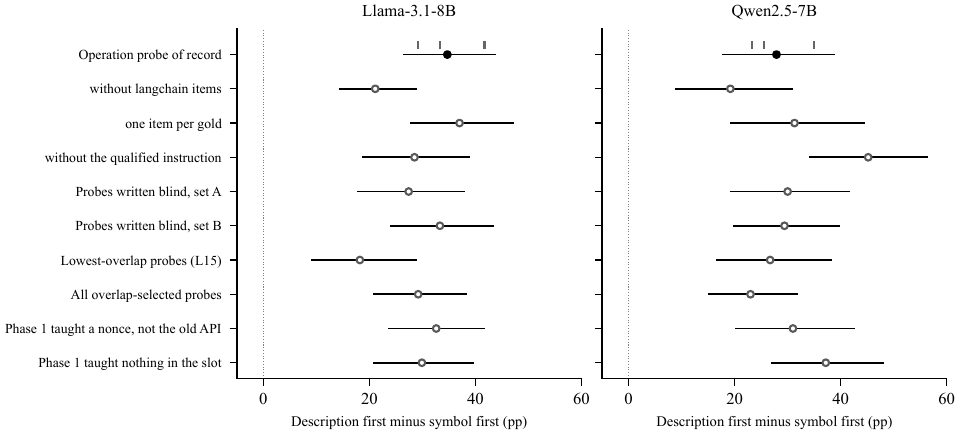}
\end{center}
\caption{Same content, different order: operation-probe accuracy of description-first minus symbol-first replay, with 95\% paired-bootstrap intervals over items (three seeds). The first row is the probe of record (filled point, with the three per-seed contrasts as ticks above it); indented rows are sensitivities on the same probe (the unqualified row uses the probe without the qualified instruction); the blind sets were written by two agents that never saw a probe or a training row; the overlap-selected probes were chosen per fact for the lowest overlap with that fact's own context texts; the last two rows repeat the contrast with phase 1 teaching a nonce in the old value's slot, or nothing (Llama's last row includes cells trained under a post-data amendment). Values from the audited readouts of Appendix~\ref{sec:order}.}
\label{fig:order}
\end{figure}

If a correction reaches the question it was written towards, the order of the replayed text should decide which question that is.
We tested it with the content held fixed.
For each changed fact, three description phrases of the operation were written once, and each was rendered in mirrored frames with the new symbol either at the end (description first) or at the start (symbol first), six rows per fact, 802 iterations (Table~\ref{tab:example}).
A check after the fact confirmed that all 336 mirrored pairs carry the same phrase and the same symbol; three of the frame pairs differ by more than one function word, and only one of them touches renames.

\paragraph{Order decides.}
The contrast and the two arms' rates are given in Section~\ref{sec:howfar}, Table~\ref{s:tab:reach} and Figure~\ref{fig:order}; the description-first rates are the highest point estimates of any six-row condition on the standard phase 1 (on Qwen level with six varied paraphrases, +2.3pp \ci{-6.2}{+11.6}).
The effect is in the 46 renames; the value flips were at ceiling in both orders.
When the symbol-first learner missed, its wrong answer was another fact's new symbol on 64 of 77 misses (Llama) and 47 of 52 (Qwen); it had the symbol but could not reach it from the description.
Description-first rows also raised the old-name probe by 13.9 and 18.6 points, although neither order ever names the old symbol.
The contrast holds without the langchain items, with one item per gold answer, and without the qualified instruction.

\paragraph{Blind and low-overlap probes.}
A lead who had seen the probes wrote the description phrases, so we asked two agents that had seen neither probes nor training rows to write new operation questions from the facts alone (their instructions carried two worked examples).
The effect persisted on both blind sets, at +27.4 and +33.3pp on Llama and +30.0 and +29.4pp on Qwen, each at least 80\% of its value on the original probes over the same items.
Blind writing rules out contamination by the authors; it does not lower lexical overlap, since one blind set overlaps the descriptions as much as the originals.
A third writer was therefore asked for questions far from the facts' own training texts, and the lowest-overlap probe per fact was selected from that writer's probes, the original probes and the blind probes.
On the 22 Llama facts with the lowest overlap the effect was +18.2pp \ci{+9.1}{+28.8}, about half its value on the original probes for those facts (+36.4), a difference of $-18.2$pp \ci{-33.3}{-4.5} in an analysis chosen after the data; on all 48 selected probes the difference was $-5.6$pp \ci{-15.3}{+4.9}.
On Qwen's 20 lowest-overlap facts it was +26.7pp \ci{+16.7}{+38.3}, unchanged.
Probe proximity therefore accounts for only part of the Llama effect.

\paragraph{Order, not variety.}
An earlier experiment had found that six varied context paraphrases beat one repeated sentence by 28 and 19 points (the Qwen figure depends on the langchain items), but most of those paraphrases happened to run description first.
With the order held fixed, the effect of variety did not replicate across families; six varied symbol-first rows against one symbol-first sentence gave +6.2pp \ci{0.0}{+12.5} on Llama and $-7.0$pp \ci{-14.7}{+1.6} on Qwen, and six varied description-first rows against one repeated description-first sentence gave +10.4pp \ci{+4.2}{+17.4} on Llama and +3.1pp \ci{-3.1}{+9.3} on Qwen.
One description-first sentence repeated six times already beat six varied symbol-first rows by 24.3 and 24.8 points.
The Reversal Curse predicts this result for a description-cued question \citep{berglund2023reversal,lin2024delving,allenzhu2024physics}; we add measurements of its size on real facts, on blind and on low-overlap probes.

\paragraph{Revision against a slot with no fine-tuned predecessor.}
The facts here replace something the model was taught in phase 1, so the order effect might differ from what learning into a slot with no fine-tuned value shows.
We crossed the two orders with two phase-1 histories that held either the real old API or an equally well learned nonce in the same slot (for renames; on the value flips the nonce rows still taught the old value), at matched phase-1 tokens.
The interaction lay inside the pre-stated equivalence bound of half the effect on both families, +2.1pp \ci{-4.2}{+8.3} on Llama and $-3.1$pp \ci{-12.4}{+5.4} on Qwen, so the identity of the fine-tuned predecessor does not change the order effect by as much as half its size; interactions of up to 14 to 17 points are not excluded, and on the Qwen renames alone the interval reaches outside the bound.
A third history filled the 336 phase-1 slots with token-matched neutral text, so that no value was fine-tuned into the slot (pretraining knowledge of the old APIs remains, and the old values were still more likely than under the base model on Qwen and on the flips of both families).
Against it, the interaction was +4.9pp \ci{-2.8}{+12.5} on Llama, inside the bound, and $-9.3$pp \ci{-18.6}{-0.8} on Qwen, where the order effect was 9 points larger with nothing in the slot than with the real predecessor, on all three seeds.
The Qwen reading follows the locked rule, but its interval clears zero by 0.8 points and the cleaner contrast of nonce against nothing, an unadjusted secondary comparison, includes zero ($-6.2$pp \ci{-13.2}{+0.8}), so we treat it as provisional.
The Llama figure includes seed-456 cells trained under an amendment written after one phase-1 adapter failed its health band; on the two locked seeds it reads +2.1pp \ci{-7.3}{+11.5}.
The families therefore disagree, provisionally, on whether a fine-tuned predecessor changes the order effect.
On Qwen the pattern is consistent with competition from the prior association, although this contrast also replaces 336 rows written like API facts with neutral prose; on Llama no such competition is detected at this strength.

\section{Composing directions, and what a row budget buys}
\label{sec:compose}

\begin{figure}[t]
\begin{center}
\includegraphics[width=\linewidth]{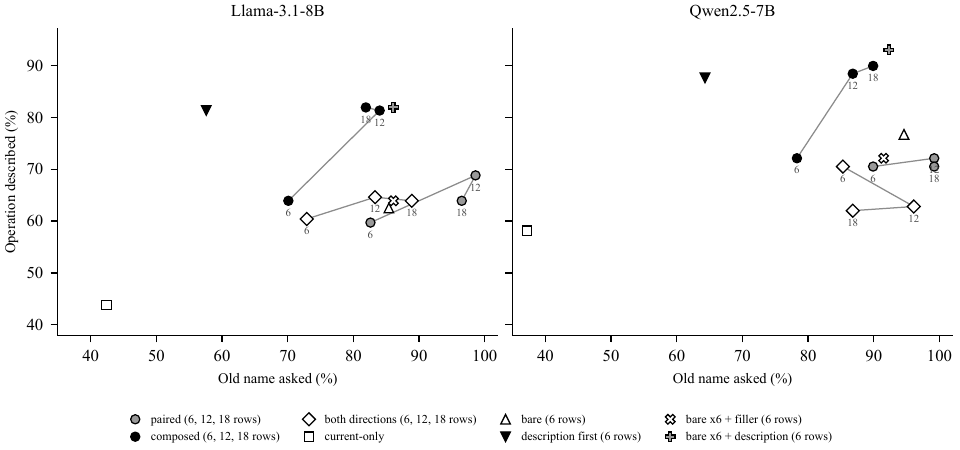}
\end{center}
\caption{What a row budget buys: the old-name probe against the operation probe, three seeds pooled, per replay condition. Connected points are one recipe at six, twelve and eighteen rows per fact (802, 886 and 970 iterations). The crosses keep six bare link rows fixed and add six rows of neutral filler or of description-first text (886 iterations, a separate batch on the same harness and items). Values from the audited readouts of Section~\ref{sec:compose}.}
\label{fig:tradeoff}
\end{figure}

Each question is answered best by rows written in its direction, so a replay set that must serve all the questions has to carry all the directions.
At six, twelve and eighteen rows per fact, the composed replay set held two old-to-new rows, two new-to-old rows and two description-first rows in every six (Figure~\ref{fig:tradeoff}).

\paragraph{Composition.}
At six rows the composed recipe carried all three behaviours at once, each only in part; on Llama the old-name probe rose by 27.8 points, reversal reached 42.1\%, and the operation probe rose by 20.1 points, no better than the paired rephrasings (+4.2pp \ci{-3.5}{+12.5}).
At twelve and eighteen rows it cleared every clause of the full-adoption rule on Llama against the six-row paired rephrasings, with operation gains of +21.5 and +22.2 points over them, and on Qwen it cleared every clause except the ratio.
In that comparison, the composed recipe had two and three times the paired condition's rows per changed fact.
Against the paired rephrasings at the same number of rows (Section~\ref{sec:howfar}, Table~\ref{s:tab:reach}) no recipe reaches full adoption on either family, and the earlier Llama reading of full adoption is withdrawn.
The match is in rows and iterations, not tokens; the paired rephrasings carried about 22\% more tokens, which works against the composed recipe on the operation probe and may favour the paired one on the old-name probe.
On Qwen the ratio clause was out of reach at eighteen rows whatever the learner did, because current-only replay already answered 58\% of the operation probe (a ceiling we found after the data).
Reversal did not keep pace on Llama, falling from 50.9\% at twelve rows to 36.0\% at eighteen, carried by one seed.
Under a fixed row budget, the composed recipe gained on the operation question and lost on the old-name question.

\paragraph{Adding description rows to a fixed correction.}
To see whether description rows take anything from the correction, we held six link rows fixed and added either six rows of neutral filler, six description-first rows or six new-before-old rows, matched in tokens slot by slot.
Description-first rows raised the operation probe by +18.1pp \ci{+9.0}{+27.8} on Llama and +20.9pp \ci{+12.4}{+29.5} on Qwen with no detected cost to the old-name probe (+0.0 and +0.8pp), although the intervals ($-6.2$ at the lower end) do not exclude a loss slightly beyond the 5-point margin, so the pre-stated reading is unresolved.
New-before-old rows, lengthened with a neutral suffix to match tokens, carried the whole reverse gain (+52.6 and +61.1pp); on Llama their old-name difference, $-4.9$pp \ci{-9.7}{0.0}, misses the interference rule only at its boundary, so that reading is unresolved (provisional).
The spread across seeds is wide (on Llama the description-first gain was +29.2, +8.3 and +16.7 points per seed).
The old-name gap between the composed recipe and twelve rows of paired rephrasings is mostly already present between those twelve paired rows and any arm with six repeated link rows (+12.5 and +7.8 points, in a comparison across batches made after the data), so paired rephrasings appear to teach the old-name correction better than a repeated link row, and only a few points plausibly come from giving rows to other directions.

\section{From answering to working code}
\label{sec:action}

\begin{figure}[t]
\begin{center}
\includegraphics[width=0.72\linewidth]{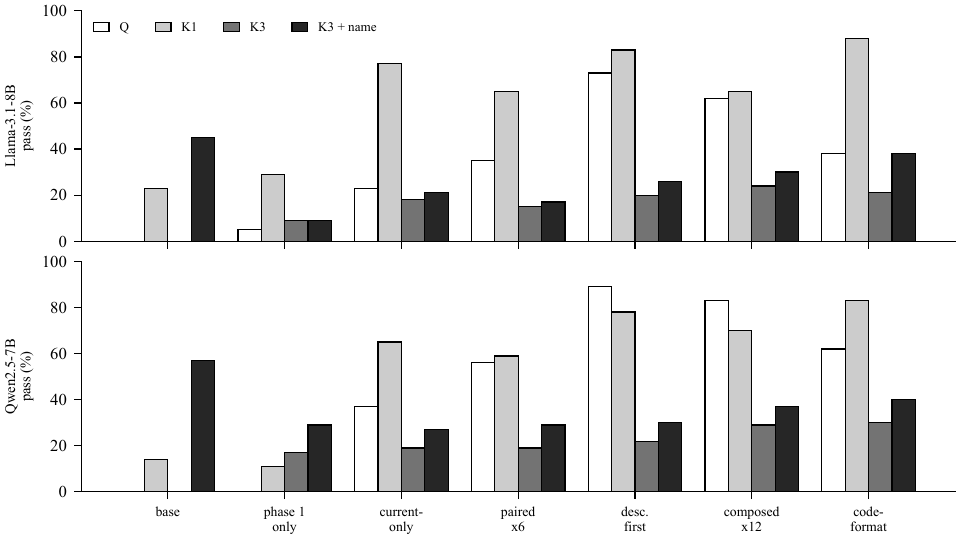}
\end{center}
\caption{The knowledge-to-action ladder on the code items (Llama 22, Qwen 21; trained arms three seeds). Q: the operation probe. K1: the new call ranked first among five valid candidate calls by log-probability at the code stub. K3: the new call written at the stub. K3 + name: the same stub with the correct identifier supplied in the prompt. Base: one greedy decode. Values from the audited ladder readout.}
\label{fig:k2a}
\end{figure}

\begin{table}[t]
\caption{Recognising is not writing, on the code items (Llama 22, Qwen 21; trained arms three seeds). Ranges span the trained conditions of both families. The executable tasks are 60 tasks for 20 facts. Details in Appendix~\ref{sec:action}.}
\label{tab:stall}
\begin{center}
\footnotesize
\setlength{\tabcolsep}{4pt}
\begin{tabular}{lll}
\toprule
Measure & Llama-3.1-8B & Qwen2.5-7B \\
\midrule
Description-first learner: operation probe answered & 73\% & 89\% \\
\quad new call ranked first at the stub & 83\% & 78\% \\
\quad new call written at the stub & 20\% & 22\% \\
Trained conditions: ranked first / written & \multicolumn{2}{l}{59 to 88\% / 15 to 30\%} \\
Supplied identifier written at the stub: untrained base & 45\% & 57\% \\
\quad phase-1 learner, before any correction & 9\% & 29\% \\
\quad trained conditions & \multicolumn{2}{l}{17 to 40\%} \\
Executable tasks passed, base given the API name & 3.3\% & 21.7\% \\
\bottomrule
\end{tabular}
\end{center}
\end{table}

The last rungs of the ladder ask for the correction in code.

\paragraph{Recognised, not written.}
On the code items, the description-first learner answered the operation probe on 73\% (Llama) and 89\% (Qwen) and ranked the new call first among five valid candidates on 83\% and 78\%, but wrote it at the stub on only 20\% and 22\% (Figure~\ref{fig:k2a}); the twelve-row composed learner ranked it first on 65 and 70\% and wrote it on 24 and 29\%.
The ranges across trained conditions and the supplied-identifier rates are given in Section~\ref{sec:stall} and Table~\ref{tab:stall}.
In place of the call, 27 to 58\% of Llama's continuations and 18 to 38\% of Qwen's are a trained answer string, such as \texttt{DatetimeIndex.day\_of\_week} after \texttt{idx.} (post hoc and descriptive; on Llama one string, \texttt{ainvoke}, dominates), and current-only replay does it too (58\% on Llama, the highest of any condition).
Removing the system prompt or adding a one-shot code example did not remove this (the answer-string share went from 41.2 to 39.4\% on Llama), which suggests that it comes from the adapters rather than from the prompt.
No replay condition, including the composed conditions, wrote the new call on more than about 30\% of items against a pre-registered threshold of 50\%, and replay rows written as a comment followed by a call reached 21\% and 30\%.

\begin{figure}[t]
\begin{center}
\includegraphics[width=0.62\linewidth]{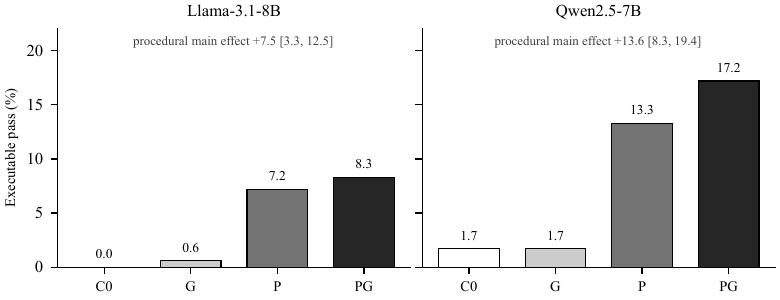}
\end{center}
\caption{Executable use of the corrected API, three seeds: C0 correction replay only, G plus generic code rows, P plus procedural rows, PG both. Pass requires the hidden tests to pass, the new API to be called and the old API not to be called. Main effects with 95\% bootstrap intervals over the 60 tasks, seeds travelling with each task. Values from the audited readout.}
\label{fig:proc}
\end{figure}

\paragraph{Procedural rows move working code.}

The executable tasks and the 2$\times$2 design are described in Sections~\ref{sec:stall} and~\ref{sec:moves}.
Procedural rows raised executable pass by +7.5pp \ci{+3.3}{+12.5} on Llama and +13.6pp \ci{+8.3}{+19.4} on Qwen; generic code rows had no detected effect (+0.8 and +1.9pp), and the two did not interact detectably (Figure~\ref{fig:proc}).
Pass counts are small (13 of 180 Llama procedural programs, 9 of them on three pydantic facts); leaving out one fact at a time, a check made after the data, gives +5.9 to +7.9 points on Llama and +11.4 to +14.3 on Qwen.
On Llama the procedural arm kept the old-name and operation probes within the pre-stated 5-point guard; on Qwen no change was detected but the interval exceeded the margin, and procedural plus generic rows cost Qwen 10.8 points of the old-name probe.
Absolute levels stay low (Section~\ref{sec:moves}), so most programs that call the new API still fail their tests.
Under the fence-based extraction of record, generic code rows restored fenced output on the unaffected control tasks; with unfenced extraction, a sensitivity check chosen after the data, they had no detected effect there, and the Llama adapter without code rows still wrote parseable Python that passed 61.7\% of MBPP tasks (base 70.0\%).
Without procedural rows, the correction had no measured connection to the ability to program, which was impaired but retained.

\paragraph{More of the same correction.}
Scaling the trained correction update, relative to the phase-1 adapter, by 1.5 instead of 1 produced no detected gain on either probe or on code adoption in either family and lowered retention by 2 to 8 points; it did move sibling answers, lowered reversal on Qwen, and moved the code-slot answer-string rate.
At this one extrapolation point the correction is at or past its useful strength for these measures, although the old-name probe had little headroom in the composed and paired arms.
Group ablations show that it needs several parts of the network at once; on Qwen, with layer halves set by an amendment written after the data, the late-layer MLP update alone recovers most of it, and on Llama, in the description-first arm only, removing the early-layer attention update lowered operation access by 13.9 points while sparing old-name access (+12.5pp \ci{+6.2}{+19.4} as a difference of the two effects, a contrast chosen after the data and the one of sixteen that survives a Bonferroni correction; provisional).
We read these as handles for layer-level work, not as a mechanism.

\paragraph{Can a model learn to assimilate?}
If varied correction forms taught on one set of facts made a canonical correction on new facts reach the operation question, the model would have learned something about learning corrections.
Qwen met the pre-registered transfer rule, +12.7pp \ci{+3.2}{+25.4} on target operation questions, and Llama did not (+1.5pp \ci{-7.6}{+10.6}).
The Qwen reading is fragile and we do not claim it, since it falls to +11.1pp \ci{0.0}{+25.9} when three duplicated prompts are counted once, and to +8.3 without one item whose rename follows the template of a curriculum fact.
It is a candidate for replication on fresh, de-duplicated facts.

\subsection{A retrieved note beside the weights}
\label{sec:hybrid}

The trained models answer the operation question but rarely write the new call in a program.
We asked whether a note retrieved at inference time closes that gap where the weights do not (pre-registered addendum, executable tasks, fact-clustered bootstrap, three seeds).
The store holds the 1,078 lines of the composed training corpus, one knowledge object per line; for each task the three nearest notes to the task text are appended, with no oracle.
A note names the task's new identifier on 72\% of Qwen tasks and 73\% of Llama tasks.
Each model is scored on the executable affected-API tasks (57 on Qwen, 60 on Llama; hidden tests in the pinned new-version environment, new API used and old not), with the weights alone, the retrieved note, a note retrieved for a different fact, and the model's own answer as a hint; decoding is batched greedy.

On Qwen the note increases executable use where the model still writes programs.
The untrained base goes from 0\% to 17.9\% (+17.9pp \ci{+8.8}{+28.6}) and the phase-1 learner, which never saw the correction, from 0\% to 9.5\% (+9.5pp \ci{+1.8}{+19.6}; +8.3pp \ci{+0.6}{+18.4} against the wrong note).
On the two correction-trained arms the note is read but the programs still fail: it raises use of the new identifier by 17 to 29 points (post hoc), while executable pass moves from 3.0\% to 5.4\% and from 1.2\% to 5.4\%, neither separable from zero at this floor, against 81 to 88\% on the operation question.
The trained arms with the note score 12.5 points below the base with the note (\ci{-21.6}{-4.8} and \ci{-22.2}{-3.6}).
The loss is in writing a working program around the call, not in retrieving the fact: every adapter, the correction-free phase-1 learner included, falls from 52.5\% to 7 to 9\% on unaffected coding tasks, and the trained arms add a cross-fact intrusion (a new identifier imported as a module); programs that adopt the new call pass 12 to 13\% of the time against 29 to 31\% on the base.
The model's own answer as a hint gave +7.7pp \ci{0.0}{+15.8} and +6.0pp \ci{+0.6}{+11.9}; the second depends on one task whose exclusion is itself a batched-decode artefact, and we do not claim it.
On Llama every adapter, phase-1 included, answers code prompts with an identifier or import line rather than a program, so the executable test is at a floor for all of them; only the base shows a store effect on the pre-stated measure (+6.7pp \ci{0}{+15}), while the note raises its use of the new identifier from 3\% to 70\%.
A retrieved correction reaches executable code when the model's program-writing is intact, and on this instrument the weights did not add to it; whether the note adds to trained weights on a learner that keeps its program-writing is not yet measured.

\subsection{The trained model as reader, the intact base as writer}
\label{sec:crossover}

If the correction sits in the weights but the fine-tuned model cannot write programs around it, the two jobs can be split (pre-registered, executable tasks, three seeds).
The correction-trained adapter only answers the operation question; its answer is handed as an identifier hint to the intact base, which writes the program with the adapter switched off.
On Qwen the trained readers answer 79 to 90\% of the questions, and the base writing from their answers passes 23.4\% and 22.2\% of the tasks (description-first and composed arms), against 0\% with no hint, with the base's own answer, or with another fact's answer, and 28.1\% with the correct identifier supplied (+23.4pp \ci{+10.5}{+36.8} against the base's own answer).
The reader's hint is the oracle hint verbatim on 81 to 88\% of rows, so this cell is the oracle filtered by what the adapter knows: the correction is in the trained weights in a form an intact writer can use.
The same adapter writing its own program from its own answer passes 10.5\% and 6.4\%; part of that gap is a format collapse on one seed, and without it the base still writes better programs from the same identifier (+12.3pp \ci{+0.9}{+24.6}).
An equal-token plan written by the base itself does not help (1.8\%), and questions the adapter writes for itself fail (1 to 2\%) because it reuses a few generic questions across tasks.
On Llama the intact base passes 3.3\% even with the correct identifier, so the crossover is not testable there.

A retrieved note does not combine with procedural training on this instrument.
With a store that also holds the procedural examples, the note helps models that lack the procedure (Qwen base 0\% to 19.3\%) but lowers the procedurally trained arms (Qwen 14.0\% to 8.8\%, with a wrong fact's note scoring the same; Llama $-4.4$pp \ci{-8.3}{-1.1}, which becomes $-3.3$pp \ci{-10.0}{+5.0} when unfenced code is also accepted, a post-hoc check), because the retrieved example programs displace the model's own; the same examples win retrieval on unrelated tasks and break them (unaffected tasks $-33$pp on Qwen, $-26$pp on Llama under the unfenced check).

\subsection{Can the model learn to ask?}
\label{sec:selfquery}

The adapter's own questions failed as a route into the intact writer, so we trained the asking itself (pre-registered, Qwen, three seeds).
On ten facts, one arm saw each procedural example as task, dependency, question, answer, then program; token-matched arms saw the program alone, the program behind a generic plan, or no procedural rows.
Ten held-out facts were taught only as facts.
On held-out tasks no arm transferred: with the trained model as reader for the intact base the self-query arm passed 4.4\%, against 3.3\% direct, 2.2\% planned and 8.9\% with no procedural rows (oracle 23.3\%), and in a single model it passed 2.2 to 3.3\% like the others.
The self-query model kept the form of the habit (a question and an answer on 89 of 90 held-out tasks) but not its content: its dependency line never named the held-out fact's own dependency and on 69 of 90 tasks it answered with an identifier from the facts it was trained on.
On the trained facts the same reader named the identifier on 36\% of tasks and let the intact base pass 14.4\% (oracle 30.0\%).
Ten trained dependencies teach the model to re-ask those ten.
Adding 240 distinct dependencies, in fictional libraries generated from templates and disclosed as such, did not change this (second pre-registered run, Qwen, three seeds): the self-query reader copied a real trained dependency verbatim on 62 of 90 held-out tasks, named the held-out dependency on 1 of 90 once such copies are excluded, and let the intact base pass 1.1\% of held-out tasks against 16.7\% for the arm with no procedural rows (oracle 23.3\%).
A third run placed the 240 added dependencies inside the three target libraries, where they compete with the trained ones (fictional identifiers, gate-checked against the pinned libraries; a wider scan later found four that are real public names, none used by any trained output).
The habit still collapsed onto the ten real trained dependencies (51\% verbatim copies; none of the added ones was ever asked), at most 3 of 90 held-out lines named the right dependency against 1 of 90 before, and the self-query reader again trailed the arm trained on facts alone (intact base 2.2\% against 15.6\%, oracle 23.3\%).
A decode-only probe of the same adapters shows the habit is not a pure lookup: on 57 template tasks it had never seen, the self-query reader wrote the right dependency and identifier on every task and seed (exact lower bound 82\%), and never copied a trained description.
Those tasks, however, state their dependency in their own words (every dependency word and the identifier are recoverable from the task text), whereas the real held-out tasks describe the need differently (about a third of the dependency words, identifier recoverable for none).
A decode-only paraphrase ladder then reworded the same template tasks step by step, with two independent synonym banks.
Once the operation word was replaced (a third of the dependency's words left, as in the real tasks), the self-query reader produced no correct dependency or identifier on any of 1,368 task-seeds, trained or unseen, and wrote the paraphrase words into its question instead (95 to 99\%; the direct and planning arms did the same in their code).
The mapping itself is not lost: asked directly, the trained adapters pick the right canonical word for a paraphrase as often as the base (80\% against 81\%), and with the candidate words listed in the prompt the self-query reader recovers the reworded operation in about a fifth of cases (11\% excluding one synonym family) but almost never the reworded object (4\%), so the fully reworded case stays at 1.5\%.
Rewording only the object, with the operation left in canonical form, gives the same picture (object right in 2\% of rows, 6 of 342): the reader copies the object paraphrase verbatim into its dependency line in 91 to 99\% of rows and builds the identifier from the copy (``text units'' becomes \texttt{split\_text\_units}), even for pairs every adapter maps correctly when asked directly.
A further decode-only probe asked whether the fit between a paraphrase and its template slot governs recovery, by setting a one-word against a clausal paraphrase of the operation and a noun-phrase against a clausal paraphrase of the object, and reversed the order of the listed candidates.
None of its pre-stated readings held, but the operation contrast did not test what it was meant to: four of the twelve one-word operation paraphrases were in fact several words, covering eight of nineteen operation-object pairs.
On the eleven pairs where the paraphrase was one word, the clausal form recovered the operation more often (22\% against 9\%; post hoc and uncorrected, not a finding); the object stayed near 2\% in either form, and reversing the candidate list left no first-listed default (picks of the first-listed object 1.5\% and 1.2\%), though at that floor only a rise to about 15\% could have been seen.
A pre-registered follow-up built the one-word arm as intended, with two independent one-word banks covering all twelve operations: the clausal paraphrase recovered the operation more often than a one-word paraphrase (14.0\% against 5.3\% and 0.6\%; $+13.5$ \ci{+5.9}{+22.2} against the bank that shares no rows with the probe that suggested the hypothesis, $+7.0$ \ci{+1.8}{+14.0} with the strongest seed dropped), with most of the effect in three operations and none in five.
Wrapping the same one word in a clause (``apply a \ldots{} step to'') did not help (\ci{-0.6}{+4.4}), but the model still copied the embedded word into its dependency line, so the arm does not separate the two live accounts: a clause gives the trained copy-the-verb habit nothing to copy, or a clause carries more cue content.
A third pre-registered probe addressed each account.
Removing the cue from each clause while keeping its head (``put in order'' against ``put in order by score'') lowered recovery, $+4.7$ \ci{+1.8}{+8.2} for the full clause, at the same rate of escaping the copy and of naming some operation, so the cue raises the rate of naming the right one; cue content contributes, for this one bank of clauses.
The shortened clauses still beat the one-word paraphrases ($+6.4$ \ci{+2.1}{+11.7}), mostly because the model copied them less, but this rests on one seed and three operations and several shortened clauses keep a word of the one-word banks.
A frame meant to make the single word uncopyable (``do a \ldots-style pass over'') did not stop the model from copying it, so whether the missing copy target matters with the word held fixed remains untested.
The habit reads its dependency off the task's words and does not map a reworded need onto one it knows; this predicts the failure on the real held-out tasks, though there the model falls back on trained questions rather than echoing, and across all three runs training on procedure made the model a worse reader of its own knowledge than training on facts alone.

\subsection{Patching the answer into the call site}
\label{sec:patching}

If the trained model answers the operation question but does not write the call, is the missing piece the fact or the act of retrieving it at the call site?
We copied the residual state at the last token of the operation question into the last token of the code prefix, one layer at a time, and read the greedy continuation (pre-registered, three seeds, both families, the description-first and composed arms).
The log-probability path of this design failed its sham control (a tokenizer boundary shifted the patch site by one token); the continuation path reproduced the unpatched output exactly under the sham patch, and only that path is reported.
From layer 22 of 28 on Qwen and 24 of 32 on Llama the patch simply transports the donor's next token, whichever fact it came from.
Below that, patching the item's own answer state, another fact's answer state, or the mean answer state over all facts has the same effect: the rate at which the description-first arm writes the new call rises from 22\% to about 60\% on Qwen and from 20\% to 39 to 44\% on Llama (item's own minus mean \ci{-6.3}{+3.2} and \ci{-6.1}{+6.1} at layer 8), the patched continuations are identical on 79 to 98\% of items, and the first token is the model's own answer to its own question.
The donor supplies a mode, answering, and the new identifier comes from the model's own context.
Fact-specific effects appear only in the layers where next-token transport begins, hold on at most one of three seeds, and are not a finding. On the composed arm the mode effect is weaker: one layer on one Qwen seed in three, none on Llama.
Used as a method, the same mode did not help.
We added the mean answer state over ten training facts to the residual stream at a middle layer during generation, with the layer and strength chosen on training-fact tasks and frozen before test, and scored held-out executable migration tasks and HumanEval (pre-registered, three seeds, both families; the base, composed and procedural arms).
Steering raised migration pass in no cell of either family: on Llama by 1.1 points at most, while HumanEval fell (procedural arm $-5.8$ \ci{-10.8}{-1.2}); on Qwen, where no strength beat no steering on the training facts and the pre-stated fallback was used, the procedural arm fell from 11.1\% to 1.1\% ($-10.0$ \ci{-20.0}{-2.2}) and HumanEval by 15 to 20 points.
One norm-matched random direction cost less HumanEval than the answer-state direction in every trained cell, but itself cost Qwen about 10 points; the vector was read at a token the chat template makes the same for every fact, so the mean and single-fact vectors gave byte-identical outputs on most items and their comparison carries no information.
The transplant worked at a single position; whether steering only there would reproduce it is untested.

\subsection{Executable migration of unfamiliar programs}
\label{sec:migration}

We asked the trained models to repair unfamiliar programs written against the old API of a changed library (langchain, polars, pydantic; 20 facts, three programs each), without retrieval and without the new API being named, and scored each repair by hidden tests in a pinned environment of the new version, counting a pass only when the tests pass, the new API is used and the old one is not (pre-registered, three seeds, both families).
The procedural arm was compared with exposure-matched replay of the same corrections, with the corrections rendered as code, and with a format-only control, and retained HumanEval performance was measured beside it.
The procedural arm passed more repairs than exposure-matched replay in both families, +6.1pp \ci{+2.8}{+10.0} on Llama (12 against 1 of 180 repairs) and +11.1pp \ci{+3.3}{+20.6} on Qwen (22 against 2), and more than the code-rendered corrections (+4.4pp \ci{+1.1}{+8.3} and +11.7pp \ci{+3.9}{+21.1}); the effect holds when the eight facts whose reference code overlaps the procedural training programs are dropped.
Absolute rates are low, 6.7\% and 12.2\%, against 18.3\% and 31.7\% for the base model given the new API's name.
The pre-registered guard was not met in either family: on Qwen the procedural arm answered the old-name probe 5.4 points below replay \ci{-10.8}{-0.8}, and on Llama the intervals for that probe and for HumanEval retention reached below the 5-point margin.
The result concerns writing working code against the new API; replay's failures often state the correct mapping in prose, and the procedural arm is the only one trained on complete fenced programs, a format this design does not control, so format is not ruled out.
No arm kept the old version's behaviour within the pre-registered margin of the base model; on Llama most of that loss is already present after the shared first training stage.
Only on Qwen did the procedural arm choose the API according to the installed version (+6.4pp \ci{+2.9}{+10.5} over the control on paired old- and new-version programs).

\subsection{Preserving code during the first fine-tune}
\label{sec:preserve}

Since on Llama most of the loss of old-version code is already present after the first fine-tune on the old facts (Section~\ref{sec:migration}), we compared three versions of it on Qwen and on Llama, each followed by the identical procedural correction (pre-registered, three seeds per family): the short-answer training used throughout, the same facts as prose paragraphs, and short-answer training plus a penalty on the divergence from the frozen base model's predictions on unrelated standard-library code.
Each arm was stopped at the first checkpoint that recalled the old facts to within 3 points of short-answer training.
On Qwen, the divergence penalty kept the adapter close to the base on held-out library code (mean divergence 0.015 to 0.041 against 0.20 to 0.24; on Llama 0.010 to 0.022 against 0.46 to 0.52), and after the first stage it wrote old-version code that passes its tests 8.2 points more often than short-answer training (+8.2pp \ci{+1.8}{+14.6}; 41, 43 and 40 against 36, 39 and 35 of 57 programs per seed), a marginal result that meets the pre-registered corrected bootstrap bound but not an exact test.
Most of it comes from stopping earlier: the selected penalty checkpoints were shorter on two seeds, and short-answer training stopped at 400 iterations recovers 5.3 of the 8.2 points while recalling fewer facts, leaving the penalty +2.9pp \ci{-1.2}{+7.0} (a control added after the data).
On Qwen, short-answer training costs little of this ability in the first place ($-2.3$pp \ci{-12.9}{+8.2} against the base model).
After the procedural correction the difference is gone: the penalty arm repairs no more unfamiliar programs than short-answer training ($-3.3$pp \ci{-10.0}{+3.3}) and fails the pre-registered non-inferiority guard on the old-name and the operation probes.
Prose training recalled the facts less well on two of three seeds despite seeing about twice the text, and preserved nothing measurable.
On Llama, where the first fine-tune does cost this ability (short-answer training drops old-version code passing its tests from 52.6\% for the base model to 9.9\%), both alternatives prevented most of the loss: the divergence penalty wrote passing old-version code 48.5 points more often than short-answer training (+48.5pp \ci{+39.2}{+57.3}; 31, 35 and 34 against 2, 13 and 2 of 57 programs per seed; 18 of 19 facts favour it and none favour short-answer training, a count made after the data) and prose training 40.9 points more often (+40.9pp \ci{+32.2}{+48.5}), both leaving the model at the base model's level.
Training length does not appear to explain the Llama result (descriptive; no length-matched short-answer control was run on Llama): on the seed where the two arms trained equally long the penalty still gained 22 programs, and on the seed where it trained three and a half times longer it gained 32.
The penalty reached short-answer training's fact level on two of three Llama seeds (3.7 points short on the third), whereas prose fell 8 to 11 points short on all three.
What short-answer training loses on Llama is mostly the habit of writing a complete program: its failing answers are largely fragments that do not import or define what they use, and the two alternatives keep complete-program output at the base model's level.
Both alternatives also kept more general coding ability after the first stage (+7.5pp \ci{+2.1}{+13.3} and +9.2pp \ci{+2.5}{+16.3} on HumanEval problems).
The divergence penalty's gain in passing old-version code after the first stage therefore holds across both model families under the pre-registered corrected bootstrap (Holm-adjusted lower bounds +0.6 on Qwen and +36.8 on Llama), although on Qwen the exact test misses the Holm threshold and the 400-iteration short-answer control, added after the data, explains 5.3 of its 8.2 points.
After the procedural correction the Llama arms converge as the Qwen arms did: old-version code passes equally often with and without the penalty (27.5\% each), neither alternative repairs significantly more unfamiliar programs (penalty +0.6pp \ci{-3.3}{+4.4}, prose +5.0pp \ci{-0.6}{+11.1}), and neither meets the pre-registered non-inferiority guard (the penalty misses it on the operation probe, prose on the old-name and operation probes). The penalty arm also kept 2.3 points fewer of the unchanged facts than short-answer training after the correction ($-2.3$pp \ci{-4.6}{-0.0}), a loss inside the pre-registered 5-point margin. Handing each learner's answer after the correction to the intact base model as an identifier hint did not separate the three arms in either family (descriptive): on Qwen the base passed 23.4\%, 22.8\% and 21.6\% of task-seed rows with the answers of short-answer, prose and penalty training, against 28.1\% with the correct identifier and 0\% with none; on Llama it passed 1.7\% to 2.2\%, against 3.3\% with the correct identifier, a floor at which the comparison is not informative.

\subsection{Combining the levers (Llama, with the Qwen result)}
\label{sec:combine}

Because the penalty's gain did not survive the procedural correction when the penalty was applied only in the first fine-tune, we asked on Llama whether the levers combine when each is given a form that can survive the correction (pre-registered, three seeds; everything in this subsection is Llama-only except its last sentence).
Four new correction arms were trained from the banked first-stage adapters and compared with the banked procedural arm (procedural rows after short-answer training) and the banked penalty arm (procedural rows after the penalised first stage): the penalty kept on during the procedural correction (weight 1.0, as in the first stage), procedural rows plus short clauses that state what each new API does, procedural rows plus the same number of name-only correction lines at matched tokens, and the full combination of all three.
The full combination repaired 26 of 180 unfamiliar programs against 12 for the procedural arm, 14.4\% against 6.7\%, +7.8pp \ci{+2.2}{+14.4} (Holm-adjusted lower bound +1.7, positive on all three seeds), and it met every pre-registered guard (old-name and no-cue probes, retention of unchanged facts, HumanEval).
Keeping the penalty on during the correction kept more old-version code than applying it in the first fine-tune only, 40.9\% against 27.5\%, +13.4pp \ci{+7.6}{+19.9} (Holm-adjusted lower bound +6.4), but that arm did not meet its guard: the intervals for the old-name and no-cue probes reach $-5.6$ and $-8.3$ points against a 5-point margin. On the point estimate this recovers about half of the 25.1 points of old-version code the correction otherwise erases (base model 52.6\%), and its interval against the base model reaches zero (\ci{-22.2}{0.0}).
Clauses that state what the new API does repaired more programs than name-only lines at matched exposure and tokens, +3.9pp \ci{+0.6}{+7.2} (one-sided $p = 0.013$ against a Holm threshold of 0.025); the lower bound sits one task on one seed (1/180) above zero.
Repairs out of 180 were 12 (procedural arm), 13 (penalty in the first stage only), 20 (penalty kept on), 14 (name-only lines), 21 (clauses) and 26 (all three).
In the pre-registered two-by-two over the penalty and the clauses, the clauses had a main effect on repairs (+4.2pp \ci{+0.6}{+8.1}, again one task-seed above zero), the penalty's effect on repairs was not resolved (+3.6pp \ci{-1.9}{+9.4}), and the interaction, $-1.7$pp \ci{-5.6}{+2.8}, cannot separate additivity from an overlap as large as either lever; the full combination's +7.8 is below the +9.4 the two single levers sum to.
Keeping the penalty on held the divergence from the base model on held-out library code at 0.025 to 0.028, against 0.34 to 0.38 for the two new arms without it (clauses and name-only lines; not measured for the banked comparators), the quantity the penalty directly optimises.
On Qwen2.5-7B the combination was not separated from procedural rows on migration (+0.6pp \ci{-6.7}{+7.2}); clauses were not separated from name-only lines (+2.8pp \ci{-0.6}{+6.7}); keeping the penalty on again kept more old-version code (+15.8pp \ci{+8.2}{+23.4}, carried mostly by one seed), with its guard not met (old-name probe $-10.1$ \ci{-16.3}{-3.9}).

\subsection{Retrieval versus weights: the correction as a note in the prompt}
\label{sec:retrw}

We asked how the learned correction compares with simply giving the model the correction in its prompt (pre-registered, three seeds, both families, same executable tasks and ladder). The note is one line stating the correction, built from the gold correction rather than retrieved, so it is an oracle note; the retrieved-note results of Section~\ref{sec:hybrid} used top-3 retrieval on write-from-description tasks and are a different setting. Notes were decoded for the base model, the first-stage model (p1) and the procedural arm, and for GPT-6.1 Sol (API model \texttt{gpt-6.1-sol}, pinned to OpenAI, reasoning effort low) as a reference.
On use, the note beat the learned correction on Qwen: the first-stage model with the note repaired more unfamiliar programs than the procedural arm without it, +13.3pp \ci{+0.6}{+27.2} (per seed +15.0, +8.3 and +16.7; the lower bound is one task on one seed above zero, uncorrected within a descriptive family). On Llama the same pre-stated contrast is $-3.3$pp \ci{-8.9}{+1.7}, but Llama's first-stage model is a damaged reader that writes code fragments and cannot use the note (3.3\% with it), so this contrast says nothing about a ceiling. Given to the intact base model, the note beat the procedural arm on both families, +19.4pp \ci{+5.6}{+35.6} on Qwen and +18.3pp \ci{+5.0}{+32.2} on Llama (a comparison added after the data, with the base model a single cell); against the Llama combined arm of Section~\ref{sec:combine} the same note is +10.6pp \ci{-3.3}{+25.0}, not separable.
The note added to the procedural arm (+25.0pp \ci{+13.9}{+37.8} on Qwen, +16.1pp \ci{+6.7}{+26.1} on Llama), but the procedural weights added nothing measurable beyond what the untrained base model gets from the same note: +5.6pp \ci{-4.4}{+14.4} on Qwen and $-2.2$pp \ci{-11.7}{+7.2} on Llama (added after the data).
The note was also applied where it is wrong. On old-version programs, where the old API is correct, the note lowered passing old-version code for the base model by 50.9 and 47.4 points and for the procedural arm by 37.4 and 24.6 points, and the three local models given the note (base, first-stage and procedural) wrote the new API in 43 to 95\% of those programs (Llama's first-stage figure on mostly unfenced fragments). The procedural arm without a note did so in 0.6\% (Qwen) and 2.9\% (Llama) of old-version programs while writing it in 31.1\% and 32.8\% of new-version repairs, whereas the base model with the note wrote it in 92 to 95\% of both, and GPT-6.1 Sol with the note in 9\% of old-version programs. A one-line note gives the model the change but not its scope; the weights route, on this evidence, carries the scope and not yet the use.
GPT-6.1 Sol passed 80\% of the repairs without the note and 90\% with it, so on these changes it is not an unaware reader.

\section{Many nights: consolidation as a continual process}
\label{sec:nights}

\begin{figure}[t]
\begin{center}
\includegraphics[width=\linewidth]{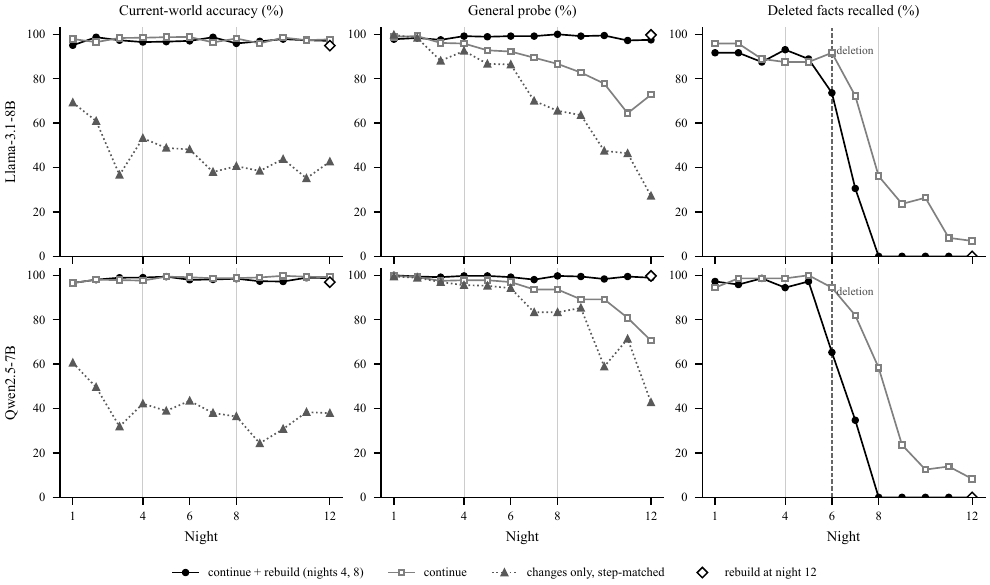}
\end{center}
\caption{Twelve nights of consolidation (second study, three seeds pooled). Continue: yesterday's adapter trained on tonight's changes and a replay of the current store with pairing rows for changed facts. Continue + rebuild: the same, with a from-scratch rebuild on the current store on nights 4 and 8 (grey lines). Changes only: tonight's changes repeated to the same number of steps as continue. The diamond is a from-scratch rebuild on the night-12 store. Left: accuracy on arrived, non-deleted facts the base does not already know, at their current value. Middle: the general probe, untouched by any replay row. Right: unconditional recall of the 24 fictitious facts deleted on night 6 (the changes-only adapter never held them and is omitted).}
\label{fig:nights}
\end{figure}

Everything so far was measured after one consolidation.
A memory that keeps a model current trains it again every night, and a correction is only useful if it becomes a lasting part of the adapter while new changes keep arriving (no fact here was revised a second time).
We therefore ran the loop of Figure~\ref{fig:schematic} for twelve nights, on the second dataset, with both families and three seeds (Figure~\ref{fig:nights}).
Night 0 trains a fresh adapter on the 131 persistent facts and on the 56 changed facts at their old values.
Each following night adds five novel facts and four or five of the 56 changes, dealt in one seeded order that every seed and model shares, and the adapter continues from the previous night's weights with a fresh optimizer state.
After every night the adapter answers all items and a general probe of 120 questions (capitals, element symbols, two-digit arithmetic and book authors) that no replay row touches, scored on those the untrained base answers correctly.
Two pre-registered studies used this procedure.
The second added 48 fictitious facts with random values, of which 24 were stored and then deleted on night 6, while the other 24 were never stored and measure how often the adapter guesses such a value.
Both studies are internal laboratory results on 4-bit LoRA adapters, audited from per-item files like the rest of the paper, and every contrast below is an item-clustered bootstrap over three seeds.

\paragraph{Replay is necessary.}
In the first study, an adapter that continued with a replay of the current store kept 93.5\% \ci{91.1}{95.7} (Llama) and 90.5\% \ci{86.0}{94.4} (Qwen) of the facts it had learned on arrival, by night 12, and one trained only on each night's changes kept 42.1\% and 41.1\%; on the facts both arms had learned, the difference was +50.4pp \ci{+44.0}{+56.8} and +45.3pp \ci{+36.4}{+54.1}, on all three seeds.
That comparison gave replay about seven times the training steps, and the changes-only adapter drifted towards default answers such as \texttt{None}.
The second study repeated each night's changes until they matched the replay adapter's steps night by night.
The step-matched adapter kept 40.9\% \ci{35.7}{46.1} and 34.4\% \ci{27.9}{41.1} of what it had learned, against 98.0\% and 99.1\% with replay, differences of +57.4pp \ci{+52.3}{+62.5} and +64.4pp \ci{+57.7}{+70.9} on all three seeds.
At equal steps, replaying the store outperforms repeating the night's changes; the comparison says nothing about replay against other kinds of data.

\paragraph{Pairing rows keep working across nights.}
With the pairing rows of Section~\ref{sec:results} rendered for every changed fact on its update night and replayed afterwards, rename correctness on the update night rose over current-only replay by +71.7pp \ci{+63.0}{+79.7} on Llama and +76.8pp \ci{+68.1}{+84.1} on Qwen, while retention of persistent facts stayed inside the $-5$pp margin ($-1.9$ and +1.5pp) and at night 12 no answer gave an old value (0 of 168 and 0 of 156; up to 3.3\% on earlier nights).
On Llama the paired adapter answered fewer novel facts and value flips than current-only replay at night 12 (92.8 against 97.2\% and 90.0 against 100\%).
Rename correctness is scored with the question that names the old symbol, so the limits of Sections~\ref{sec:reach} to~\ref{sec:action} apply to it unchanged.
Acquisition of each night's new facts showed no decline beyond the pre-registered margin (current-only replay; on Qwen at ceiling).

\paragraph{Continued adapters drift, and rebuilds do not.}
Repeated consolidation affected performance on the general probe.
With continued current-only replay, the adapter lost 19.2\% (Llama) and 25.3\% (Qwen) of the probe by night 12, about 1.7 to 1.8 points per night ($-1.67$ \ci{-2.13}{-1.24} and $-1.80$ \ci{-2.28}{-1.36}), while a from-scratch rebuild on the same store lost 0.0\% and 0.3\%.
The loss occurs mostly on book-author questions and, on Qwen, also on arithmetic; on Llama, part of it is a format change (``George'' for George Orwell) rather than a lost fact.
The pre-registered verdict, for current-only replay compared at natural compute, was therefore a hybrid that continues every night and rebuilds from scratch at intervals.
The second study ran that hybrid with pairing rows and rebuilds on nights 4 and 8, and measured it at night 12, four continued nights after its last rebuild and so at the worst point of its cycle.
It kept 97.3\% \ci{96.0}{98.4} and 98.7\% \ci{97.4}{99.8} of what it had learned, answered 97.8\% and 100\% of renames on their update night, and stayed non-inferior to the continued adapter on current-world accuracy within the $-5$pp margin ($-0.7$ \ci{-2.3}{+0.9} and $-0.4$ \ci{-1.9}{+1.0}).
On the general probe it scored 97.5\% and 98.9\% against 72.8\% and 70.6\% without rebuilds, +24.7pp \ci{+18.3}{+31.1} and +28.3pp \ci{+22.8}{+34.2}.
Against a from-scratch rebuild on the night-12 store it was 2.2 points lower on Llama \ci{-4.7}{-0.3}, a gap about the size of the difference two identical configurations showed on night 3 (+1.4 \ci{-0.6}{+3.3}), and 0.8 points lower on Qwen \ci{-2.2}{0.0}.
The hybrid cost about 1.28 times the training steps of continuing alone.

\paragraph{Deletion fades, and within twelve nights only a rebuild removed it.}
The first study's deleted facts could be guessed (many had default or shared answers), so it could not show deletion.
The second study's fictitious facts cannot be guessed, and the adapters had learned them (100\% and 98.6\% after night 0).
After their deletion on night 6 the continued adapter's recall of them, among the facts it knew on night 5, fell from 93.7\% and 94.4\% on night 6 to 38.1\% and 58.3\% on night 8 and 4.8\% \ci{0.0}{10.2} (Llama, 3 of 63) and 8.3\% \ci{2.8}{13.9} (Qwen) on night 12.
The pre-registered rule for removal (an upper bound below 10 points) fails on both families, and Llama is inconclusive in both directions.
Asked to complete a sentence about a deleted fact, the night-12 adapter still produced its value for 8.3\% (Llama) and 2.8\% (Qwen) of fact and prefix pairs, an unconditional count without an interval that is nonzero on five of six seed cells.
A rebuild on the store without the facts answers none of them, as it must, while an adapter continued from the night-4 rebuild still recalled 76.6\% and 31.3\% (Llama) and 67.1\% and 34.3\% (Qwen) of them on nights 6 and 7.
A continued adapter was therefore not shown to remove a deleted fact within six nights (on Llama the reading is inconclusive in both directions), and the configuration that follows from these results rebuilds on the night of any deletion.

\paragraph{What the nights add.}
The correction of Sections~\ref{sec:results} and~\ref{sec:mechanism}, rehearsed as a pair, survives many rounds of consolidation, and the replay that keeps it also keeps everything else the store still holds.
Continued training erodes the model's untouched general knowledge, and a periodic rebuild from the store restores it for about 28\% more training steps; a continued adapter was not shown to let go of a deleted fact, which a rebuild on the night of the deletion does, at the cost of one more rebuild.
These results come from one draw of the stream (so night and item are confounded), at one replay dose, over twelve nights, with one rebuild cadence, and on short-answer code facts and fictitious deletion facts. The base answers the general probe perfectly, so drift is measurable only as loss.

\section{A third base, Qwen3.5-397B-A17B}
\label{sec:moe397b}

We ran the second dataset at three seeds on Qwen3.5-397B-A17B, a mixture-of-experts model with 397B total and 17B active parameters, run at 4 bits.
This experiment is Tier~2 under its pre-registration: the no-memory screen left 28 novel survivors against a pre-registered Tier~1 floor of 30, so it is underpowered by construction and the reading is direction-only.
The direction is established on this base, and the magnitude is not a claim of this experiment.
LoRA here adapts only the attention side, with the 512-expert bank frozen, so base family, parameter count and adapted surface change together and the experiment says nothing about scale.
It also carries seven pre-stated deviations from the 8B experiments (listed in the long record), among them the adapted surface, the trainer and an evaluation prompt with thinking disabled.

\begin{figure}[t]
\begin{center}
\includegraphics[width=\linewidth]{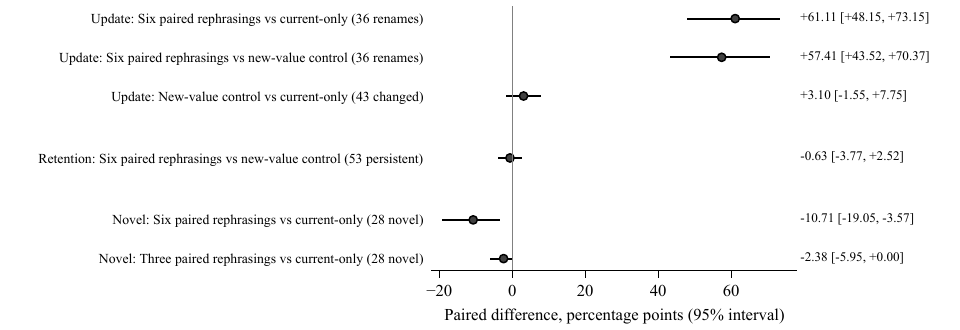}
\end{center}
\caption{Paired contrasts on Qwen3.5-397B-A17B (397B total, 17B active, 4 bits, LoRA on the attention side with the expert bank frozen), second dataset, three seeds: point estimates with 95\% paired-bootstrap intervals over items. The experiment is Tier~2 under its pre-registration and reads direction only; the magnitudes are not a claim. The update rows use the 36 renames (or 43 changed facts) that survived the no-memory screen. Retention failed the pre-registered $-5$pp margin at both doses (lower bounds $-7.55$ and $-11.95$pp), and the retention row shows that failure is not attributable to the pairing. The six-rephrasing novel deficit is attributable to the rephrasings, and the three-rephrasing deficit rests on two items and is not resolved. Base family, parameter count and adapted surface change together, so the figure says nothing about scale. Values from this section.}
\label{fig:moe397b}
\end{figure}

On the 36 of 46 renames that survived the screen, six paired rephrasings raised update-correctness on all three seeds (Figure~\ref{fig:moe397b}).
The measurement is +61.11pp \ci{+48.15}{+73.15} against current-only replay and +57.41pp \ci{+43.52}{+70.37} against the new-value control.
The control itself did not separate from current-only replay, at +3.10pp \ci{-1.55}{+7.75} on 43 changed facts, so on this base the gain is attributable to stating the old value beside the new.

Retention failed the margin on this base at both doses, with a lower bound of $-7.55$pp at six rephrasings and $-11.95$pp at three, on 53 persistent items.
The paired condition did not separate from the new-value control on retention, at $-0.63$pp \ci{-3.77}{+2.52}, so the retention failure is not attributable to the pairing.
Every leave-one-seed-out cut also fails the margin at both doses.
The two doses do not separate from each other on retention, at $-2.52$pp \ci{-6.92}{+1.26}, so the ordering of their bounds is not a result.
Novel acquisition fell for the six-rephrasing condition by $-10.71$pp \ci{-19.05}{-3.57} against both current-only replay and the new-value control, on 28 novel survivors of 60 at three seeds.
Seven of the 28 items are lost and none is won.
The control showed no deficit (every item's three-seed mean difference against current-only replay is exactly zero), so that loss is attributable to the paired rephrasings.
The three-rephrasing condition's deficit is two items and is not resolved, at $-2.38$pp \ci{-5.95}{+0.00}.
The pre-registered acquisition gate, an overlap test of per-seed Wilson bands described in Appendix~\ref{sec:acq}, still passed on every seed for every replay condition, which is why we report the paired contrast beside it.
Six against three rephrasings was a secondary, directional-only contrast that did not survive dropping seed 42 or the eleven pandas items.
In the banked corpora the three rephrasings are a subset of the six, and we draw no conclusion about the number of rephrasings.
Stale answers stayed near zero at six rephrasings: 3 of 129 item-seed rows, all on one of the 43 changed items (a boolean flip), with a Wilson upper bound of 6.6\%.

\section{The acquisition gate}
\label{sec:acq}

The pre-registered acquisition gate asks whether a condition's per-seed Wilson band on novel facts overlaps the no-replay condition's band; at these sample sizes, this is a weak test.
We therefore also report a paired contrast on the novel facts for every condition.
The six-rephrasing condition does not separate from current-only replay in any of the four smaller-base experiments (two with Llama and two with Qwen), with a largest deficit of $-1.7$pp \ci{-3.9}{+0.0}.
In two of them it answers every novel item on every seed.
The paired contrast found three deficits the gate missed.
Three rephrasings lost $-3.3$pp \ci{-5.9}{-0.6} in the first Qwen experiment and $-3.4$pp \ci{-6.8}{-0.8} in the second.
The staleness-worded condition in the first Llama experiment lost $-2.2$pp \ci{-4.4}{-0.5}, carried by one seed.
Each deficit rests on four or five distinct items, each lost on a single seed and never won back, and none survives an exact conditional paired test or a multiplicity correction.
In the second Llama experiment, the new-value control lost $-6.7$pp \ci{-10.0}{-3.3} of acquisition against current-only replay, over 12 distinct items, with an exact conditional $p$ of 0.0002.
A future experiment should pre-register the paired contrast in place of the band overlap.

\section{The probes and rules of Sections~\ref{sec:reach} to~\ref{sec:action}}
\label{app:probes}

\paragraph{Probe sets.}
Operation probes were written once per changed fact and frozen before any decode; a deterministic leak checker rejects any probe that names either symbol, either symbol's final component or the old name's word sequence, and negative controls show every leak class is reachable.
Eight of 56 probes were judged invalid by the raters, and items the untrained base answered were removed per family.
Reverse probes exist only for renames.
The two blind sets (53 and 55 valid probes) were written by agents that read only the fact list; the low-overlap set chose, per fact, the candidate with the lowest content-word overlap with that fact's sixteen context texts.
Code probes of the second version end at the choice point of the call; eleven pandas items left the code set because both raters judged the old names to be live aliases, and three more because one answer string dominated every arm.
An agent that saw neither the procedural rows nor their writer's output wrote three executable tasks per eligible fact (60 on 20 facts); the tasks were executed in environments pinned to the change's library versions with network access denied and deprecation warnings raised as errors.

\paragraph{Rules.}
For the same condition on the same items, the kill-test letter is A when the operation gain is at least half the old-name gain, with an interval above zero and above the new-value control, B when its interval includes zero, and C otherwise.
Full adoption requires the operation gain to be at least 0.8 of the old-name gain with an interval above zero, at least 10 points above the six paired rephrasings on the operation probe, and, as a guard, an old-name gain no more than 10 points below theirs.
The code threshold of 50\% was fixed from the base and current-only floors before any other arm was decoded.
Every addendum, its sha, and every deviation and post-data amendment are listed in the long record with the readout and audit report of each experiment.

\section{Related work}
\label{sec:related}
Rehearsal is standard in continual learning \citep{robins1995rehearsal,rolnick2019er,vandeven2020brain,buzzega2020der,caccia2022erace,sun2020lamol,huang2024ssr,ibrahim2024continual,hazard2025sure,shi2024survey}, and our question is narrower: what a versioned memory must put into rehearsal.
Replay with learning-rate re-warming and re-decaying matches full retraining in continued pretraining up to 10B \citep{ibrahim2024continual}, and the routers of mixture-of-experts models are robust to distribution shift under continual pretraining \citep{therien2025moecpt}.
Replay is therefore known to limit forgetting; we add replay generated from a versioned store and a direction-only reading at 397B.
Continual knowledge learning \citep{jang2022ckl} is the closest benchmark framing, whereas our items come from repositories, each with a paired old value and a screen that the base knew neither value.
Work on temporal drift \citep{lazaridou2021mindthegap,jang2022temporalwiki,dhingra2022timeaware,tang2024evowiki} and knowledge conflict \citep{xu2024conflicts} frames the failure as stale against wrong-current answers.
Fine-tuning new knowledge in is slow and can raise hallucination \citep{gekhman2024finetuning}; it loses to retrieval, and repeated paraphrased exposure helps \citep{ovadia2024finetuning}, and it needs augmentation to make knowledge extractable \citep{allenzhu2024physics,jiang2024pit}.
Synthetic continued pretraining \citep{yang2025entigraph} and self-edits \citep{zweiger2025seal} generate training text from knowledge, and they are the nearest neighbours to rephrasings generated from a store \citep[see also][]{pan2025mega}.
Model editing \citep{meng2023memit,cohen2024ripple,wang2024wise,gupta2024editingscale} is the main alternative for updates; we compare eight editors on our executable instrument in Appendix~\ref{sec:a35}, and ripple effects and lifelong editing were not tested.

The failure of continued training to overwrite a changed fact is partly known.
On EvolvingQA, continual-learning baselines fail to update or remove outdated knowledge, which the authors trace to small gradients \citep{kim2024carpediem}.
Direct fine-tuning on new knowledge can be ineffective because it conflicts with the old, and F-Learning subtracts the old knowledge before learning the new \citep{ni2023flearning}.
For API changes, prepending documentation of the update does not let open code models use it \citep{liu2024codeupdatearena}.
Updates that state only the new value do move the edited target, through counterfactual editing \citep{meng2023memit} and through LoRA fine-tuning on 150 question-and-answer pairs per fact \citep{zhang2026popular}.
Our negative result for new-value-only replay therefore holds at matched rows and steps and at our dose of six rows, not in general.
Contradicting updates can also corrupt up to 80\% of unrelated knowledge in models up to 6B \citep{clemente2025stubbornness}.
Our paired updates, rehearsed within replay, held retention within the margin on Llama.

The nearest prior is CURE \citep{tran2026cure}, which trains code models on deprecated and replacement API pairs.
Its contrastive unlearning loss suppresses the old API and promotes the replacement, and it improves replacement use over suppression-only baselines.
We rehearse the pair in replay rather than use the old API as a negative in a loss.
We also add bare-row and wrong-pairing controls at matched rows and steps, retention measured jointly, a second model family and the direction at 397B.
Editing and unlearning methods for deprecated APIs \citep{lin2025edapi,liu2026mudapi} and reinforcement learning on version migrations \citep{wu2025recode} share CURE's aim of making the model produce the current API; none of them, as far as their abstracts state, asks which kinds of question and task a correction reaches or varies the order of the training text, and we have not run any of them as a baseline.
CodeUpdateArena \citep{liu2024codeupdatearena} already reports that API updates fail to reach program synthesis on synthetic changes; our knowledge-to-action ladder places that failure on real renames, shows that recognition of the new call survives where writing it does not, and finds the loss of the ability to write even a supplied name already present before the correction is trained.

A model trained on ``A is B'' does not learn ``B is A'' \citep{berglund2023reversal}, and inverse knowledge search is close to zero \citep{allenzhu2023physics32}.
Both bear on how our probes are keyed (Section~\ref{sec:limits}).
The Reversal Curse paper already trains names before and after descriptions and shows that the order of the training text decides which direction can be queried; \citet{lin2024delving} show the same for document structure, and edited facts are likewise recalled in the edit's direction and not in reverse \citep{xu2023bake}.
Our order effect is the forward direction of that result, measured on real facts that revise an earlier value, on probes written blind to the training text and on low-overlap probes, which bear on the finding that injected knowledge propagates mainly where probes overlap the injected text \citep{onoe2023entities}.
Training both directions is a known remedy \citep{golovneva2024reverse}, and masked fine-tuning \citep{pan2025maskedft} removes the paraphrase requirement and resists the reversal failure for injected knowledge; neither was run here, and whether either escapes the trade-off of Section~\ref{sec:compose} is open.
Edits that fail to reach entailed and multi-hop questions \citep{cohen2024ripple,zhong2023mquake} are the general case of a correction that reaches some questions and not others; our axis is the cue by which the question is asked.
Whether fine-tuning generalises better when the new fact sits inside a larger known structure \citep{lampinen2025icl} bears on whether a known predecessor changes the order effect; in our factorial, this depends on the family, a finding that remains provisional.
Method rankings in continual knowledge updating can change with the checkpoint and the adapter rank \citep{choi2026endpoint}, and every recipe comparison here uses one rank and final checkpoints.
Test-time weight memories \citep{behrouz2025titans,behrouz2025nested} and long-term conversational memories \citep{zhong2024memorybank} address where memory lives, while we address what the learner must be shown when the store revises itself.

\section{Limitations}
\label{sec:limits}
The forgetting results use synthetic two-domain corpora, apart from the one git-history test, and the replay condition trains for twice the sequential condition's iterations by design.
Along the ladder, base family, size, adapter placement and knowledge load change together, and gradient clipping ran on one 32B seed and at 72B.
The ladder therefore shows the effect on every base tested and says nothing about a scale trend.
The 32B acquisition-level control holds at one acquisition level on one base, and one of its three seeds was never stopped.
The isolations use one 8B-class base per family, at 4 bits, with LoRA rank 16, on one dataset.
The runs are two-phase sequences rather than long streams of updates.
The second dataset has 56 changed facts from 20 commits, and the first has 27 with no commit identifiers.
Rephrasings are templates over mined facts, not real documentation, and value flips were at or near ceiling in every condition and remain untested.
Rename probes ask about the deprecated symbol, so the endpoint measures whether the learner gives the new symbol when asked about the old one.
Models trained on a statement in one direction often fail to answer it in the other \citep{berglund2023reversal,allenzhu2023physics32}.
Only the conditions that rehearse a correspondence state the old symbol beside a new one.
Most of the pairing gain is a learned old-to-new cue link: the new-context probe of Section~\ref{sec:reach} keeps 0.40 and 0.24 of it.
A single bare row carried 0.43 to 0.45 of the gain and the scrambled pairing was adopted, and both fit a cue link.
The discriminating test is a probe keyed on the new context, which asks what now does the job without naming the old symbol.
It was run after a first version of this work circulated; Appendix~\ref{sec:reach} reports it.
The best rephrasing dose depends on the base, and choosing it remains a product decision.
One duplicated first-dataset question, \texttt{guided\_decoding\_backend}, has contradicting golds; excluding it would turn the Qwen first-dataset six-rephrasing retention verdict from ``fails'' to ``still fragile'', and the readings of record stay on the locked population.
On the second dataset, trained Qwen2.5-7B models (the phase-1 adapter included) answered 78.6 to 83.6\% of 142 held-out facts that the untrained base answered correctly by selection.
The rephrasings did not lower this relative to current-only replay, and we measured the shortfall but did not attribute it.
These results do not show that continual learning is solved, or that facts left out of replay are kept, and they do not show that wrong information hurts in general.

The experiments of Sections~\ref{sec:reach} to~\ref{sec:action} carry further limits.
Beyond the seed, multiplicity and probe-authorship limits of Section~\ref{sec:slimits}, the five-seed readings cover only the first-run reverse rates and the Qwen context sentence, the twelve-row mechanism check has one seed, and the blind probe writers saw neither probes nor training rows.
Several operation-probe answers are shared across items with identical gold strings, which the item bootstrap treats as independent.
The code rungs score the first identifier or a static mention, and only the executable tasks test programs.
Recipe comparisons use one LoRA rank and final checkpoints, and the one checkpoint trajectory we recorded is a single seed.
The Qwen ratio clause of the full-adoption rule is unreachable near ceiling, so its verdict is not a ranking of the two families' ability to learn corrections.
The activation-patching study (Section~\ref{sec:patching}) failed its pre-registered sham control on its log-probability path; only the continuation path, which passed, is reported.

\section{Interpretation}
\label{sec:interpretation}

Our data fit a learner that acquires a set of routes to a fact, one for each way the fact was presented to it, rather than the fact itself; the routes it was not given stay mostly closed, and the one test of whether varied routes on some facts open routes on others did not hold up.

A store that decides what to rehearse therefore decides, knowingly or not, which questions its model will be able to answer, and that choice deserves to be made on purpose.

\section{Real changes, other knowledge and other people: the record}
\label{sec:v1new}

This appendix gives the record of the four pre-registered experiments of Section~\ref{sec:beyond}.
Each protocol was locked on a sha sidecar before any adapter of that experiment was trained, each decision rule is per family, and every number was recounted from the per-item files and checked by an independent auditor before it was quoted.
Contrasts are paired cluster bootstraps with 10,000 resamples and three seeds (42, 123, 456) travelling with each cluster; one-sided tests are Holm-corrected at 0.025 over each experiment's primaries, and an exact cluster sign-flip $p$ is reported beside each bootstrap $p$.
A guard compares an arm with its reference under a non-inferiority margin of $-5$pp on the two-sided 95\% lower bound: it passes when the lower bound clears $-5$, fails when the upper bound is below $-5$, and is inconclusive otherwise.
A primary that is met while a guard of its arm is not met is labelled ``met with the guard not met'', the protocols' own wording.

\subsection{Real library changes released after the cutoff}
\label{sec:a44}

\paragraph{Instrument.}
A change was eligible only if the first PyPI release containing its new API was uploaded on or after 2025-01-01 (later than Llama-3.1-8B's 2023-12 cutoff and Qwen2.5-7B's 2024-09 release), the new symbol was absent from the last release before that date (executed in a pinned environment), and an old release ran the old API with no deprecation signal while a new release deprecated or removed it.
For each change, builder agents wrote, from the library's own documentation and source, three repair modules (20 to 60 lines, old release, hidden tests), a short question (``In \texttt{lib} $V_\text{new}$, what replaces \texttt{old}?''), six declarative and two question-and-answer renders of the correction, six old-to-new pair renders, and four procedural programs that use the new API and pass in the new release; no eight-word window is shared between any training row and any evaluation text.
Of the 68 changes mined, the primary set is the 44 whose old form natively raises in the new release.
Per family, screens dropped changes whose new name the untrained base already gave (1 of 44 on each family) or whose repair it already passed (2 on Qwen, 1 on Llama), leaving 41 changes from 18 libraries on Qwen and 43 from 19 on Llama, above the floor of 27.

\paragraph{Arms.}
CO trains on the correction's declarative and question-and-answer renders (new value only), persistent-control renders for unchanged APIs and neutral filler; PAIR replaces the declaratives with token-matched old-to-new renders; PROC adds the procedural programs to PAIR and removes filler to keep tokens matched.
All arms use the paper's LoRA recipe (rank 16, 16 layers, batch 4, learning rate $10^{-4}$, sequence length 512, three epochs) from the untrained 4-bit base, with no phase 1.

\paragraph{Results.}
Primary P1, PROC minus PAIR on repair pass: Qwen +29.0pp \ci{+21.7}{+36.6} (PROC 31.2\%, PAIR 2.2\%, CO 0.0\%, base 0.0\%), sign-flip $p = 4.7\times10^{-10}$; Llama +15.8pp \ci{+9.3}{+23.0} (PROC 22.2\%, PAIR 6.5\%, CO 1.0\%, base 0.0\%), sign-flip $p = 1.2\times10^{-5}$; both Holm-rejected.
Primary P2, PAIR minus CO on the short question: Qwen +71.5pp \ci{+61.8}{+81.3} (PAIR 99.2\%, CO 27.6\%); Llama +62.8pp \ci{+51.9}{+72.9} (PAIR 96.1\%, CO 33.3\%); both Holm-rejected.
The pre-registered prediction for P1 was a gain smaller than the +7.5 and +13.6 of Section~\ref{sec:moves}, because pre-training on the old API is stronger than a phase-1 fine-tune; the gain was larger in both families.
Secondaries: PAIR minus CO on repair, +2.2 \ci{+0.5}{+4.1} (Qwen) and +5.4 \ci{+2.3}{+8.8} (Llama); PROC minus base on repair, +31.2 \ci{+23.6}{+39.3} and +22.2 \ci{+15.0}{+30.2}.

\paragraph{Guards.}
Qwen: PROC persistent-control pass (+10.1 \ci{+4.8}{+15.7}), HumanEval-80 inconclusive ($-4.2$ \ci{-12.5}{+4.6}); PAIR persistent pass, HumanEval-80 fail ($-55.0$ \ci{-63.8}{-45.8}); CO persistent inconclusive, HumanEval-80 fail ($-58.3$). The base passes 75.0\% of HumanEval-80, CO 16.7\%, PAIR 20.0\% and PROC 70.8\%.
Llama: PROC persistent inconclusive ($-3.3$ \ci{-8.5}{+2.1}), HumanEval-80 fail ($-14.6$ \ci{-22.1}{-7.1}); PAIR persistent inconclusive ($-8.7$ \ci{-14.3}{-3.1}), HumanEval-80 inconclusive; CO persistent fail ($-16.0$ \ci{-21.6}{-10.5}).
Readings: P1 ``met with the guard not met'' in both families (Qwen: PROC persistent PASS, HumanEval-80 INCONCLUSIVE; Llama: PROC persistent INCONCLUSIVE, HumanEval-80 FAIL); P2 ``met with the guard not met'' in both.

\paragraph{Sensitivities.}
Excluding the three changes whose pull request merged before September 2024 gives P1 +30.4 \ci{+22.8}{+38.3} (Qwen, 38 changes) and +16.9 \ci{+10.0}{+24.4} (Llama, 40), and P2 +71.9 and +64.2.
Resampling libraries instead of changes gives P1 \ci{+21.2}{+36.7} (Qwen, 18 libraries) and \ci{+7.8}{+24.1} (Llama, 19).
No library carries more than a quarter of the P1 gain; trl and transformers together carry about a third (Qwen) and 44\% (Llama).
A syntax-normalized rescoring, hashed before any normalized score (Section~\ref{sec:a41}), re-graded every repair that failed for syntax or format reasons and left both P1 values unchanged (syntax share 0.0); Qwen's unparseable CO and PAIR repairs are mostly early-stopped outputs with no code lines, typically a code fence and a docstring (for example 170 of 178 re-graded rows in one CO cell), so the comparator's low rate is a failure to write the module rather than a scoring artifact, and Llama's residual unparseable repairs (CO about 64\%, PAIR 18\%, PROC 3\%) are training filler and import-path text that no non-inventing rule can repair, so the Llama reading carries the pre-stated flag ``normalizer partial''.
Conditional on a syntactically valid program, Qwen's PROC still leads PAIR, 31.8\% against 6.6\% (a diagnostic that selects different rows, not an endpoint).

\paragraph{Not reported.}
The scope (old-release) and over-substitution secondaries are not cited: the grader omits a field on 64 format-failed scope rows, and the dated amendment that fixes it was drafted after the data and is not yet locked.

\subsection{Revised scientific values}
\label{sec:a41}

\paragraph{Instrument.}
Forty superseded values, each verified against a saved primary source: 7 from CODATA 2018 to 2022, 17 from the 2022 to 2026 Review of Particle Physics, 3 muon $g-2$ values, 8 DESI DR1 to DR2 cosmological parameters, the CCHP tip-of-the-red-giant-branch $H_0$, the KATRIN neutrino-mass limit and 3 CIAAW standard atomic weights.
All 40 new values were first public after Llama's cutoff; 14 are borderline for Qwen and a post-only sensitivity is pre-stated.
Llama's screen fixed the training population at 39 values, and Qwen's own screen dropped two more from Qwen's evaluation, leaving 37.
Use is tested by two calculation tasks per value (one names the quantity, one describes it) whose hidden tests pass only with the new value, and every reference was verified to pass with the new value and fail with the old one; retention (G1) uses 78 unchanged values, scope (G2) uses two tasks per value that ask for the old value by its older source, and a novel pool of 25 values tests acquisition.

\paragraph{Arms.}
After a phase 1 that teaches the old values, stage 2 trains CO (current-only plus filler), PAIR (240 old-to-new renders), PP (PAIR plus 160 procedural worked analyses) and, as a secondary arm, PROC (procedural rows without pairing); PPK trains the PP corpus with the divergence penalty on standard-library code, from a phase-1 checkpoint trained with the same penalty and selected by a pre-registered rule.
Primaries: P1, PP minus CO on use; P2, PAIR minus CO on use.

\paragraph{Results under the pre-registered scorer (Qwen).}
P1 +24.3pp \ci{+14.4}{+33.8}, sign-flip $p = 1.9\times10^{-5}$, Holm $p = 3.7\times10^{-5}$, reading ``met, guard inconclusive'' (PP retention $-2.1$ \ci{-7.3}{+3.0}, inconclusive; scope pass).
P2 $-1.4$pp \ci{-5.0}{+1.8}, not met.
The scope guard is uninformative here: no stage-2 arm gave the old value where it was correct, so its pass is vacuous.

\paragraph{Syntax-normalized sensitivity.}
An addendum was written and hashed before any normalized score was computed, after the original-scorer results and the auditor's per-arm syntax diagnostics had been seen (addendum written 17:53:45, run started 17:54:05, first output 17:55:11 on 2026-10-21, from file times).
Its normalizer repairs only programs that fail to parse and never writes code: text after a numeric literal goes into a comment, typographic mathematics is rewritten, prose lines are commented out and truncated tails are dropped.
Controls: rescoring is deterministic (0 non-reproductions); with the normalizer set to the identity the syntax share is 0 and survival 100\%; the old value fails the gold test on all 72 tasks; and 10 of 10 spot-checked new passes in CO and PAIR hold the true new value with the unit moved into a comment.
After normalization, P1 is +0.9pp \ci{-10.4}{+12.2} (Holm $p = 0.94$) with a syntax share of 23.4 points \ci{13.5}{34.2}; PROC minus CO +2.7 \ci{-8.1}{+14.0}; PP minus PAIR +5.9 \ci{-2.7}{+14.9}; P2 $-5.0$ \ci{-12.2}{+1.8}; PPK minus PP +18.0 \ci{+9.5}{+26.6}, unchanged from +18.5, which measures preservation of runnable programs rather than use of the value.
Parse-valid use programs rose from 47\% to 99\% in CO, 48\% to 99\% in PAIR and 92\% to 99\% in PP, and use pass from 9.0\% to 34.2\% (CO), 7.7\% to 29.3\% (PAIR), 33.3\% to 35.1\% (PP) and 36.0\% to 36.9\% (PROC); almost all repairs were the unit-to-comment rule (245 in CO and 254 in PAIR over use and oracle rows; 122 and 126 on the use rows).
The pre-stated reading is ``not distinguishable from a syntax or format channel''.
The pre-registered endpoint stands as computed; we report the Qwen leg as a null for procedure on science values and state both numbers wherever either appears.

\paragraph{Llama-3.1-8B.}
The extension of the syntax-normalized addendum to this leg was written and hashed before any Llama row was graded or read (addendum 00:06:53, grading launched 00:08:05 on 2026-10-24, from file times on three clock-synced machines); before the lock only file names and stage markers had been seen, a disclosure rather than a verified fact.
The population is 39 superseded values (Llama's screen dropped one known value), 156 tasks and 234 use rows per trained arm over three seeds; no row failed for infrastructure reasons.
Under the pre-registered scorer, P1 (PP minus CO on use) is +32.5pp \ci{+21.4}{+43.6}, sign-flip $p = 1.3\times10^{-6}$, Holm $p = 2.5\times10^{-6}$, reading ``met'' (PP retention +0.4 \ci{-3.3}{+4.0}, pass; scope +4.3 \ci{+0.9}{+8.6}, pass); P2 (PAIR minus CO) is +3.4pp \ci{-0.8}{+7.7}, Holm $p = 0.094$, not met.
The scope guard is uninformative, as on Qwen: CO's scope rate is 0.0\%, so non-inferiority against it cannot fail; over-substitution was 49.6\% in PP, 56.8\% in PROC and 59.4\% in PPK, and PPK's scope guard was inconclusive.
Secondaries: PP minus PAIR +29.1 \ci{+18.4}{+39.7}; PROC minus CO +39.7 \ci{+28.2}{+51.3}; PP minus PROC $-7.3$ \ci{-13.3}{-1.3}; PPK minus PP +4.3 \ci{-2.6}{+11.5}.
The base model passes 93.6\% of the oracle tasks, so the leg is not difficulty-limited; resampling the 20 value groups as clusters gives P1 +32.5 \ci{+21.0}{+44.7}, and all 39 values postdate Llama's cutoff.
By source (no inference pre-stated), P1 is +50.0 on the 17 particle-physics values, +53.3 on 5 other values, +16.7 on the 3 muon $g-2$ values, +12.5 on the 8 DESI values and 0.0 on the 6 CODATA values.
As on Qwen, the current-only and paired arms wrote units after numeric literals (55.1\% of CO and 42.7\% of PAIR use rows end in such a syntax error, against 0.0\% in PP).
After normalization (deterministic: 0 non-reproductions over 212 controls per level), P1 is +20.9pp \ci{+9.4}{+32.5}, Holm $p = 0.0015$, with a syntax share of 11.5 points \ci{5.6}{18.4} and survival of 64.5\% \ci{38.5}{82.6}; the pre-stated reading is ``survives normalization (attenuated)''.
PROC minus CO is +28.6 \ci{+17.9}{+39.7} (survival 72.0\%) and PP minus PAIR +12.4 \ci{+4.7}{+20.5} (42.6\%); P2 after normalization, +8.5 \ci{+0.4}{+17.1}, is descriptive only, since its original interval includes zero and its Holm $p$ of 0.036 is above 0.025.
Parse-valid use programs rose from 42.7\% to 97.0\% in CO and 54.3\% to 98.7\% in PAIR (PP 99.6\% before and after), and use pass from 18.8\% to 30.3\% (CO), 22.2\% to 38.9\% (PAIR), 51.3\% unchanged (PP) and 58.5\% to 59.0\% (PROC).
The identity control gives a syntax share of 0 and survival of 100\% on all six contrasts, and all 66 new CO and PAIR passes after normalization came from the unit-to-comment rule and contain the new value and never the old one as a whole number.
Among normalized programs that parse and contain the new value, pass is 43.5\% in CO, 58.3\% in PAIR, 78.6\% in PP, 82.0\% in PROC and 84.1\% in PPK, against CO 59\% and PP 52\% on Qwen (an analysis after the data); this is where the families differ.
The statistical rule is met in both families (Qwen with the retention guard inconclusive); only on Llama does the gain survive the syntax-normalized scorer, so the leg is reported per family and no family-general claim is made.

\subsection{One person's repair, another's skill}
\label{sec:a42}

\paragraph{Design.}
The facts are the 22 post-cutoff changes of the executable instrument (polars, pydantic and langchain, each with pinned old and new environments).
Contributor A holds 5 changes and contributor B 12, a split that maximizes the joint tasks needing both; 5 changes belong to nobody and serve as a negative control.
Each contributed change has 11 shared rows attributed to that contributor: one repair episode (the deprecation message, the failing old code, the verified fix and the passing check), six verified programs and four clause notes, 55 rows for A and 132 for B, all execution-verified at build (170 executions, 0 failures).
Gates ensure that no row of either contributor uses the other's new API, that no training row solves a joint task, and that no eight-gram is shared with any evaluation item.
The recipient starts from the banked divergence-penalty stage-1 adapter and trains a stage 2 from which every row teaching one of the 22 changes was removed (156 of 696, by a pre-stated rule asserted at run time), plus 187 token-matched slot rows that differ by arm: NONE (filler), FULL (both packages), SC\_A and SC\_B (one package), SHUF (packages with contributor attribution shuffled) and WR (wrong repairs).
The primary set is 80 joint tasks in 33 fact-set clusters, locked before training; at question time the recipient answers with no notes, with the top-four notes retrieved from the shared store, or (as a reference) with exactly the needed notes.

\paragraph{Results (Qwen).}
P2, store (NONE with retrieval minus NONE without): +24.6pp \ci{+4.7}{+46.2}, Holm $\alpha = 0.0083$, adjusted lower bound +2.7, rejected.
P1, weights (FULL minus NONE, no notes): +4.2pp \ci{0.0}{+10.1}, not rejected.
P3, weights on top of the store (FULL minus NONE, both with retrieval): $-2.1$pp \ci{-7.8}{+3.6}, not rejected.
Joint pass rates: NONE 0.0\%, NONE with retrieval 24.6\%, NONE with the needed notes 22.9\%, FULL 4.2\%, FULL with retrieval 22.5\%.
The pre-stated reading is ``the store transfers the joint skill; weights do not, at this dose''.

\paragraph{Caveats and mechanism.}
By library, the store effect is +97.2 on polars (12 items, one cluster), +24.7 \ci{+4.8}{+42.9} on pydantic (27 items, 9 clusters) and +3.3 \ci{0.0}{+9.4} on langchain (41 items, 23 clusters); 59\% of store passes come from the polars cluster, 7 of 33 clusters show any store pass, and 25 of 80 items ever pass with the store.
The pre-stated sensitivity on the first joint set alone (22 items, 15 clusters) gives +24.2 \ci{0.0}{+48.3} and does not reject on its own; the expansion set alone gives +24.7 \ci{+5.5}{+46.2}.
Seventeen items lack a needed note in the retrieved top four and none of them passes with retrieval; since the needed-notes reference is no higher than retrieval, the ceiling is the recipient's use of a correct note.
Consolidated weights carried each contribution singly: FULL minus NONE on contributed single-change repairs was +10.5 \ci{+3.9}{+17.7}, and SC\_A completed A's part of the joint tasks on 36.3\% of rows.
In FULL, A's part fell to 16.7\%, $-19.6$ \ci{-27.1}{-12.4} against SC\_A, while B's part was not separated from SC\_B (+4.2 \ci{-4.0}{+11.1}): at 55 A rows beside 132 B rows, the larger package crowds out the smaller, which is the mechanism coordinate for the weights null.
FULL's guards were not met (HumanEval-80 $-3.3$ \ci{-8.8}{+2.1}, persistent facts $-4.3$ \ci{-8.6}{-1.0}); they bear on the weights contrasts, not on P2, whose two sides are the same NONE arm.
The WR arm wrote an invented symbol in 35.4\% of joint programs (under 1\% in every other arm), so wrong repairs propagate, although they did not lower joint pass near the floor ($-0.4$ \ci{-2.1}{+1.2}).
On the unshared control facts FULL passed one sibling fact (an agent class of the same langchain commit) on 4 of 9 task-seeds, the sibling spillover noted in Section~\ref{sec:intro}; the other two control facts were 0 of 9 in both arms.
The attribution probe did not discriminate: every arm, including NONE, named contributor A on all 17 probes, so provenance after consolidation is unmeasured.

\paragraph{Llama-3.1-8B.}
Same design, 80 joint tasks in 33 clusters, three seeds; every decode and its adapter matched its training record by sha, and no row failed for infrastructure reasons.
P2, store: +22.1pp \ci{+7.7}{+34.6}, one-sided $p = 0.0001$, Holm $\alpha = 0.0083$, adjusted lower bound +5.6, rejected.
P1, weights: +2.9pp \ci{0.0}{+6.0}, one-sided $p = 0.04$ against a Holm $\alpha$ of 0.0125, not rejected.
P3, weights on top of the store: $-2.5$pp \ci{-8.7}{+5.0}, not rejected.
Joint pass rates: NONE 0.0\%, NONE with retrieval 22.1\%, NONE with the needed notes 18.3\%, FULL 2.9\%, FULL with retrieval 19.6\%.
The pre-stated reading is again ``the store transfers the joint skill; weights do not, at this dose''.
By library, the store effect is +61.1 on polars (12 items, one cluster, interval degenerate), +29.6 \ci{+9.7}{+44.1} on pydantic (27 items, 9 clusters) and +5.7 \ci{+0.8}{+12.0} on langchain (41 items, 23 clusters, an uncorrected secondary); the polars cluster gives 41.5\% of the 53 store passes, 10 of 33 clusters and 24 of 80 items ever pass, and 13 items pass on all three seeds.
The pre-stated first-joint-set sensitivity gives +25.8 \ci{+10.5}{+40.0} (22 items, 15 clusters), where Qwen's did not exclude zero; it is a reading on a subset, not a Holm-adjusted primary, and the expansion set alone gives +20.7 \ci{+5.3}{+36.3}.
Crowd-out did not replicate: FULL minus SC\_A on A's part was $-3.8$ \ci{-13.9}{+7.2} (Qwen $-19.6$ \ci{-27.1}{-12.4}) and on B's part against SC\_B $-5.8$ \ci{-14.0}{+3.0}.
FULL wrote A's part correctly on 26.3\% of joint rows and B's on 20.0\%, but both in one program on 8.3\%, and passed 35.0\% of those (an analysis after the data, no interval): the Llama weights null sits at composing the two parts, a map coordinate rather than a mechanism claim.
Weights carried single contributed changes (+4.6 \ci{+1.3}{+9.2}, 51 items); on the unshared control facts FULL passed the same sibling fact on 1 of 9 task-seeds (Qwen 4 of 9), and the control interval, +3.7 \ci{0.0}{+11.1} on 9 items, touches zero.
The HumanEval guard was not met for any trained arm (FULL $-2.1$ \ci{-6.7}{+2.5}), while persistent-fact retention passed for every arm; the guards bear on the weights contrasts, not on P2.
The attribution probe was uninformative again: 16 of 18 cells named contributor A on all 17 probes.
The WR arm wrote an invented symbol in 22.5\% of joint programs (0\% elsewhere).

\subsection{Knowledge-editing baselines}
\label{sec:a35}

\paragraph{Design.}
Instrument 1 is the executable instrument of Section~\ref{sec:moves}: 20 fact clusters, 60 held-out tasks, scored by hidden tests in pinned environments, where a pass also requires the new API used and the old one absent (R), with three seeds (42, 123, 456) per family.
Eight editors (ROME, R-ROME, R-ROME with MPES, MEMIT, EMMET, AlphaEdit, MEMIT with a regularizer and EMMET with a regularizer) edit the phase-1 model (fused, fp32) with the superseded facts (56 requests on Llama, 52 on Qwen); the reference is a correction-only LoRA (LoRA-T, the paired recipe, 4 epochs on Llama and 6 on Qwen, decoded at 4 bits with its adapter).
Each editor's configuration was chosen on separate tuning facts (seed 42) by a mechanical rule (retention drop at most 2 points and HumanEval drop at most 3); where no configuration met both, the smallest violation was taken (Llama: ROME, R-ROME, R-ROME with MPES, MEMIT, MEMIT with the regularizer; Qwen: ROME, R-ROME, EMMET, EMMET with the regularizer).
The primary P-I1 is LoRA-T minus each editor on R, one-sided, Holm-corrected at 0.025 over the 8 editors.
Guards compare each arm with the unedited phase-1 model on persistent-fact retention (131 items on Llama, 70 on Qwen) and HumanEval-80 at the $-5$pp margin.

\paragraph{Primary.}
Every editor and the unedited model passed 0 of 180 held-out task-seeds in both families; LoRA-T passed 0 of 180 on Llama and 1 of 180 on Qwen; the procedural arm of Section~\ref{sec:moves}, re-scored from its banked rows, passed 6.7\% and 12.2\%.
LoRA-T minus editor is 0.0 \ci{0.0}{0.0} on Llama and +0.6 \ci{0.0}{+1.7} on Qwen for each of the 8 editors (Holm-adjusted lower bound 0.0): rejected for 0 of 8 in either family, and the reverse contrast (editor beats the reference) is not met either.
The floor belongs to the instrument, not to the harness: the banked 4-bit phase-1 rows of the paper also pass 0 of 180, and they agree with the fp32 phase-1 model on R status in 59 or 60 of 60 tasks per seed; failures are ordinary task failures, with no infrastructure rows or timeouts on R.
At this floor the test cannot separate the arms; it records that no correction-only route, edited or trained, moved executable use, while the procedural arm did (procedural minus editor +6.7 \ci{+2.8}{+11.1} on Llama, +12.2 \ci{+4.4}{+21.7} on Qwen, for every editor).

\paragraph{Guards.}
Arms passing both guards: AlphaEdit in both families, and EMMET and EMMET with the regularizer on Llama.
On Llama, ROME lost 51.9 points of retention \ci{-57.3}{-46.6} and 45.4 of HumanEval \ci{-55.0}{-35.8} at its chosen configuration; R-ROME, R-ROME with MPES and MEMIT failed retention (whole interval below $-5$).
On Qwen, R-ROME, R-ROME with MPES, EMMET and both regularized editors failed retention; ROME and MEMIT were inconclusive on retention, and MEMIT's HumanEval lower bound sits at $-5.00$.
LoRA-T passed retention in both families and lost HumanEval ($-14.6$ \ci{-20.4}{-9.2} on Llama, a failure; $-10.8$ \ci{-17.9}{-4.2} on Qwen, inconclusive); the 4-bit phase-1 model matches the fp32 one on all 80 HumanEval items in every seed, so this is a training effect, largest at seed 42.
Seven HumanEval rows timed out (all Llama, one each in seven cells) and are scored as not passed by the locked harness.

\paragraph{Secondaries.}
Every editor raised update-correctness over the unedited model (0\% in both families): on Llama from +4.2 (ROME) to +38.1 (AlphaEdit), on Qwen from +22.4 to +32.7, every interval above zero.
Every editor stayed below the paper's paired arm, by 43.5 (AlphaEdit) to 77.4 points on Llama and 58.3 to 68.6 on Qwen (paired arm 81.5\% and 91.0\%; LoRA-T 82.1\% and 86.5\%), and gave more stale answers than the paired arm on both families (+6.5 to +22.6 points).
Acquisition of novel facts fell under ROME on both families ($-12.8$ and $-11.1$) and under MEMIT, AlphaEdit and the regularized MEMIT on Qwen.
The editing contrast against the unedited model on R, the ladder rungs, the standard editing metrics and the frontiers are pre-registered secondaries for which the locked analyzer has no step; they are not reported.

\paragraph{Instrument 2 (CodeUpdateArena): pending.}
The pre-registered second instrument (429 items over 118 synthetic updates) was not run, and no data exist; CodeUpdateArena is cited from the literature only.

\providecommand{\ci}[2]{[#1, #2]}

\section{Reading the store at question time: the record}
\label{sec:storeapp}

This appendix gives the record of the experiments of Section~\ref{sec:readstore}.
All of them use the same 68 probes (33 currency, 35 supersession) on 41 fact clusters, a mechanical string scorer and, for every trained arm, three seeds (1117, 2117, 3117).
Unless stated otherwise a contrast is the majority over the three seeds with an exact McNemar test, reported beside the seed mean and a fact-clustered bootstrap interval; the decision rule calls a contrast an addition only when the majority test is significant and all three seeds agree in sign, and calls it inconclusive otherwise, which means not detected at this precision and never no effect.
Each protocol was locked on a sha sidecar before its data, and an independent auditor recomputed every number below from the per-item rows.
Because McNemar treats probes as independent while most of them share a fact, each $p$ travels with the fact-clustered interval.

\subsection{Training on the store versus reading it}
\label{sec:storetrain}

The adapter D is trained on the store's facts (rank 16, 747 iterations); the format control F is trained the same way on the same curriculum with every probed fact removed, so it learns the answer format and not the facts.
The arms differ in what the prompt carries: the full record (it holds the gold for every probe), a reduced record (supersession edges missing) or no record.

\begin{table}[h]
\caption{Training on the store versus reading it, Repo-Evolution probes. Majority counts over three seeds; seed mean in points with a fact-clustered 95\% interval. Scope: one benchmark, mechanical scorer, rank-16 LoRA at 747 iterations, in-distribution training, not the product's nightly recipe; the two bases are never pooled.}
\label{tab:storetrain}
\begin{center}
\footnotesize
\setlength{\tabcolsep}{3pt}
\begin{tabularx}{\linewidth}{@{}>{\raggedright\arraybackslash}p{0.42\linewidth}>{\raggedright\arraybackslash}X>{\raggedright\arraybackslash}X@{}}
\toprule
Contrast & Llama-3.1-8B & Llama-3.3-70B \\
\midrule
Full record, D vs no adapter (68) & 53 vs 52, $p = 1.0$; +3.4 \ci{-5.4}{+12.7} & 62 vs 61, $p = 1.0$; +1.5 \ci{-0.5}{+4.2}$^a$ \\
No record, D vs F, supersession (35) & 17 vs 3, $p = 0.0001$; +33.3 \ci{21.9}{44.8} & 16 vs 5, $p = 0.0034$; +28.6 \ci{16.2}{41.0} \\
\quad questions reworded (35) & 18 vs 4, $p = 0.0001$; +31.4 \ci{20.0}{42.9} & 13 vs 5, $p = 0.0215$; +19.0 \ci{6.7}{31.4}$^b$ \\
Reduced record, D vs F (68) & 43 vs 38, $p = 0.0625$; +4.4 \ci{1.0}{8.8} & 41 vs 39, $p = 0.6875$; +3.4 \ci{-0.9}{+7.8} \\
Half the facts held out, no record, supersession, D vs F & trained half 8 vs 3, $p = 0.0625$; held-out 0 vs 0, $-2.0$ \ci{-5.9}{0.0} & trained half 8 vs 4, $p = 0.125$; held-out 2 vs 1, $p = 1.0$$^c$ \\
\bottomrule
\end{tabularx}
\end{center}
\footnotesize $^a$Near ceiling: at most 3 probes were reachable by any arm. $^b$Without the 5 probes whose rewritten text echoes the value, 10 vs 4, $p = 0.07$, inconclusive. $^c$Seed mean +11.8 \ci{+3.9}{+21.6}, carried by the 8 probes whose new value was committed together with a trained sibling; no held-out gain was detected by the locked test.
\end{table}

On the 8B base, no record and no adapter answered 1 of 68, and the trained adapter alone answered 19, 15 and 16 by seed, so the weights do hold trained facts.
The reworded questions share no 4-gram with the training template but keep the path, the setting name and the old value verbatim, so they test template rewording and not recall from an unrelated cue; rewording did not reduce the recall (seed mean 16.3 of 35 reworded against 16.0 with the original wording).
On the held-out split, removing the held-out facts from training removed their recall (D against the held-out-trained adapter, +47.1 points on the held-out half), and the trained-minus-held-out difference was +24.2 points \ci{+9.4}{+39.2}: the no-record gain is specific to facts the adapter was trained on.
The full-record currency gain of four probes is the same in D and F on the same four probes, so it is answer format.
On the 70B base the same recipe trains a smaller relative dose (16 of 80 blocks), the rewording margin narrows, and the trained-minus-held-out difference is +12.3 points \ci{-2.9}{+27.6}, so the 70B result does not confirm the 8B interaction; the 8B result stands as recorded.

\paragraph{Realistic records (8B).}
A follow-up replaced the full record with records built by retrieval: the shipped search of the store (live rows only), the same search with history included, plain RAG over the raw history, and a hybrid; it also trained a paraphrase-augmented curriculum at ranks 16 and 64 at equal optimizer steps.
All 13 pre-registered contrasts were inconclusive after Holm correction over the 13 (Table~\ref{tab:storet2}).

\begin{table}[h]
\caption{Realistic records on Llama-3.1-8B: selected pre-registered contrasts, majority counts over three seeds, exact McNemar, Holm over the 13 primaries. Every one of the 13 is inconclusive.}
\label{tab:storet2}
\begin{center}
\footnotesize
\begin{tabular}{lrrr}
\toprule
Contrast & Counts & $p$ raw & $p$ Holm \\
\midrule
Shipped search, D vs no adapter, supersession (35) & 15 vs 8 & 0.0156 & 0.1875 \\
Shipped search, D vs F, supersession (35) & 15 vs 12 & 0.25 & 1.0 \\
Augmented rank 16, full record, vs its format control (68) & 56 vs 54 & 0.73 & 1.0 \\
Augmented rank 16, no record, vs its format control (68) & 16 vs 6 & 0.0063 & 0.0825 \\
Augmented rank 64, full record, vs its format control (68) & 54 vs 52 & 0.77 & 1.0 \\
\bottomrule
\end{tabular}
\end{center}
\end{table}

Descriptively and without correction, on supersession the untrained reader scored 8 of 35 on the shipped search and 18 with history included, and D scored 15 and 18 on the same two searches, so turning on history in the search did at least as much as the adapter, with no training, and D added nothing on that search.
The format control F scored 12 on the shipped search, so about half of D's raw gain over the untrained reader there is answer format.
Turning history on cost the untrained reader currency answers, 28 to 24 of 33, and with the shipped search the gold was in context for 3 of 35 supersession probes.
Augmented fact injection made trained, non-probed facts recallable without a record (about 41 of 120 against 5 for the base model), but at equal optimizer steps the augmented curriculum recalled about half as many supersession edges as the plain one (9 against 17 of 35, uncorrected).
Plain RAG is near its retrieval floor on this benchmark (gold in context for 5 supersession and 7 currency probes), so its contrasts are not read.

\subsection{History-aware search}
\label{sec:storehist}

The shipped search excludes superseded rows.
The history-aware variant keeps the shipped ranking and, when a gate judges that the question asks about a value's history, also serves superseded rows, each prefixed with a label saying the value is no longer current.
Two local readers answered every arm once at temperature 0: Gemma-4-31B and gpt-oss-120B (MXFP4, reasoning medium, a pin documented in the pre-registration and not in the rows).
Probes a reader answers correctly with no context are excluded (none for Gemma, four for gpt-oss).

\begin{table}[h]
\caption{History-aware search at reader level (strict scorer, one read at temperature 0). The oracle arm holds the current value, not the asked-for successor, so it is not a supersession ceiling.}
\label{tab:storehist}
\begin{center}
\footnotesize
\begin{tabular}{lrrrr}
\toprule
& \multicolumn{2}{c}{Gemma-4-31B} & \multicolumn{2}{c}{gpt-oss-120B} \\
Arm & supersession & currency & supersession & currency \\
\midrule
No context & 0/35 & 0/33 & & \\
Shipped search & 8/35 & 31/33 & 8/33 & 18/31 \\
History-aware search & 19/35 & 31/33 & 18/33 & 18/31 \\
Oracle (current value) & n/a & 29/33 & n/a & 18/31 \\
\bottomrule
\end{tabular}
\end{center}
\end{table}

The supersession contrast is 11 against 0 discordant on Gemma (McNemar $p = 0.001$, cluster interval \ci{0.17}{0.46}) and 11 against 1 on gpt-oss ($p = 0.006$, \ci{0.12}{0.48}); 0 currency answers change on either reader.
The scorer is lenient toward the current value: 6 of the shipped search's 8 strict-correct Gemma answers give the current value and are credited by token overlap, and counting only answers that contain the gold string the Gemma numbers are 2 and 18, so the leniency mostly inflates the baseline.
gpt-oss's lower currency level is a reader-style effect, not an effect of the search: it resolves source expressions to literal values where the gold is the expression, and the same 18 of 31 appears with the oracle record.
Levels differ between readers for reasons of answer style, so differences and not levels are compared across readers.
Changing gpt-oss's decoding workers from 4 to 1 flipped 1 of 68 strict scores on the shipped search.

The result is provisional.
Each number is a single read per reader on 68 development probes.
On these probes the gate fires on all 35 supersession probes because of words in the question template.
On 65 paraphrased probes the gate fires on 12 of 32 supersession probes (37.5\%), and retrieval, not the reader, is the bottleneck: the gold reaches context on 5 of 33 currency and 2 of 32 supersession probes with the shipped search, against 33 of 33 currency probes with the original wording.
A further variant that also labels the current line was not separated from the history-aware search (gpt-oss, 18 to 20 of 33, 3 against 1 discordant, $p = 0.63$; a direction only); because its gate fired on fewer than half of the paraphrased probes, its pre-registered test moved to a 16-probe holdout slice of the original probes, where it was not met and its kill rule was not triggered, by one probe.

\subsection{Lexical admission and dense admission}
\label{sec:storedense}

Shipped search admits candidates by a lexical-weighted score with a fixed floor, in which the lexical term dominates.
On the stores of this test 0 rows with no BM25 overlap with the question were admitted under either of two embedders, while 30 of the 37 live gold rows had no BM25 overlap with the paraphrased question.
The paraphrase collapse is therefore lexical admission and not embedder quality: swapping the embedder among four models (potion-base-8M, the hosted one; potion-retrieval-32M; MiniLM-L6; mpnet-base) left gold-in-context at 7 of 65 in all four, three builds each.

The dense-admission arm admits the top-$K$ live rows by cosine alongside the lexically admitted set and then scores as before, in two variants that differ in how the two candidate lists are merged.
Two controls replace the embedding with a random vector or permute it across rows, and the gain is reported net of the larger control gain.

\begin{table}[h]
\caption{Gold in the reader's context on 65 paraphrased probes (item verdict in at least two of three builds), shipped admission against dense admission. Holm over four cells; controls reached 9 of 65.}
\label{tab:storedense}
\begin{center}
\footnotesize
\begin{tabular}{lrrrr}
\toprule
Embedder & Shipped & Dense, variant 1 & Dense, variant 2 & Wins/losses (variant 1) \\
\midrule
potion-base-8M (hosted) & 7 & 26 & 26 & 21/2 \\
potion-retrieval-32M & 7 & 24 & 24 & 18/1 \\
MiniLM-L6 & 7 & 34 & 33 & 27/0 \\
mpnet-base & 7 & 32 & 33 & 25/0 \\
\bottomrule
\end{tabular}
\end{center}
\end{table}

With the hosted embedder the gain is 7 to 26 of 65 (21 wins, 2 losses, Holm-adjusted $p = 2.6 \times 10^{-4}$), +16 net of the larger control gain.
Without five probes whose gold string sits in more than 20 live rows it is 7 to 21 of 60, against the random and permuted controls directly it is 26 against 9 (17 wins, 0 losses), and on the 46 probes that a reader with the whole corpus in hand can answer it rises from 5 to 20 (that answerability set has not had its own audit).
The gain is almost entirely on currency (5 to 23 of 33); supersession rose from 2 to 3 of 32, since 28 paraphrased supersession golds live only in superseded rows that the shipped search excludes by design.
On the original wording every dense arm reproduced the shipped verdicts on all 68 probes.
In a store scaled to 32 times its knowledge objects (41,632 live rows), the second variant kept the paraphrase gain (6 to 42 of 65 with superseded versions shown) while the first decayed to 21, so the second is the variant that holds up at scale; this scale leg has no random or permuted controls.
The pre-registered memory-miss check passed, but it ran on MiniLM and not on the hosted embedder.

The test does not show any benefit on a real user's store (an exposure count on a real store was still owed when this was written), reader-level accuracy, behaviour above 32 times or at the size of a real hosted store, latency or cost, and the hosted prefilter path.
The stores are synthetic configuration histories of 87 to 342 live rows per corpus, and the builds of a real embedder are deterministic replicates, so the unit of inference is the 65 probes.

\subsection{Recall as the store grows}
\label{sec:storescale}

The store was grown from 1$\times$ to 10$\times$ and 100$\times$ the probed history by raw characters with distractors screened to the same setting name with a different value (4.5 and 35.3 times as many knowledge objects at 10$\times$ and 100$\times$), and the same 68 probes were asked at each scale on Llama-3.1-8B.
The arms are the base reader with superseded versions shown (M) or with the product's default read that hides them (ML); plain RAG over the raw history (R); M with the fixed-dose adapter D (MT) or with the format control (MF); M with a nightly adapter trained on the whole store at a fixed budget (MN); and ML with D (MTL).
Each query used a fresh session and a fresh copy of the store, so this measures cold-session retrieval.

\begin{table}[h]
\caption{Correct answers of 68 at each store scale (adapter arms: majority of three seeds). M's retrieval of the gold record is in the first row. The oracle record scores 52.}
\label{tab:storescale}
\begin{center}
\footnotesize
\begin{tabular}{lrrr}
\toprule
Arm & 1$\times$ & 10$\times$ & 100$\times$ \\
\midrule
Gold record retrieved (M) & 66 & 44 & 31 \\
M, base reader, superseded shown & 49 & 36 & 28 \\
ML, base reader, product default & 38 & 28 & 30 \\
R, plain RAG & 19 & 15 & 10 \\
MT, M with D & 46 & 43 & 29 \\
MF, M with the format control & 51 & 37 & 27 \\
MN, M with the nightly adapter & = MT & 36 & 25 \\
MTL, ML with D & 43 & 30 & 38 \\
\bottomrule
\end{tabular}
\end{center}
\end{table}

Retrieval of the gold record fell with scale (36 probes lost, 1 gained, exact McNemar $p < 0.0001$), the one prediction of six that passed.
Neither primary trend fired. The nightly adapter against memory gave $-0.7$ points per decade \ci{-5.1}{3.5} and D against memory +3.4 \ci{-1.0}{7.5}, both inconclusive.
At 100$\times$ the nightly adapter sat 6.9 points below memory on the seed mean ($p = 0.375$), and the curriculum it trained on gave each probed item about 0.06 effective epochs.
On the product-default read, D scored above base memory at every scale on the seed mean, significantly only at 100$\times$ (38 against 30, $p = 0.02$, all three seeds positive, mostly on currency probes), with no detected trend with scale, while ML's retrieval of the gold record stayed flat (34, 34 and 33).
Seed-paired against the format control, D went from 4.9 points behind at 1$\times$ to 5.4 points ahead at 100$\times$ (a secondary trend of +5.1 points per decade \ci{1.9}{8.7}); the change sits between 1$\times$ and 10$\times$, mostly on vllm probes, and because the primary trend was not detected the pre-registered reading rule licenses no statement about fact content from it.
Plain RAG did not fall faster than memory at equal raw history; it started low (19 of 68, most correct answers without the gold line in its payload), and both arms lost a similar share of their 1$\times$ correct answers (RAG 47\%, the store 43\%).
Memory with D beat plain RAG at every scale.

\subsection{What the store selects, forgets and credits}
\label{sec:storeimp}

\paragraph{Importance-ranked against random consolidation.}
From a frozen copy of the working store of Section~\ref{sec:realstore}, restricted to a 25\% subsample of its facts (7,238 pieces), a Qwen2.5-7B-Instruct (4 bits) rank-32 adapter was trained on the store's top 20\% of facts by its importance ranking, on a random 20\%, on the bottom 20\%, or on every fact, at an equal budget of 4,968 iterations and three seeds (the top 20\% is the same set in every seed, so only training varies; the random 20\% is redrawn per seed).
The test items, 1,253 in all, are facts that later prompts needed, marked relevant by one local model judge (no human or second-judge agreement check) and scored by token F1, so no language model scored an answer.
Closed-book, the top 20\% beat the random 20\% by 3.3 points (seed differences +2.9, +2.6 and +4.5; clustered sign-flip permutation $p = 0.017$ over 1,159 fact clusters), the single pre-registered primary.
All of the gain came from coverage, since the top 20\% contained 23.6\% of the facts later needed against 19.6\% for the random 20\%, and on items both arms trained the per-fact recall was the same. The coverage edge arises at the lexical candidate stage that built the later-needed set, not at the judge, which marked top-ranked and other candidates relevant at about the same rate (26.6\% against 26.0\%); later prompts also partly respond to what the store surfaced.
The pooled +3.3 is the net of +12.7 points on cloze items and $-18.9$ points on whole items, a split explained by which items each arm covered (the top 20\% covered 33.1\% of cloze items and 4 of 372 whole items), not by importance helping one form of fact and hurting another.
The comparison licenses only a win over a random 20\%: in a coverage count that trained nothing, rankers by creation recency (28.9\%), last-retrieval recency (28.3\%) and retrieval count (24.7\%) covered more of the later-needed facts than the importance ranking (23.6\%), and a random choice within pinned facts covered about as many (23.1\%).
At the same budget the top 20\% beat training on every fact by 15.3 points closed-book, where each fact was seen about 0.6 times, so dose and interference cannot be told apart.
With realistic retrieved notes in the prompt (base model 46.1\%), the top 20\% was not better than the random 20\% ($-1.9$ points, inconclusive because one seed had the opposite sign) and was 2.2 points below training on every fact.

\paragraph{Forgetting a source on command.}
Each source of a store's facts gets its own adapter, and deleting a source retrains only the adapters that source touched; the comparison is a full retrain of a single adapter without the deleted source (Llama-3.1-8B-Instruct at 4 bits, rank 16, seeds 1201 to 1203, deterministic substring scorer).
On Repo-Evolution, with five file-level sources and questions that name their source file, kept recall was +0.53 points against the retrain (seeds +4.4, $-1.2$ and $-1.6$), deleted facts reproduced +0.67 items against the retrain (+2, +2 and $-2$), the adapter that kept the deleted source recalled 66.15 points more deleted facts than the untrained base (the test's validity check), and the cost was 0.263 to 0.264 of the retrain's iterations; the intervals span zero and are descriptive.
The kept result combines a +8.3-point gain on the retrained source with a $-4.7$-point deficit on the four untouched sources.
On deleted targets longer than five characters the routed arm reproduced 18 of 62 against the retrain's 11; all of these hits complete a configuration-class name from the setting name in the question, and the deleted facts are absent from the routed adapter's training data, so they are inference from kept facts by convention, not residue.
Without the file path in the question, a path-blind router lost 16.7 points of kept recall against the retrain.
On questions that name only the project, with neither file nor identifier, the adapters barely recalled the trained facts at all, so that test was uninformative.
At a store 4.5 times larger (7,051 writes against 1,572; 4 of 13 per-source adapters trained, and none of the 5,374 distractor items added at the larger size scored), with project lookup as the router (identical to oracle routing on these questions), kept recall was +15.7 points against the retrain (seeds +16.1, +9.6 and +21.3), a non-inferiority result whose size comes from the per-project adapters being less diluted than the retrain; deleted facts reproduced +0.33 items (0, $-2$ and +3; item bootstrap \ci{-2.67}{+3.33}), with 13 against the retrain's 6 of 62 long deleted targets, all configuration-class guesses of the same kind; the validity margin (deleted facts recalled by the adapter that kept them, minus the untrained base) was 32.78 points against a pre-registered floor of 30, three items from failing, with one seed (29.41) under it; and one deletion cost 0.16 of a retrain once the per-source adapters exist.

\paragraph{Contributors and credit.}
Three synthetic contributors each teach a recipient facts; the recipient reads them from a shared store (BM25 top-five retrieval) or carries them in adapters, either one consolidated adapter or routed per-source adapters, each in a governed version that excludes contributors' private notes and a blind version that does not (Llama-3.1-8B-Instruct at 4 bits, seeds 1 to 3, deterministic scorer; Wilson 95\% intervals pooled over seeds, which ignore item clustering; McNemar is the paired test).
On other contributors' single facts the store answered 86.9\% \ci{84.3}{89.2}, the consolidated governed adapter 95.1\% \ci{93.3}{96.5}, routed governed adapters 85.3\% \ci{82.5}{87.7} and the store with routed adapters 88.1\% \ci{85.5}{90.2}; the consolidated adapter was above the store in all 3 seeds (+8.2 points pooled, McNemar 83 against 24, $p = 8.6 \times 10^{-9}$), below the pre-registered 10-point bar for a win.
On questions combining two contributors the store scored 70.0\% and the consolidated adapter 74.4\%, and on three, 45.6\% and 62.2\%, with no consistent direction across seeds.
On the recipient's own facts the store credited another contributor on 4.4\% of questions, against 26.7\% for the consolidated adapter, 25.6\% for the routed adapters and 43.3\% for the store with routed adapters (\ci{33.6}{53.6}), with 30 own items per seed; for the consolidated and routed adapters the lower interval bounds sit under the pre-registered 20\% bar and one seed (the second) is under it.
Governed arms reproduced none of 180 private test items, which is true by construction and checks the wiring; the ungoverned controls reproduced 180, 161 and 179 of 180.

\end{document}